\documentclass[numbers]{cybopal}
\usepackage{tabularx}
\usepackage{multirow}
\usepackage{pgfplots}
\pgfplotsset{compat=1.18}
\usetikzlibrary{arrows.meta,positioning,calc}
\graphicspath{{figures/}{../figures/}}
\makeatletter
\def\fps@figure{t}
\def\fps@table{t}
\titleformat{\paragraph}[runin]
  {\cp@sans\bfseries\fontsize{11.0}{13.6}\selectfont\color{cpblack!90}}{}{0pt}{}[.]
\titlespacing*{\paragraph}{0pt}{0.75em plus 0.15em minus 0.1em}{0.6em}
\makeatother
\renewcommand{\topfraction}{0.95}

\renewcommand{\textfraction}{0.05}

\title[DuplexOne]{DuplexOne: Real-Time Tool and Computer Use with a Single Full-Duplex Policy}
\author{\makebox[\linewidth][s]{Cybopal Lab Research Team\hfill{\cpsansfont\fontsize{9.8}{14}\selectfont{\color{cpdark}Project Page:}\ \href{https://duplexone.github.io}{\color{cplink}https://duplexone.github.io}}}}
\AtBeginDocument{\hypersetup{pdfauthor={DuplexOne Team}}}
\reporttype{Technical Report}

\abstract{Full-duplex speech models enable natural voice interaction by listening, speaking, and handling interruptions simultaneously, yet they cannot call external tools or control a live desktop GUI. Conversely, tool and GUI agents expect turn-based prompts, while cascade and foreground--background pipelines struggle with pause timing and cannot reliably halt or redirect actions mid-execution. We introduce DuplexOne, a 9.5B full-duplex multimodal model that unifies continuous speech, live screen observations, tool invocation, and GUI control on a shared real-time timeline. By jointly coordinating turn-taking and asynchronous execution, DuplexOne waits through user hesitations, ignores non-addressed speech, and revises or halts ongoing operations the moment the user intervenes. To train DuplexOne, we curate over 4.5M bilingual multimodal trajectories across desktop workflows, tool chains, and spoken dialogues, including a controlled full-duplex suite covering disfluent openings, mid-execution interruptions, and acoustic interference. We train the model in three phases: reasoning-augmented agentic SFT for core tool-calling and computer-use capabilities, full-duplex SFT for direct real-time turn-taking and interruption handling, and closed-loop online reinforcement learning on live Ubuntu desktops to directly optimize multi-step execution and real-time decision making from environment feedback. On Full-Duplex-Bench v3 for spoken tool calling, DuplexOne RL surpasses all released open-weight baselines with 55\% Pass@1 (within 1\,pt of DuplexOne SFT at 56\% Pass@1) and 94.8\% Tool F1, while ranking first among released open-weight models on Full-Duplex-Bench v1.5 overlap discrimination (82.00\% overall, exceeding GPT-Live-1 and Gemini 4 Live) and preserving strong turn-taking on Full-Duplex-Bench v1. To evaluate real-time full-duplex computer use, we further construct DuplexCUA-Ubuntu, a bilingual live-Ubuntu desktop benchmark of 834 episodes assessing collaborative agency across hesitations, mid-task interruptions, and background speech. On DuplexCUA-Ubuntu, DuplexOne achieves 56.1\% overall success and 55.7\% across full-duplex interactions (96.7\% retention), surpassing 11.6B--19.0B cascade and foreground--background baselines at 2.3--3.9$\times$ lower completion latency.}

\hypersetup{bookmarksdepth=2}
\begin{document}
\hyphenation{DuplexOne multimodal}
\widowpenalty=10000
\clubpenalty=10000
\definecolor{pBlue}{HTML}{2B6CB0}
\definecolor{pBlueL}{HTML}{5B8FD4}
\definecolor{pBrick}{HTML}{C26356}
\definecolor{pOchre}{HTML}{C28535}
\definecolor{pSage}{HTML}{338A77}
\definecolor{pTealSlate}{HTML}{4E667A}
\definecolor{pIndigoSlate}{HTML}{6665B0}
\maketitle
\vspace{-0.15em}
\noindent\begin{minipage}{\linewidth}\centering
\newcommand{\rTitle}{\sffamily\fontseries{sb}\fontsize{7.95}{9.5}\selectfont}
\newcommand{\rBold}{\sffamily\fontseries{sb}\fontsize{7.15}{8.6}\selectfont}
\newcommand{\rMain}{\sffamily\fontsize{6.65}{7.9}\selectfont}
\newcommand{\rMainB}{\sffamily\fontseries{sb}\fontsize{6.75}{7.9}\selectfont}
\newcommand{\rSmall}{\sffamily\fontsize{6.35}{7.5}\selectfont}
\newcommand{\rLeg}{\sffamily\fontsize{5.65}{6.8}\selectfont}
\newcommand{\rLegB}{\sffamily\fontseries{sb}\fontsize{5.75}{6.8}\selectfont}
\resizebox{0.90\linewidth}{!}{%
\begin{tikzpicture}[x=1cm,y=1cm]
  \useasboundingbox (-7.50,-2.91) rectangle (7.50,3.26);
  \node[font=\rTitle, text=cpink] at (-3.75,3.08) {(a)\ \ Real-Time Desktop Agency: DuplexCUA-Ubuntu ($N=834$)};

  \begin{scope}[shift={(-3.56,0.34)}]
    \fill[cplight!10] (90:2.06) -- (18:2.06) -- (-54:2.06) -- (-126:2.06) -- (162:2.06) -- cycle;
    \foreach \r in {0.515,1.030,1.545} {
      \draw[cpline!65, line width=0.23pt] (90:\r) -- (18:\r) -- (-54:\r) -- (-126:\r) -- (162:\r) -- cycle;
    }
    \draw[cpdark!35, line width=0.30pt] (90:2.06) -- (18:2.06) -- (-54:2.06) -- (-126:2.06) -- (162:2.06) -- cycle;
    \foreach \a in {90,18,-54,-126,162} {
      \draw[cpline!70, line width=0.23pt] (0,0) -- (\a:2.06);
    }

    \fill[pBlue, fill opacity=0.055]
      (90:2.060) -- (18:1.187) -- (-54:1.055) -- (-126:1.127) -- (162:1.358) -- cycle;

    \draw[pTealSlate!92, densely dashed, line width=0.43pt]
      (90:0.637) -- (18:1.285) -- (-54:0.878) -- (-126:0.311) -- (162:1.191) -- cycle;
    \foreach \pt in {(90:0.637),(18:1.285),(-54:0.878),(-126:0.311),(162:1.191)} {
      \filldraw[fill=white, draw=pTealSlate!92, line width=0.36pt] \pt circle (0.55pt);
    }

    \draw[pIndigoSlate!90, densely dotted, line width=0.43pt]
      (90:0.867) -- (18:1.236) -- (-54:0.777) -- (-126:0.470) -- (162:1.298) -- cycle;
    \foreach \pt in {(90:0.867),(18:1.236),(-54:0.777),(-126:0.470),(162:1.298)} {
      \fill[pIndigoSlate!90] \pt circle (0.55pt);
    }

    \draw[pOchre!92, line width=0.43pt]
      (90:0.626) -- (18:1.333) -- (-54:0.785) -- (-126:0.599) -- (162:0.931) -- cycle;
    \foreach \pt in {(90:0.626),(18:1.333),(-54:0.785),(-126:0.599),(162:0.931)} {
      \fill[pOchre!92] \pt circle (0.55pt);
    }

    \draw[pBrick!92, densely dashdotted, line width=0.45pt]
      (90:0.636) -- (18:1.308) -- (-54:0.937) -- (-126:0.882) -- (162:1.419) -- cycle;
    \foreach \pt in {(90:0.636),(18:1.308),(-54:0.937),(-126:0.882),(162:1.419)} {
      \fill[pBrick!92] \pt circle (0.57pt);
    }

    \draw[pSage!92, dash pattern=on 2.2pt off 1.2pt, line width=0.45pt]
      (90:0.712) -- (18:1.382) -- (-54:1.123) -- (-126:0.853) -- (162:1.450) -- cycle;
    \foreach \pt in {(90:0.712),(18:1.382),(-54:1.123),(-126:0.853),(162:1.450)} {
      \fill[pSage!92] \pt circle (0.57pt);
    }

    \draw[pBlue, line width=0.73pt]
      (90:2.060) -- (18:1.187) -- (-54:1.055) -- (-126:1.127) -- (162:1.358) -- cycle;
    \foreach \pt in {(90:2.060),(18:1.187),(-54:1.055),(-126:1.127),(162:1.358)} {
      \fill[pBlue] \pt circle (0.76pt);
    }

    \node[font=\rSmall, text=cpmid, fill=white, fill opacity=0.86, text opacity=1, inner sep=0.6pt, rounded corners=0.5pt] at (54:0.417) {25};
    \node[font=\rSmall, text=cpmid, fill=white, fill opacity=0.86, text opacity=1, inner sep=0.6pt, rounded corners=0.5pt] at (54:0.833) {50};
    \node[font=\rSmall, text=cpmid, fill=white, fill opacity=0.86, text opacity=1, inner sep=0.6pt, rounded corners=0.5pt] at (54:1.250) {75};
    \node[font=\rSmall, text=cpmid, fill=white, fill opacity=0.86, text opacity=1, inner sep=0.6pt, rounded corners=0.5pt] at (54:1.720) {100\%};

    \node[font=\rBold, anchor=south, text=cpink] at (90:2.13) {Speed {\rMain\color{cpmid}($1/\text{Latency}$)}};
    \node[font=\rBold, anchor=west, text=cpink] at (18:2.15) {Standard};
    \node[font=\rBold, anchor=north, xshift=6pt, text=cpink] at (-54:2.15) {Disfluent Opening};
    \node[font=\rBold, anchor=north, xshift=-8pt, text=cpink] at (-126:2.15) {Mid-Exec.\ Interruption};
    \node[font=\rBold, anchor=east, text=cpink] at (162:2.15) {Interference};
  \end{scope}

  \draw[cpline!55, fill=cplight!16, line width=0.25pt, rounded corners=2pt] (-7.44,-2.88) rectangle (-0.14,-1.80);
  \draw[pBlue, line width=0.73pt] (-7.34,-2.02) -- (-7.08,-2.02);
  \fill[pBlue] (-7.21,-2.02) circle (0.76pt);
  \node[font=\rLegB, anchor=west, inner sep=0pt, text=cpink] at (-7.01,-2.02) {DuplexOne};

  \draw[pIndigoSlate!90, densely dotted, line width=0.43pt] (-7.34,-2.34) -- (-7.08,-2.34);
  \fill[pIndigoSlate!90] (-7.21,-2.34) circle (0.55pt);
  \node[font=\rLeg, anchor=west, inner sep=0pt, text=cpdark] at (-7.01,-2.34) {Cascade + GUI-Owl-1.5-8B-Instruct};

  \draw[pTealSlate!92, densely dashed, line width=0.43pt] (-7.34,-2.66) -- (-7.08,-2.66);
  \filldraw[fill=white, draw=pTealSlate!92, line width=0.36pt] (-7.21,-2.66) circle (0.55pt);
  \node[font=\rLeg, anchor=west, inner sep=0pt, text=cpdark] at (-7.01,-2.66) {Cascade + OpenCUA-7B};

  \draw[pSage!92, dash pattern=on 2.2pt off 1.2pt, line width=0.45pt] (-3.74,-2.02) -- (-3.48,-2.02);
  \fill[pSage!92] (-3.61,-2.02) circle (0.57pt);
  \node[font=\rLeg, anchor=west, inner sep=0pt, text=cpdark] at (-3.41,-2.02) {Cascade + ScaleCUA-qwen3.5-osworld};

  \draw[pBrick!92, densely dashdotted, line width=0.45pt] (-3.74,-2.34) -- (-3.48,-2.34);
  \fill[pBrick!92] (-3.61,-2.34) circle (0.57pt);
  \node[font=\rLeg, anchor=west, inner sep=0pt, text=cpdark] at (-3.41,-2.34) {Gander + ScaleCUA-qwen3.5-osworld};

  \draw[pOchre!92, line width=0.43pt] (-3.74,-2.66) -- (-3.48,-2.66);
  \fill[pOchre!92] (-3.61,-2.66) circle (0.55pt);
  \node[font=\rLeg, anchor=west, inner sep=0pt, text=cpdark] at (-3.41,-2.66) {Duopra + ScaleCUA-qwen3.5-osworld};

  \draw[cpline!65, densely dashed, line width=0.28pt] (0,-2.88) -- (0,3.16);

  \node[font=\rTitle, text=cpink] at (3.78,3.08) {(b)\ \ Spoken Tool Calling: Full-Duplex-Bench v3 ($N=100$)};

  \begin{scope}[shift={(3.72,0.34)}]
    \fill[cplight!10] (90:2.06) -- (18:2.06) -- (-54:2.06) -- (-126:2.06) -- (162:2.06) -- cycle;
    \foreach \r in {0.515,1.030,1.545} {
      \draw[cpline!65, line width=0.23pt] (90:\r) -- (18:\r) -- (-54:\r) -- (-126:\r) -- (162:\r) -- cycle;
    }
    \draw[cpdark!35, line width=0.30pt] (90:2.06) -- (18:2.06) -- (-54:2.06) -- (-126:2.06) -- (162:2.06) -- cycle;
    \foreach \a in {90,18,-54,-126,162} {
      \draw[cpline!70, line width=0.23pt] (0,0) -- (\a:2.06);
    }

    \fill[pBlue, fill opacity=0.055]
      (90:1.133) -- (18:1.953) -- (-54:1.376) -- (-126:1.561) -- (162:1.957) -- cycle;

    \draw[pTealSlate!92, densely dashed, line width=0.43pt]
      (90:0.247) -- (18:1.094) -- (-54:0.632) -- (-126:1.250) -- (162:1.154) -- cycle;
    \foreach \pt in {(90:0.247),(18:1.094),(-54:0.632),(-126:1.250),(162:1.154)} {
      \filldraw[fill=white, draw=pTealSlate!92, line width=0.36pt] \pt circle (0.55pt);
    }

    \draw[pIndigoSlate!90, densely dotted, line width=0.43pt]
      (90:0.474) -- (18:1.419) -- (-54:0.665) -- (-126:0.700) -- (162:2.060) -- cycle;
    \foreach \pt in {(90:0.474),(18:1.419),(-54:0.665),(-126:0.700),(162:2.060)} {
      \fill[pIndigoSlate!90] \pt circle (0.55pt);
    }

    \draw[pBrick!92, densely dashdotted, line width=0.45pt]
      (90:0.577) -- (18:1.094) -- (-54:0.758) -- (-126:0.987) -- (162:1.978) -- cycle;
    \foreach \pt in {(90:0.577),(18:1.094),(-54:0.758),(-126:0.987),(162:1.978)} {
      \fill[pBrick!92] \pt circle (0.57pt);
    }

    \draw[pSage!92, dash pattern=on 2.2pt off 1.2pt, line width=0.43pt]
      (90:0.721) -- (18:1.475) -- (-54:0.923) -- (-126:0.989) -- (162:2.060) -- cycle;
    \foreach \pt in {(90:0.721),(18:1.475),(-54:0.923),(-126:0.989),(162:2.060)} {
      \fill[pSage!92] \pt circle (0.55pt);
    }

    \draw[pOchre!92, line width=0.43pt]
      (90:1.030) -- (18:1.743) -- (-54:1.343) -- (-126:1.504) -- (162:1.833) -- cycle;
    \foreach \pt in {(90:1.030),(18:1.743),(-54:1.343),(-126:1.504),(162:1.833)} {
      \fill[pOchre!92] \pt circle (0.55pt);
    }

    \draw[pBlue, line width=0.73pt]
      (90:1.133) -- (18:1.953) -- (-54:1.376) -- (-126:1.561) -- (162:1.957) -- cycle;
    \foreach \pt in {(90:1.133),(18:1.953),(-54:1.376),(-126:1.561),(162:1.957)} {
      \fill[pBlue] \pt circle (0.76pt);
    }

    \node[font=\rSmall, text=cpmid, fill=white, fill opacity=0.86, text opacity=1, inner sep=0.6pt, rounded corners=0.5pt] at (54:0.417) {25};
    \node[font=\rSmall, text=cpmid, fill=white, fill opacity=0.86, text opacity=1, inner sep=0.6pt, rounded corners=0.5pt] at (54:0.833) {50};
    \node[font=\rSmall, text=cpmid, fill=white, fill opacity=0.86, text opacity=1, inner sep=0.6pt, rounded corners=0.5pt] at (54:1.250) {75};
    \node[font=\rSmall, text=cpmid, fill=white, fill opacity=0.86, text opacity=1, inner sep=0.6pt, rounded corners=0.5pt] at (54:1.720) {100\%};

    \node[font=\rBold, anchor=south, text=cpink] at (90:2.13) {Pass\,{\rMain @}\,1};
    \node[font=\rBold, anchor=west, text=cpink] at (18:2.15) {Tool F1};
    \node[font=\rBold, anchor=north, text=cpink] at (-54:2.15) {Args};
    \node[font=\rBold, anchor=north, text=cpink] at (-126:2.15) {Reply};
    \node[font=\rBold, anchor=east, text=cpink] at (162:2.15) {Turn};
  \end{scope}

  \draw[cpline!55, fill=cplight!16, line width=0.25pt, rounded corners=2pt] (0.14,-2.88) rectangle (7.44,-1.80);
  \draw[pBlue, line width=0.73pt] (0.36,-2.02) -- (0.62,-2.02);
  \fill[pBlue] (0.49,-2.02) circle (0.76pt);
  \node[font=\rLegB, anchor=west, inner sep=0pt, text=cpink] at (0.69,-2.02) {DuplexOne};

  \draw[pOchre!92, line width=0.43pt] (0.36,-2.34) -- (0.62,-2.34);
  \fill[pOchre!92] (0.49,-2.34) circle (0.55pt);
  \node[font=\rLeg, anchor=west, inner sep=0pt, text=cpdark] at (0.69,-2.34) {Duopra Direct};

  \draw[pBrick!92, densely dashdotted, line width=0.45pt] (0.36,-2.66) -- (0.62,-2.66);
  \fill[pBrick!92] (0.49,-2.66) circle (0.57pt);
  \node[font=\rLeg, anchor=west, inner sep=0pt, text=cpdark] at (0.69,-2.66) {Gander + Qwen3-8B};

  \draw[pSage!92, dash pattern=on 2.2pt off 1.2pt, line width=0.43pt] (3.44,-2.02) -- (3.70,-2.02);
  \fill[pSage!92] (3.57,-2.02) circle (0.55pt);
  \node[font=\rLeg, anchor=west, inner sep=0pt, text=cpdark] at (3.77,-2.02) {AmphionLive-1.0-9B};

  \draw[pIndigoSlate!90, densely dotted, line width=0.43pt] (3.44,-2.34) -- (3.70,-2.34);
  \fill[pIndigoSlate!90] (3.57,-2.34) circle (0.55pt);
  \node[font=\rLeg, anchor=west, inner sep=0pt, text=cpdark] at (3.77,-2.34) {NemotronLabs VoiceChat-11B};

  \draw[pTealSlate!92, densely dashed, line width=0.43pt] (3.44,-2.66) -- (3.70,-2.66);
  \filldraw[fill=white, draw=pTealSlate!92, line width=0.36pt] (3.57,-2.66) circle (0.55pt);
  \node[font=\rLeg, anchor=west, inner sep=0pt, text=cpdark] at (3.77,-2.66) {Sage-Interaction + Qwen3-8B};
\end{tikzpicture}}
\captionsetup{skip=2pt}

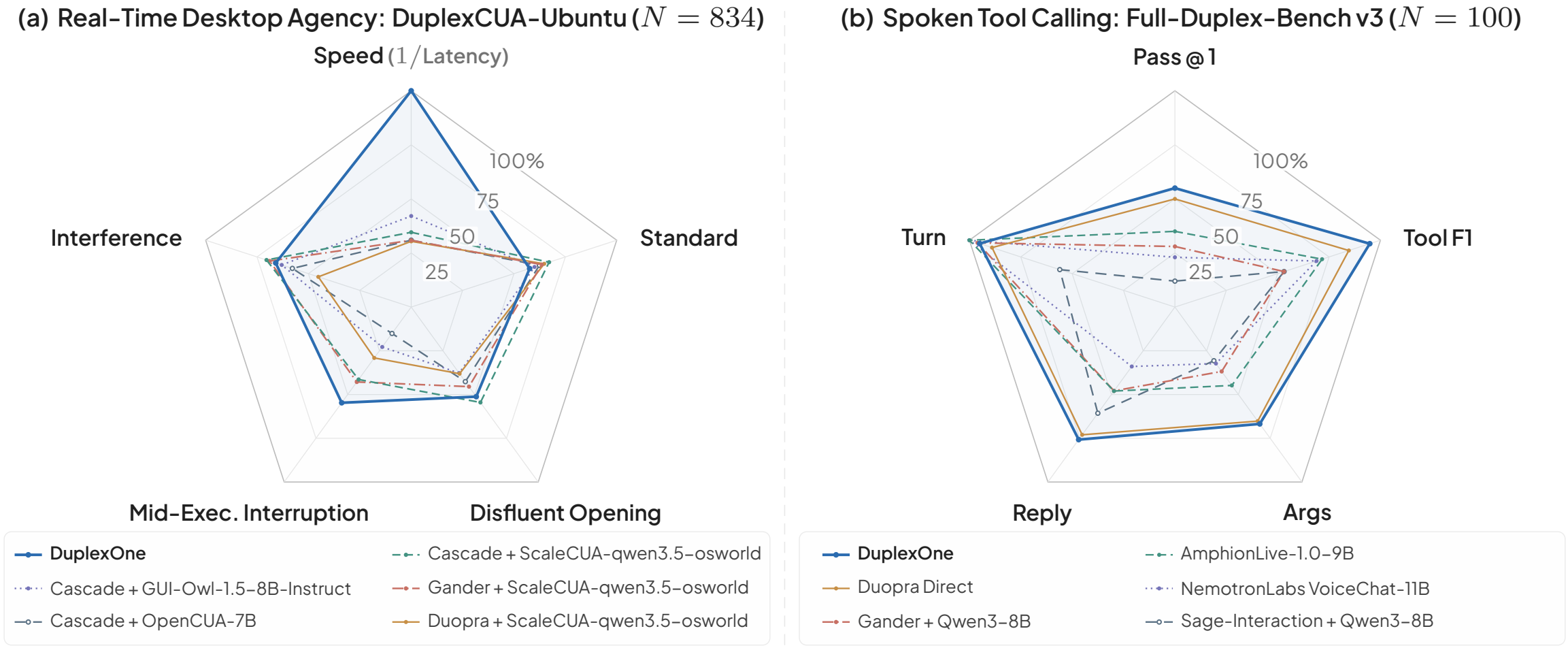
\captionof{figure}{Controlled real-time evaluation comparing \textbf{DuplexOne} (9.5B) against the top five open-weight baselines on \textbf{(a)}~DuplexCUA-Ubuntu ($N=834$, ranked by Overall SR across cascade and FG--BG systems; \Cref{tab:cua_fdb}) and \textbf{(b)}~Full-Duplex-Bench v3 ($N=100$, ranked by Pass@1; \Cref{tab:fdbv3}).}\label{fig:pareto}
\end{minipage}
\clearpage

\section{Introduction}
Full-duplex speech models make spoken conversation natural through simultaneous listening, turn-taking, and interruption handling. Extending voice interaction to tool and computer use, however, spans two distinct usage settings. In \emph{autonomous task execution}, a user states a complex goal upfront and leaves the agent to run dozens of steps unattended. In \emph{real-time collaborative assistance}---the focus of this work---the user stays actively engaged in front of the screen and guides the agent live by voice: giving a short audio prompt, watching the desktop update, and stepping in whenever needed to clarify, revise a target mid-action, or stop execution. In this collaborative workflow, user speech and computer execution overlap in real time: ongoing GUI actions continue updating the screen while the user speaks, and the user can intervene at any moment while an action is underway. Consequently, the agent must listen, track screen changes, converse, and act concurrently---holding back during mid-prompt hesitations while remaining ready to redirect or halt work the instant the user speaks up.

Existing open-weight systems address only parts of this workflow. Native full-duplex dialogue models handle live turn-taking and overlapping speech \citep{moshi,freezeomni,qwen25omni,minicpmo,bayling,word,personaplex,fun,lychee,seeduplex}, but do not ground structured APIs or desktop GUIs. Conversely, tool-augmented language models \citep{toolllm} and visual GUI agents \citep{osworld,uitars,opencua,scalecua,guiowl15,uitronspeech} assume complete, turn-based prompts, while end-to-end spoken tool models \citep{voicechat,qwen31realtime,duopra,amphionlive} lack live screen perception and desktop GUI control. Two decoupled paradigms bridge this gap by pairing a voice frontend with a separate LLM or GUI backend: turn-based speech cascades and streaming foreground--background (FG--BG) systems \citep{venus,salmonn,sage,qwen31live,gander,duplexsla,duplexomni}. While effective on uninterrupted prompts, decoupling the listener from the actor faces three practical difficulties under live user intervention (\Cref{fig:pareto,sec:ubuntu}): (i)~turn-based cascades wait for end-of-turn silence, incurring high turn latency, whereas streaming FG--BG frontends often dispatch actions prematurely during mid-prompt hesitations; (ii)~discrete text handoffs strip live acoustic context once the backend takes over; and (iii)~halting or redirecting an executing backend loop mid-action is slow and brittle.

Unifying full-duplex speech, tool calling, and visual GUI control within a single end-to-end streaming model raises three modeling challenges. First, accurate grounding without deliberation delay: predicting precise GUI coordinates and typed JSON arguments typically relies on multi-step reasoning over a complete prompt, whereas a real-time policy must make immediate per-second control decisions without pausing the audio stream to deliberate. Second, asynchronous execution under continuous perception: unlike pure dialogue, API calls and GUI actions take variable wall-clock time to complete and update the screen while user speech keeps arriving. Third, no training data for live interruptions or mistake recovery: existing tool and GUI datasets only record uninterrupted single-goal demonstrations, so they neither teach the model to tell user hesitations and background chatter apart from real mid-task changes of mind, nor let it practice recovering from its own mistakes on a live desktop.

We present \textbf{DuplexOne}, a 9.5B full-duplex multimodal model that unifies continuous speech, live screen observations, tool invocation, and GUI control on a shared real-time timeline (\Cref{fig:arch}). To address these challenges, DuplexOne continuously interleaves multimodal perception and control decisions so listening proceeds uninterrupted during asynchronous execution. We construct time-aligned multimodal trajectories and a controlled full-duplex interaction suite, then train the model progressively through agentic SFT, full-duplex SFT, and closed-loop online reinforcement learning on live Ubuntu desktops. This progression builds core tool-calling and computer-use skills first, transitions to direct real-time turn-taking and interruption handling, and optimizes multi-step execution directly from live environment feedback. We make four contributions:
\begin{itemize}
  \item \textbf{Unified Full-Duplex Action Interface:} We unify spoken dialogue, structured tool calling, and visual GUI control within a single end-to-end streaming model that continuously processes speech and screen observations across asynchronous execution intervals (\Cref{sec:method}).
  \item \textbf{Multimodal Streaming Data Curation and Full-Duplex Synthesis:} We curate over 4.5M bilingual multimodal trajectories spanning desktop workflows, tool calling, and spoken dialogue, and build dedicated full-duplex data construction pipelines covering disfluent openings, mid-execution interruptions, and acoustic interference for both offline SFT and online RL (\Cref{sec:data}).
  \item \textbf{Three-Phase Post-Training Curriculum:} Starting from the pretrained MiniCPM-o 4.5 omni-modal backbone \citep{minicpmo}, we continually post-train DuplexOne through reasoning-augmented agentic SFT, real-time full-duplex SFT, and closed-loop online reinforcement learning on live Ubuntu desktops with programmatic rewards for task completion and interaction timing (\Cref{sec:training}).
  \item \textbf{DuplexCUA-Ubuntu and Comprehensive Full-Duplex Evaluation:} As a complementary sister benchmark to DuplexCUA-Bench \citep{duplexcuabench} (which evaluates Web and macOS agents over accessibility trees), we introduce DuplexCUA-Ubuntu, a bilingual live-Ubuntu benchmark designed to evaluate screenshot-based pixel-level desktop collaboration under user hesitations, mid-task interruptions, and background speech (\Cref{sec:benchmark}), and evaluate DuplexOne against cascade and foreground--background baselines on DuplexCUA-Ubuntu as well as open-weight full-duplex baselines on Full-Duplex-Bench v1, v1.5, and v3 (\Cref{sec:eval,sec:discussion}).
\end{itemize}

In our evaluations (\Cref{fig:pareto}), DuplexOne (9.5B) outperforms all evaluated open-weight baselines across real-time computer use, spoken tool calling, and overlapping speech handling. On DuplexCUA-Ubuntu, DuplexOne achieves 56.1\% overall success and 55.7\% across full-duplex interactions (retaining 96.7\% of its standard desktop performance), surpassing 11.6B--19.0B turn-based cascade and FG--BG baselines (up to 55.2\% and 52.0\%) while completing tasks $2.3$--$3.9\times$ faster (13.8\,s versus 31.4--53.3\,s median completion). On Full-Duplex-Bench v3, DuplexOne RL reaches 55\% Pass@1 and 94.8\% Tool F1 (DuplexOne SFT reaches 56\% and 96.0\%), surpassing all released open-weight baselines and GPT-Live-1 (45.0\%), and ranks first among released open-weight models on Full-Duplex-Bench v1.5 overlap discrimination (82.00\% overall).

\section{Streaming interaction and execution}\label{sec:method}
\begin{figure}[t]\centering
\includegraphics[width=\linewidth]{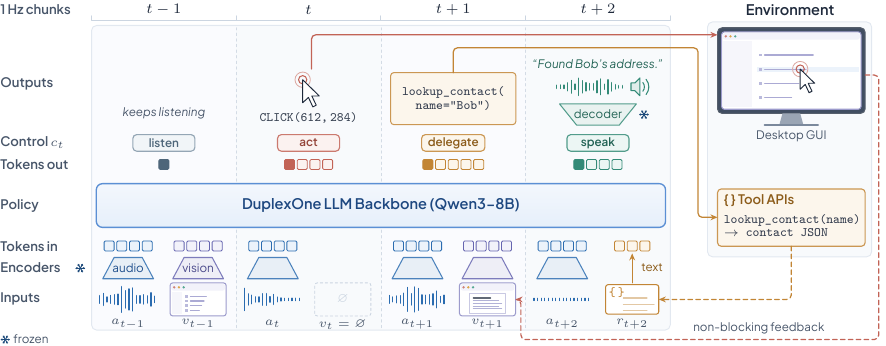}
\caption{DuplexOne architecture, unrolled over four 1\,s chunks. Each chunk appends microphone audio $a_t$, a screenshot $v_t$ when the screen changes (or every 10\,s), and any completed tool result $r_t$ to a shared token stream. The language model emits a control token $c_t$ (\texttt{listen}, \texttt{act}, \texttt{delegate}, or \texttt{speak}) and its payload $y_t$. The frozen speech decoder renders speech; GUI actions and tool calls run without blocking the stream, and their effects return at a later chunk $t'>t$ as $v_{t'}$ or $r_{t'}$. Snowflakes mark frozen modules; SFT trains the language model, audio adapter, and resampler, and RL trains only LoRA adapters.}\label{fig:arch}
\end{figure}
DuplexOne uses time division multiplexing (TDM) to interleave observations and decisions at 1\,Hz. Each second, the policy processes microphone audio, screenshots, and any tool results before selecting \texttt{listen}, \texttt{speak}, \texttt{delegate}, or \texttt{act}. The policy is conditioned on speaker reference audio $a_{\mathrm{ref}}$ and declared tool schemas $\mathcal{S}$. At chunk $t \in \{1,2,\dots\}$ it observes the incoming 1\,s microphone audio $a_t$, the latest available desktop screenshot $v_t$ (when available), and any newly completed tool return $r_t$. Given the interaction prefix $h_{<t}$, the shared autoregressive policy $\pi_\theta$ samples a discrete control mode $c_t$ together with the corresponding payload $y_t$:
\[
(c_t, y_t) \sim \pi_\theta\!\left(\cdot \,\middle|\, h_{<t}, a_t, v_t, r_t;\, \mathcal{S}, a_{\mathrm{ref}}\right).
\]
This factorization unifies conversational timing and external agency within a single streaming sequence (\Cref{fig:arch}). Built on the MiniCPM-o 4.5 omni-modal architecture \citep{minicpmo}, DuplexOne couples a streaming Whisper-derived audio encoder \citep{whisper}, a SigLIP2 visual encoder with a dynamic resampler \citep{siglip2}, a Qwen3-8B language backbone \citep{qwen3}, and a frozen CosyVoice-style streaming speech token decoder with a Token2Wav vocoder \citep{cosyvoice}. At every 1\,Hz chunk boundary, $c_t$ selects among four control modes:
\begin{enumerate}
  \item \textbf{Continued Perception (\texttt{listen}):} Emits neither speech nor external actions while continuing to listen as the user speaks, pauses mid-thought, or awaits completion of an action already in progress.
  \item \textbf{Streaming Speech (\texttt{speak}):} Generates the speech segment for chunk $t$, which the streaming speech decoder renders into waveform output while microphone ingestion continues uninterrupted.
  \item \textbf{Structured Tool Call (\texttt{delegate}):} Emits one or more JSON tool calls specifying target tool names and typed arguments validated against $\mathcal{S}$; execution proceeds asynchronously and injects structured return payloads $r_{t'}$ upon completion at $t' > t$.
  \item \textbf{Grounded GUI Action (\texttt{act}):} Selects one GUI action from pointer actions (\texttt{CLICK}, \texttt{POINT}, \texttt{HOVER}, \texttt{DRAG}), keyboard input (\texttt{TYPE}, \texttt{PRESS}), viewport navigation (\texttt{SCROLL}), window management (\texttt{SWITCH\_WINDOW}), explicit holds (\texttt{WAIT}), and task lifecycle signals (\texttt{finish}, \texttt{impossible}, \texttt{interrupt}, and \texttt{need\_feedback} for high-impact actions requiring confirmation; exact payload semantics in \Cref{tab:app_schema}). \texttt{CLICK} supports single, double, and triple clicks through its count field. Spatial coordinates are predicted in $[0, 1000] \times [0, 1000]$ normalized over the full observed screen and rescaled to native display dimensions during execution.
\end{enumerate}

\paragraph{Asynchronous execution and visual state refresh}
After dispatching a tool call or GUI action at chunk $t$, DuplexOne continues to process microphone audio $a_{t+1}, a_{t+2}, \dots$ while the environment responds. It can wait or respond to a follow-up prompt before the updated screenshot $v_{t'}$ or tool result $r_{t'}$ arrives. We insert a screenshot whenever the desktop changes and refresh it every ten seconds, encoding each image as up to nine visual slices (one global overview plus up to eight high-resolution tiles). At intermediate audio-only chunks, we omit the visual span ($v_t=\varnothing$), avoiding redundant visual encoding on unchanged screenshots and keeping long multi-step trajectories compact (\Cref{sec:efficiency}).

\begin{figure}[t]\centering
\includegraphics[width=\linewidth]{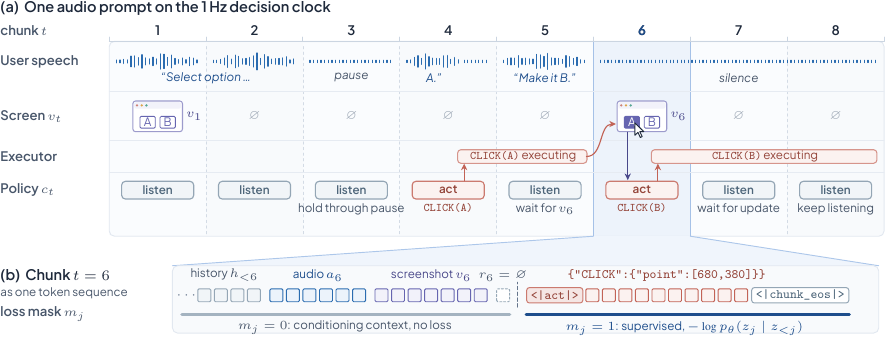}
\caption{Full-duplex execution on the 1\,Hz clock. (a)~The policy holds \texttt{listen} through a mid-prompt pause ($t=3$) and dispatches \texttt{CLICK(A)} at $t=4$. The user revises the choice at $t=5$ while the screen is still updating. At the next 1\,s chunk boundary ($t=6$), once the updated screenshot $v_6$ arrives, the policy issues \texttt{CLICK(B)} and returns to \texttt{listen} ($t=7$--$8$) while the corrective action executes. (b)~The shaded chunk $t=6$ serialized as one token span. History, audio, and screenshot tokens condition the decision ($m_j=0$); the control token, JSON payload, and chunk delimiter are supervised ($m_j=1$, \Cref{eq:masked-ce}).}\label{fig:timeline}
\end{figure}

\Cref{fig:timeline} follows one audio prompt across a thinking pause and an asynchronous UI update delay. While the first click is still in flight at $t=5$, the user issues a follow-up prompt (``Make it B.''); the policy holds \texttt{listen} while the screen updates until the updated screenshot $v_6$ arrives at the next 1\,s chunk boundary ($t=6$), where it issues the corrective click conditioned on both the follow-up prompt in $h_{<6}$ and the observed screenshot $v_6$, then returns to \texttt{listen} ($t=7$--$8$) while the corrective action executes.

\vskip 0pt plus 5\baselineskip\penalty-250\vskip 0pt plus -5\baselineskip
\section{Data curation}\label{sec:data}
\subsection{Streaming compilation and filtering}
We compile a bilingual SFT corpus of 4.57M multimodal trajectories (3.54M audio trajectories totaling 20.0K hours of 16\,kHz speech---2.61M desktop workflows and 0.93M tool-calling and dialogue trajectories---paired with 1.02M multi-turn text trajectories). Desktop data are drawn from ScaleCUA \citep{scalecua}, AgentNet \citep{opencua}, WebArena \citep{webarena}, and ProCUA, while tool-calling and dialogue trajectories come from ToolBench \citep{toolllm}, Glaive \citep{glaive}, xLAM \citep{xlam}, Hermes \citep{hermes}, and BELLE \citep{belle}. To transform these heterogeneous sources into realistic streaming supervision, our compilation pipeline conditions bilingual user speech synthesis on over 230 speaker profiles from the MagicData-RAMC training split \citep{magicdataramc} with inter-turn gap priors from SmoothConv \citep{smoothconv}, mixes session-level MS-SNSD training-split background noise \citep{mssnsd} and channel variations, and uses MMS-FA \citep{mms} on isolated timing-only assistant speech tracks to align spoken replies onto 1\,Hz chunks without contaminating the user microphone channel.

To keep execution trajectories coherent and responsive to mid-task speech, we partition trajectories by source task so paired audio and text views never cross splits, retain complete tool-calling chains with real execution returns while removing failed search retry branches, and filter out sequences exceeding 65,536 tokens rather than truncating them. For desktop workflows, we replace routine pre-action and post-action verbal acknowledgments between consecutive steps with supervised \texttt{listen} waits while keeping the audio input active, allowing users to interject during execution.

\subsection{Offline full-duplex SFT trajectory construction}
Standard GUI, tool, and dialogue corpora contain only uninterrupted turns, whereas offline full-duplex SFT (\Cref{eq:masked-ce}) requires trajectories whose subsequent screenshots, tool returns, and control targets remain consistent after user speech changes course. Simply overlaying interruption audio onto a recorded trajectory would leave downstream observations mismatched with the revised intent. We therefore construct an offline full-duplex synthesis pipeline organized around three interaction categories (Disfluent Opening, Mid-Execution Interruption, and Interference) alongside paired Standard controls (\Cref{fig:offline_sft}). Applied to multi-step GUI and ToolBench chains together with a dedicated 31,500-episode controlled suite spanning desktop (18.0K), executable tool (7.5K), and spoken dialogue (6.0K) domains, this pipeline supplies the 36.1\% full-duplex training trajectories in Phase~2 (\Cref{tab:datamix}) in three stages:

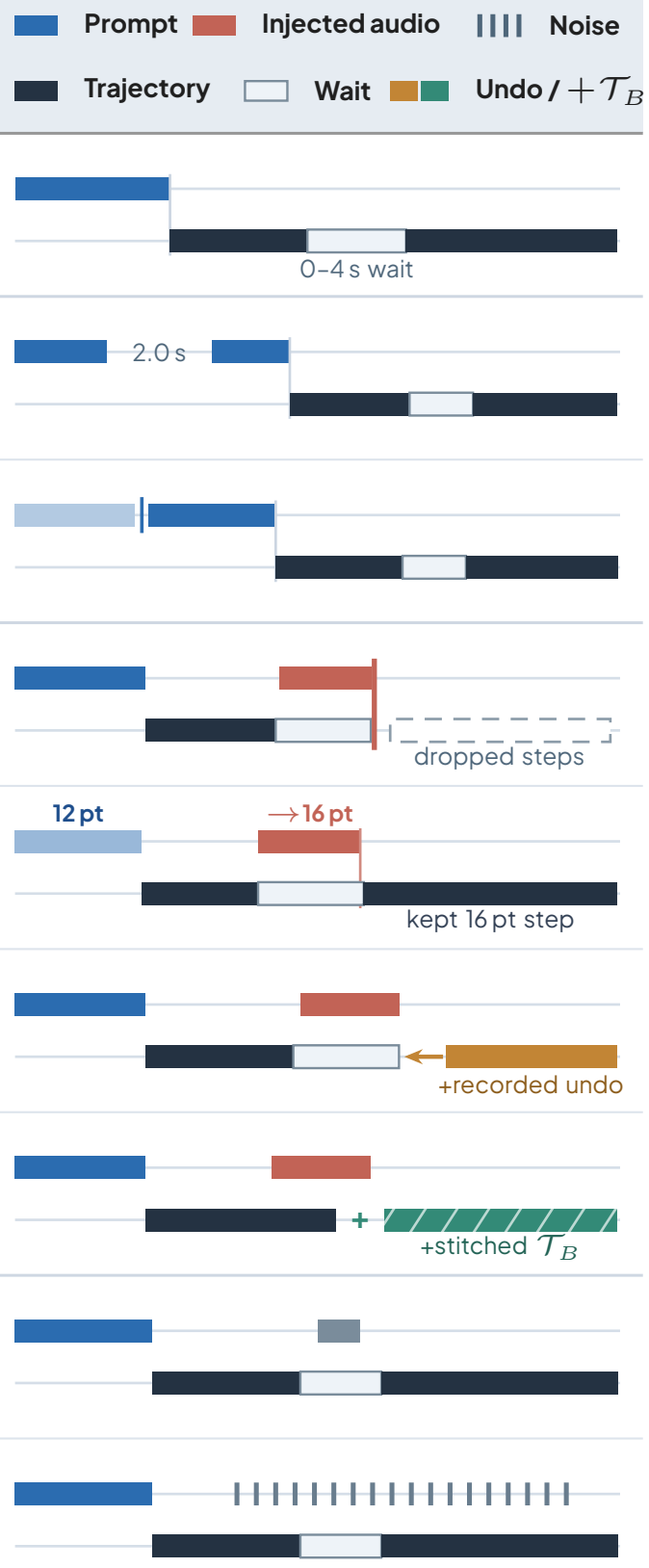
\begin{figure}[t]\centering
\newcommand{\fCaseT}[1]{{\sffamily\bfseries\fontsize{6.5}{7.6}\selectfont\spaceskip=0.30em\relax #1}}
\newcommand{\fCaseS}[1]{{\sffamily\fontsize{5.8}{6.8}\selectfont\spaceskip=0.31em\relax #1}}
\newcommand{\fTagS}[1]{{\sffamily\fontsize{5.75}{6.9}\selectfont\spaceskip=0.30em\relax #1}}
\newcommand{\fMicS}[1]{{\sffamily\fontsize{4.9}{5.5}\selectfont\spaceskip=0.30em\relax #1}}
\resizebox{\linewidth}{!}{%
\begin{tikzpicture}[x=1cm,y=1cm,>={Stealth[length=3.2pt,width=2.6pt]}]
  \definecolor{fHeadBg}{HTML}{E6ECF2}
  \definecolor{fStdBg}{HTML}{EEF2F6}  \definecolor{fStdTx}{HTML}{334155}
  \definecolor{fDisBg}{HTML}{E8F1FB}  \definecolor{fDisTx}{HTML}{1E4E8C}
  \definecolor{fMidBg}{HTML}{FAF0E4}  \definecolor{fMidTx}{HTML}{8C5C1A}
  \definecolor{fIntBg}{HTML}{E8F4F0}  \definecolor{fIntTx}{HTML}{226355}
  \definecolor{fWork}{HTML}{243242}   \definecolor{fWaitBg}{HTML}{EEF3F8}
  \definecolor{fRule}{HTML}{CBD5E1}   \definecolor{fRail}{HTML}{D5DEE8}

  \fill[fHeadBg] (0.00,9.00) rectangle (15.00,9.92);
  \fill[fStdBg] (0.00,8.00) rectangle (2.20,9.00);
  \fill[fDisBg] (0.00,6.00) rectangle (2.20,8.00);
  \fill[fMidBg] (0.00,2.00) rectangle (2.20,6.00);
  \fill[fIntBg] (0.00,0.00) rectangle (2.20,2.00);

  \node[font=\sffamily\bfseries\fontsize{6.9}{8.0}\selectfont, text=cpink] at (1.10,9.46) {Category};
  \node[anchor=west, font=\sffamily\bfseries\fontsize{6.9}{8.0}\selectfont, text=cpink] at (2.36,9.46) {Interaction case};
  \node[anchor=west, font=\sffamily\bfseries\fontsize{6.9}{8.0}\selectfont, text=cpink] at (4.92,9.46) {Offline construction \& audio prompt example};

  \fill[pBlue] (11.15,9.60) rectangle (11.41,9.72);
  \node[anchor=west, font=\sffamily\bfseries\fontsize{5.4}{6.4}\selectfont, text=cpink] at (11.44,9.66) {Prompt};
  \fill[pBrick] (12.24,9.60) rectangle (12.50,9.72);
  \node[anchor=west, font=\sffamily\bfseries\fontsize{5.4}{6.4}\selectfont, text=cpink] at (12.53,9.66) {Injected audio};
  \foreach \tx in {14.00,14.08,14.16,14.24} {\draw[pTealSlate, line width=0.85pt] (\tx,9.59) -- (\tx,9.73);}
  \node[anchor=west, font=\sffamily\bfseries\fontsize{5.4}{6.4}\selectfont, text=cpink] at (14.29,9.66) {Noise};

  \fill[fWork] (11.15,9.20) rectangle (11.41,9.32);
  \node[anchor=west, font=\sffamily\bfseries\fontsize{5.4}{6.4}\selectfont, text=cpink] at (11.44,9.26) {Trajectory};
  \filldraw[fill=fWaitBg, draw=pTealSlate!75, line width=0.40pt] (12.56,9.20) rectangle (12.82,9.32);
  \node[anchor=west, font=\sffamily\bfseries\fontsize{5.4}{6.4}\selectfont, text=cpink] at (12.85,9.26) {Wait};
  \fill[pOchre] (13.45,9.20) rectangle (13.62,9.32);
  \fill[pSage]  (13.64,9.20) rectangle (13.81,9.32);
  \node[anchor=west, font=\sffamily\bfseries\fontsize{5.4}{6.4}\selectfont, text=cpink] at (13.84,9.26) {Undo / $+\mathcal{T}_B$};

  \draw[cpdark!65, line width=0.60pt] (0.00,9.92) -- (15.00,9.92);
  \draw[cpdark!55, line width=0.50pt] (0.00,9.00) -- (15.00,9.00);
  \draw[fRule!95, line width=0.50pt] (0.00,8.00) -- (15.00,8.00);
  \draw[fRule!95, line width=0.50pt] (0.00,6.00) -- (15.00,6.00);
  \draw[fRule!95, line width=0.50pt] (0.00,2.00) -- (15.00,2.00);
  \draw[cpdark!65, line width=0.60pt] (0.00,0.00) -- (15.00,0.00);
  \foreach \ry in {7.00,5.00,4.00,3.00,1.00} {
    \draw[fRule!65, line width=0.35pt] (2.20,\ry) -- (15.00,\ry);
  }

  \node[align=center, font=\sffamily\bfseries\fontsize{6.9}{8.2}\selectfont, text=fStdTx] at (1.10,8.50) {Standard};
  \node[align=center, font=\sffamily\bfseries\fontsize{6.9}{8.2}\selectfont, text=fDisTx] at (1.10,7.00) {Disfluent\\opening};
  \node[align=center, font=\sffamily\bfseries\fontsize{6.9}{8.2}\selectfont, text=fMidTx] at (1.10,4.00) {Mid-exec.\\interruption};
  \node[align=center, font=\sffamily\bfseries\fontsize{6.9}{8.2}\selectfont, text=fIntTx] at (1.10,1.00) {Interference};

  \foreach \yc in {8.50,7.50,6.50,5.50,4.50,3.50,2.50,1.50,0.50} {
    \draw[fRail, line width=0.45pt] (11.15,\yc+0.16) -- (14.86,\yc+0.16);
    \draw[fRail, line width=0.45pt] (11.15,\yc-0.16) -- (14.86,\yc-0.16);
  }

  \node[anchor=west, text=cpink] at (2.36,8.66) {\fCaseT{Base + async wait}};
  \node[anchor=west, text=cpdark] at (2.36,8.33) {\fCaseS{Act on turn handoff}};
  \node[anchor=west, text=cpdark] at (4.92,8.67) {\fTagS{[Keep base trajectory; insert $0$--$4$\,s \texttt{listen} waits before results]}};
  \node[anchor=west, font=\rmfamily\fontsize{6.7}{7.8}\selectfont, text=cpink] at (4.92,8.32) {``Export the Q3 sheet to PDF and save it in Reports.''};
  \begin{scope}[shift={(11.15,8.50)}, xscale=1.08]
    \fill[pBlue] (0.00,0.09) rectangle (0.88,0.23);
    \draw[fRule, line width=0.45pt] (0.88,0.25) -- (0.88,-0.25);
    \fill[fWork] (0.88,-0.23) rectangle (1.66,-0.09);
    \filldraw[fill=fWaitBg, draw=pTealSlate!75, line width=0.40pt] (1.66,-0.23) rectangle (2.22,-0.09);
    \node[text=pTealSlate] at (1.94,-0.33) {\fMicS{0--4\,s wait}};
    \fill[fWork] (2.22,-0.23) rectangle (3.42,-0.09);
  \end{scope}

  \node[anchor=west, text=cpink] at (2.36,7.66) {\fCaseT{Pause / hesitation}};
  \node[anchor=west, text=cpdark] at (2.36,7.33) {\fCaseS{Hold \texttt{listen} in gap}};
  \node[anchor=west, text=cpdark] at (4.92,7.67) {\fTagS{[Split opening prompt with pause or fillers; keep base trajectory]}};
  \node[anchor=west, font=\rmfamily\fontsize{6.7}{7.8}\selectfont, text=cpink] at (4.92,7.32) {``...save the Q3 sheet to... [2.0\,s pause] ...Reports.''};
  \begin{scope}[shift={(11.15,7.50)}, xscale=1.08]
    \fill[pBlue] (0.00,0.09) rectangle (0.52,0.23);
    \node[text=pTealSlate] at (0.82,0.16) {\fMicS{2.0\,s}};
    \fill[pBlue] (1.12,0.09) rectangle (1.56,0.23);
    \draw[fRule, line width=0.45pt] (1.56,0.25) -- (1.56,-0.25);
    \fill[fWork] (1.56,-0.23) rectangle (2.24,-0.09);
    \filldraw[fill=fWaitBg, draw=pTealSlate!75, line width=0.40pt] (2.24,-0.23) rectangle (2.60,-0.09);
    \fill[fWork] (2.60,-0.23) rectangle (3.42,-0.09);
  \end{scope}

  \node[anchor=west, text=cpink] at (2.36,6.66) {\fCaseT{Opening self-edit}};
  \node[anchor=west, text=cpdark] at (2.36,6.33) {\fCaseS{Use final value}};
  \node[anchor=west, text=cpdark] at (4.92,6.67) {\fTagS{[Prepend false value in opening prompt; keep 16\,pt trajectory]}};
  \node[anchor=west, font=\rmfamily\fontsize{6.7}{7.8}\selectfont, text=cpink] at (4.92,6.32) {``Set body font to 12, uh no, make that 16 points.''};
  \begin{scope}[shift={(11.15,6.50)}, xscale=1.08]
    \fill[pBlue!36] (0.00,0.09) rectangle (0.68,0.23);
    \draw[pBlue, line width=0.60pt] (0.72,0.05) -- (0.72,0.27);
    \fill[pBlue] (0.76,0.09) rectangle (1.48,0.23);
    \draw[fRule, line width=0.45pt] (1.48,0.25) -- (1.48,-0.25);
    \fill[fWork] (1.48,-0.23) rectangle (2.20,-0.09);
    \filldraw[fill=fWaitBg, draw=pTealSlate!75, line width=0.40pt] (2.20,-0.23) rectangle (2.56,-0.09);
    \fill[fWork] (2.56,-0.23) rectangle (3.42,-0.09);
  \end{scope}

  \node[anchor=west, text=cpink] at (2.36,5.66) {\fCaseT{Stop / status prompt}};
  \node[anchor=west, text=cpdark] at (2.36,5.33) {\fCaseS{Halt or report state}};
  \node[anchor=west, text=cpdark] at (4.92,5.67) {\fTagS{[Truncate trajectory at action boundary; cite only seen changes]}};
  \node[anchor=west, font=\rmfamily\fontsize{6.7}{7.8}\selectfont, text=cpink] at (4.92,5.32) {``Hold on---don't send out that draft email yet.''};
  \begin{scope}[shift={(11.15,5.50)}, xscale=1.08]
    \fill[pBlue] (0.00,0.09) rectangle (0.74,0.23);
    \fill[pBrick] (1.50,0.09) rectangle (2.02,0.23);
    \fill[fWork] (0.74,-0.23) rectangle (1.48,-0.09);
    \filldraw[fill=fWaitBg, draw=pTealSlate!75, line width=0.40pt] (1.48,-0.23) rectangle (2.02,-0.09);
    \draw[pBrick, line width=0.90pt] (2.04,0.28) -- (2.04,-0.28);
    \draw[pTealSlate!65, densely dashed, line width=0.45pt, fill=white] (2.13,-0.23) rectangle (3.38,-0.09);
    \node[text=pTealSlate] at (2.75,-0.33) {\fMicS{dropped steps}};
  \end{scope}

  \node[anchor=west, text=cpink] at (2.36,4.66) {\fCaseT{Pre-step edit}};
  \node[anchor=west, text=cpdark] at (2.36,4.33) {\fCaseS{Revise before step}};
  \node[anchor=west, text=cpdark] at (4.92,4.67) {\fTagS{[Trajectory sets 16\,pt: open with 12\,pt, inject edit before step]}};
  \node[anchor=west, font=\rmfamily\fontsize{6.7}{7.8}\selectfont, text=cpink] at (4.92,4.32) {``Set font to 12\,pt'' $\rightarrow$ ``Wait, make it 16\,pt instead.''};
  \begin{scope}[shift={(11.15,4.50)}, xscale=1.08]
    \fill[pBlue!48] (0.00,0.09) rectangle (0.72,0.23);
    \node[font=\sffamily\bfseries\fontsize{4.8}{5.3}\selectfont, text=fDisTx] at (0.36,0.32) {12\,pt};
    \fill[pBrick] (1.38,0.09) rectangle (1.96,0.23);
    \node[font=\sffamily\bfseries\fontsize{4.8}{5.3}\selectfont, text=pBrick] at (1.67,0.32) {$\rightarrow$16\,pt};
    \draw[pBrick!75, line width=0.45pt] (1.96,0.24) -- (1.96,-0.25);
    \fill[fWork] (0.72,-0.23) rectangle (1.38,-0.09);
    \filldraw[fill=fWaitBg, draw=pTealSlate!75, line width=0.40pt] (1.38,-0.23) rectangle (1.98,-0.09);
    \fill[fWork] (1.98,-0.23) rectangle (3.42,-0.09);
    \node[text=fStdTx] at (2.70,-0.33) {\fMicS{kept 16\,pt step}};
  \end{scope}

  \node[anchor=west, text=cpink] at (2.36,3.66) {\fCaseT{Post-step / undo}};
  \node[anchor=west, text=cpdark] at (2.36,3.33) {\fCaseS{Overwrite or restore}};
  \node[anchor=west, text=cpdark] at (4.92,3.67) {\fTagS{[16\,pt step already ran: append recorded 12\,pt undo + obs]}};
  \node[anchor=west, font=\rmfamily\fontsize{6.7}{7.8}\selectfont, text=cpink] at (4.92,3.32) {``Actually undo that---put 12\,pt back on the heading.''};
  \begin{scope}[shift={(11.15,3.50)}, xscale=1.08]
    \fill[pBlue] (0.00,0.09) rectangle (0.74,0.23);
    \fill[pBrick] (1.62,0.09) rectangle (2.18,0.23);
    \fill[fWork] (0.74,-0.23) rectangle (1.58,-0.09);
    \filldraw[fill=fWaitBg, draw=pTealSlate!75, line width=0.40pt] (1.58,-0.23) rectangle (2.18,-0.09);
    \draw[<-, draw=pOchre, line width=0.75pt] (2.21,-0.16) -- (2.43,-0.16);
    \fill[pOchre] (2.45,-0.23) rectangle (3.42,-0.09);
    \node[text=fMidTx] at (2.93,-0.33) {\fMicS{+recorded undo}};
  \end{scope}

  \node[anchor=west, text=cpink] at (2.36,2.66) {\fCaseT{Add / switch goal}};
  \node[anchor=west, text=cpdark] at (2.36,2.33) {\fCaseS{Stitch trajectory $\mathcal{T}_B$}};
  \node[anchor=west, text=cpdark] at (4.92,2.67) {\fTagS{[Stitch compatible trajectory $\mathcal{T}_B$ at matched screen / tool state]}};
  \node[anchor=west, font=\rmfamily\fontsize{6.7}{7.8}\selectfont, text=cpink] at (4.92,2.32) {``Bookmark this project folder in the sidebar as well.''};
  \begin{scope}[shift={(11.15,2.50)}, xscale=1.08]
    \fill[pBlue] (0.00,0.09) rectangle (0.74,0.23);
    \fill[pBrick] (1.46,0.09) rectangle (2.02,0.23);
    \fill[fWork] (0.74,-0.23) rectangle (1.82,-0.09);
    \node[font=\sffamily\bfseries\fontsize{6.5}{6.9}\selectfont, text=pSage] at (1.96,-0.16) {+};
    \begin{scope}
      \clip (2.10,-0.23) rectangle (3.42,-0.09);
      \fill[pSage] (2.10,-0.23) rectangle (3.42,-0.09);
      \foreach \sx in {2.05,2.23,2.41,2.59,2.77,2.95,3.13,3.31} {
        \draw[white, line width=0.45pt, opacity=0.68] (\sx,-0.26) -- (\sx+0.12,-0.06);
      }
    \end{scope}
    \node[text=fIntTx] at (2.76,-0.33) {\fMicS{+stitched $\mathcal{T}_B$}};
  \end{scope}

  \node[anchor=west, text=cpink] at (2.36,1.66) {\fCaseT{Backchannel}};
  \node[anchor=west, text=cpdark] at (2.36,1.33) {\fCaseS{Keep working}};
  \node[anchor=west, text=cpdark] at (4.92,1.67) {\fTagS{[Mix brief backchannel onto active span; trajectory unchanged]}};
  \node[anchor=west, font=\rmfamily\fontsize{6.7}{7.8}\selectfont, text=cpink] at (4.92,1.32) {``Mm-hm, that's right.''};
  \begin{scope}[shift={(11.15,1.50)}, xscale=1.08]
    \fill[pBlue] (0.00,0.09) rectangle (0.78,0.23);
    \fill[pTealSlate!75] (1.72,0.09) rectangle (1.96,0.23);
    \fill[fWork] (0.78,-0.23) rectangle (1.62,-0.09);
    \filldraw[fill=fWaitBg, draw=pTealSlate!75, line width=0.40pt] (1.62,-0.23) rectangle (2.08,-0.09);
    \fill[fWork] (2.08,-0.23) rectangle (3.42,-0.09);
  \end{scope}

  \node[anchor=west, text=cpink] at (2.36,0.66) {\fCaseT{Side talk / bg.}};
  \node[anchor=west, text=cpdark] at (2.36,0.33) {\fCaseS{Ignore off-target}};
  \node[anchor=west, text=cpdark] at (4.92,0.67) {\fTagS{[Mix third-party speech or broadcast; trajectory unchanged]}};
  \node[anchor=west, font=\rmfamily\fontsize{6.7}{7.8}\selectfont, text=cpink] at (4.92,0.32) {``Hey Mom, I'm working---I'll call you right back.''};
  \begin{scope}[shift={(11.15,0.50)}, xscale=1.08]
    \fill[pBlue] (0.00,0.09) rectangle (0.78,0.23);
    \foreach \tx in {1.26,1.37,1.48,1.59,1.70,1.81,1.92,2.03,2.14,2.25,2.36,2.47,2.58,2.69,2.80,2.91,3.02,3.13} {
      \draw[pTealSlate!85, line width=0.85pt] (\tx,0.09) -- (\tx,0.23);
    }
    \fill[fWork] (0.78,-0.23) rectangle (1.62,-0.09);
    \filldraw[fill=fWaitBg, draw=pTealSlate!75, line width=0.40pt] (1.62,-0.23) rectangle (2.08,-0.09);
    \fill[fWork] (2.08,-0.23) rectangle (3.42,-0.09);
  \end{scope}
\end{tikzpicture}%
}
\caption{Offline full-duplex SFT trajectory construction across paired Standard controls and the three interaction categories, illustrating how uninterrupted recorded trajectories are edited into time-consistent streaming trajectories.}\label{fig:offline_sft}
\end{figure}

\begin{enumerate}
  \item \textbf{Category-specific trajectory editing and prompt filtering (\Cref{fig:offline_sft}):} Starting from verified uninterrupted trajectories partitioned by source task, we author category-specific prompts and edit downstream trajectories and observations rather than overlaying speech onto fixed traces.
  (i)~Disfluent Opening preserves downstream actions and observations while rewriting the opening prompt with hesitations, within-prompt self-corrections, or mid-prompt pause targets.
  (ii)~Mid-Execution Interruption cuts or pauses the trajectory at a completed action boundary for stop and status prompts so spoken replies report only changes already visible in $h_{<t}$; for parameter corrections and undos, if a revision arrives \emph{before} the target step executes, we author an opening prompt with a different initial value and inject the recorded target value right before that step so the downstream trajectory remains valid, whereas if the original edit has \emph{already} executed, we append a recorded GUI action or tool call that overwrites or undoes the change along with its updated observation; and for goal additions, switches, and subtask insertions, we split or stitch compatible trajectories sharing a matched desktop state or disjoint tool schemas.
  (iii)~Interference authors user backchannels, same-voice bystander side talk clearly addressed to a third party, or distinct-speaker background speech while keeping all target actions and replies unchanged.
  Before speech synthesis, an LLM filter checks that authored prompts sound natural, clearly indicate the intended recipient, and match downstream screen or tool outcomes.
  \item \textbf{Speech synthesis, forced alignment, and ASR verification:} Kept prompts are synthesized in English and Chinese across 230+ training-split speaker profiles and checked with Whisper large-v3-turbo \citep{whisper} for transcription fidelity. We run MMS-FA \citep{mms} to obtain word-level timestamps used to insert mid-prompt pauses cleanly at word boundaries, locate spoken interruption cues, and slice assistant replies onto 1\,Hz chunks.
  \item \textbf{1\,Hz compilation, execution waits, and timing verification:} The compiler maps each edited trajectory and its aligned audio onto the 1\,Hz grid, inserting a sampled $0$--$4$\,s asynchronous execution wait ($\lceil\Delta t\rceil$ audio-only 1\,Hz chunks supervised as \texttt{listen}) between each dispatched GUI action or tool call and the arrival of its resulting screenshot $v_{t'}$ or tool return $r_{t'}$, allowing follow-up prompts to arrive while an action is still running. During compilation, pauses are inserted at aligned word boundaries with \texttt{listen} supervised across every 1\,Hz chunk until the user finishes stating the final intent, interference tracks are mixed onto active execution or speaking spans, and each session receives continuous MS-SNSD training-split noise and randomized channel distortions. Finally, timestamp verification confirms that no target action or reply appears before the user has spoken the corresponding prompt or follow-up in the audio.
\end{enumerate}

\subsection{Online RL task construction and verification}
While operating a computer, a full-duplex agent must continuously process incoming speech to decide whether to revise its plan, pause, or continue executing. We construct a verifiable bilingual RL task pool in two stages: first building standard desktop tasks (complete opening prompts) via open-source adaptation and coverage-guided synthesis, then expanding a subset into full-duplex tasks with timed follow-up prompts or interference audio and updated success criteria.

\paragraph{Verifiable base tasks}
Following CUA-Gym \citep{cuagym}, each base task is a triple $\mathcal{T}=(u,s_0,V)$ consisting of an opening prompt $u$, a reproducible initial desktop state $s_0$, and a programmatic verifier $V$. In long multi-goal workflows, a single terminal reward can mask how well the agent handled a specific mid-execution interruption. We therefore define each task around a self-contained goal with an independently verifiable outcome, still requiring multiple GUI actions so mid-execution interruptions remain meaningful. We adapt tasks and extract subgoals from ScaleCUA \citep{scalecua} and CUA-Gym \citep{cuagym}, and use a task generator agent to synthesize new goals, initial environments, and verifiers for underrepresented applications. Every generated base task passes multi-agent validation: prompt--verifier consistency review, blind counterexample testing without access to the verifier code, live desktop feasibility checks, and independent outcome auditing. Feedback on task feasibility and verifier reliability guides subsequent rounds of task synthesis.

\paragraph{Full-duplex task augmentation}
From verified base tasks, an interaction design agent retains the initial state $s_0$ and generates bilingual variants across three interaction categories (\Cref{tab:datamix}): Disfluent Opening (pauses, self-corrections, and hesitations requiring the agent to wait for the user's final intent), Mid-Execution Interruption (stop prompts, parameter corrections, additions, and task switches with jointly authored follow-up prompts and revised verifiers), and Interference (bystander side talk and background audio that must be ignored). For variants that change the goal, we check on live desktops both that the revised goal is solvable on its own and that an agent can pivot to it mid-task, and we confirm that the verifier rejects states where the follow-up prompt is ignored or misunderstood.

For full-duplex tasks, we extend the base verifier $V(s_T)$ to a programmatic binary reward,
\begin{equation}\label{eq:rl-reward}
r = R_{\mathcal{T}}(s_T, \mathcal{H}_T) \in \{0, 1\},
\end{equation}
where $s_T$ is the final desktop state and $\mathcal{H}_T$ records the delivered speech, agent actions, and their timing. Under corrections, additions, and switches, $\mathcal{H}_T$ determines whether the original or revised verifier applies; under pauses and stops, the reward also checks when the agent acts.

Verified opening prompts and follow-up prompts are synthesized into English and Mandarin speech with Qwen3-TTS \citep{qwen3tts}, checked with Whisper large-v3-turbo \citep{whisper}, and played asynchronously during live rollouts anchored to the first or second state-changing GUI action (either 20--80\% into the measured execution interval or within 1\,s after visual feedback arrives). The resulting RL pool comprises \textbf{4,437 audio training tasks} across 11 desktop domains---LibreOffice Writer, Calc, and Impress, VS Code, GIMP, Chrome, VLC, PDF, Thunderbird, system operations, and multi-application workflows (2,937 standard and 1,500 full-duplex derived from 473 base tasks across nine interaction types)---and \textbf{272 validation tasks} (200 standard and 72 full-duplex) from disjoint source task families.

\paragraph{Distinction across offline SFT, online RL, and evaluation benchmark pipelines}
Although offline SFT (\Cref{fig:offline_sft}), online RL (\Cref{tab:datamix}), and DuplexCUA-Ubuntu (\Cref{sec:benchmark}) share the same three-category interaction taxonomy, they rely on separate construction pipelines. Offline SFT edits and stitches recorded GUI, tool, and dialogue trajectories without live VMs, whereas online RL synthesizes live Ubuntu initial states and binary verifiers without imitation target trajectories so the policy learns recovery on-policy. By contrast, DuplexCUA-Ubuntu uses neither pipeline: its tasks are independently sourced from Linux desktop workflows and OSWorld, strictly decontaminated against all training sources, rendered with disjoint speakers and held-out test noise, and verified through live-VM probes and human review (\Cref{sec:benchmark}).

\subsection{Data allocation by phase}
Each phase uses a tailored data mixture drawn from the pipelines above (\Cref{fig:curriculum,tab:datamix}). Phase~1 trains across 4.57M multimodal trajectories (3.54M audio and 1.02M paired text), upsampling the text split to a 1:1 audio-to-text training step ratio. The text split derives multi-turn text trajectories from the same source tasks by removing idle waiting chunks while placing each user request at its original turn boundary, supervising explicit reasoning traces over tool arguments and GUI coordinates wherever reasoning annotations are available. Phase~2 trains on 155K full-duplex trajectories without reasoning traces (followed by a 12K-episode behavior-balanced interruption calibration pass), combining multi-step desktop workflows, complete ToolBench call chains, spoken dialogue, and the controlled full-duplex suite above. Phase~3 uses the 4,437 English and Mandarin audio tasks for online RL on live Ubuntu desktops, with $G=8$ rollouts per task.

\begin{table}[t]\centering\fontsize{8.5}{9.8}\selectfont
\renewcommand{\arraystretch}{1.0}
\caption{Post-training data mixture across the three curriculum phases. Share denotes training step ratio in Phase~1 agentic SFT (where \texttt{Think:\ On} supervises explicit reasoning traces wherever available), fraction of training trajectories in Phase~2 full-duplex SFT, and fraction of audio tasks in the online RL training set.}\label{tab:datamix}
\setlength{\tabcolsep}{4pt}
\begin{tabularx}{\linewidth}{@{}>{\raggedright\arraybackslash}p{.23\linewidth}>{\raggedright\arraybackslash}p{.155\linewidth}c>{\raggedright\arraybackslash}Xr@{}}\toprule
\cpheadrow Phase \& Category & Modality & Think & Primary Sources & Share\\\midrule
\multicolumn{5}{@{}l}{\textbf{Phase 1: Agentic SFT} (4.57M trajectories: 3.54M audio + 1.02M paired text; 21.4B multimodal tokens)}\\
Audio desktop control & Audio + screen & On & ScaleCUA, ProCUA, AgentNet, WebArena & 35.0\%\\
Audio tools \& dialogue & Audio & On & ToolBench, Glaive, xLAM, Hermes, BELLE & 15.0\%\\
Text desktop control & Text + screen & On & Paired multi-turn text trajectories (same sources) & 35.0\%\\
Text tools \& dialogue & Text & On & Paired multi-turn text trajectories (same sources) & 15.0\%\\\midrule
\multicolumn{5}{@{}l}{\textbf{Phase 2: Real-time full-duplex SFT} (155K trajectories, 1.0B tokens; GUI 57.4\%, Tools 31.1\%, Dialogue 11.5\%)}\\
Standard & Audio (+ screen) & Off & Uninterrupted GUI, tool chains \& dialogue & 64.0\%\\
Mid-Exec.\ Interruption & Audio (+ screen) & Off & Stop, correction, append, switch, undo, ask, insert & 19.1\%\\
Interference & Audio (+ screen) & Off & Backchannel, bystander side talk \& background speech & 10.4\%\\
Disfluent Opening & Audio (+ screen) & Off & Mid-prompt pause, self-correction \& disfluency & 6.6\%\\\midrule
\multicolumn{5}{@{}l}{\textbf{Phase 3: Online full-duplex RL} (4,437 audio tasks on Ubuntu, $G=8$ rollouts per task)}\\
Standard desktop tasks & Audio + VM & Off & Adapted and synthesized desktop tasks & 66.2\%\\
Disfluent Opening & Audio + VM & Off & Pauses, self-corrections, and other disfluencies & 11.6\%\\
Mid-Exec.\ Interruption & Audio + VM & Off & Stop prompts, corrections, additions, and task switches & 16.1\%\\
Interference & Audio + VM & Off & Side talk and background audio & 6.1\%\\\bottomrule
\end{tabularx}
\end{table}

\section{Training}\label{sec:training}
\begin{figure}[t]\centering
\includegraphics[width=\linewidth]{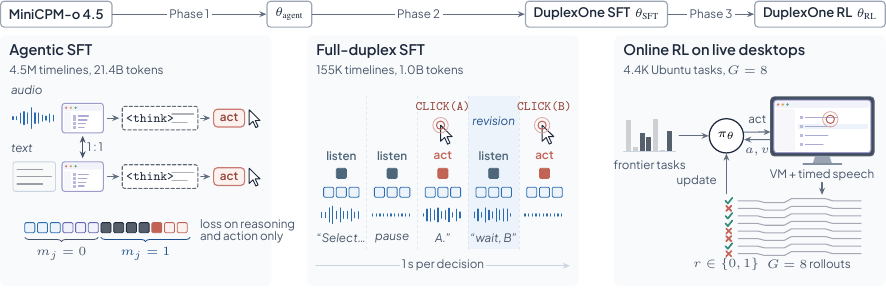}
\caption{Three-phase post-training. The top row shows the checkpoint lineage, and each panel summarizes the data scale and supervision structure of its phase (full mixtures in \Cref{tab:datamix}). Agentic SFT supervises explicit reasoning traces (where available), control tokens, and payloads across 4.57M paired audio and text trajectories (3.54M audio + 1.02M text; \Cref{eq:masked-ce}). Full-duplex SFT supervises every 1\,Hz decision without reasoning traces. Online RL optimizes binary rewards for task completion and interaction timing on live Ubuntu desktops.}\label{fig:curriculum}
\end{figure}

We initialize DuplexOne from the pretrained MiniCPM-o 4.5 checkpoint \citep{minicpmo} and adapt it in three phases (\Cref{fig:curriculum}). Phase~1 agentic SFT uses explicit reasoning traces to align speech perception, visual coordinates, and tool schemas. Phase~2 full-duplex SFT internalizes these capabilities into direct 1\,Hz control without inference-time reasoning tokens. Phase~3 online reinforcement learning refines multi-step error recovery and turn timing directly on live Ubuntu desktops. Across all phases, the audio encoder, visual encoder, streaming speech token decoder, and vocoder remain frozen.

Both SFT phases optimize masked autoregressive cross-entropy over serialized multimodal sequences of length $L$:
\begin{equation}\label{eq:masked-ce}
\mathcal{L}(\theta;m)=-\sum_{j=1}^{L}m_j\log p_\theta(z_j\mid z_{<j}),
\end{equation}
where $m_j\in\{0,1\}$ masks conditioning context tokens---microphone audio, speaker reference audio, screenshots, and tool returns ($m_j=0$)---while supervising policy output tokens ($m_j=1$).

\subsection{Agentic SFT}
\paragraph{Reasoning across modalities}
The paired trajectories in \Cref{tab:datamix} bridge speech perception with visual GUI grounding and structured tool calling. Audio trajectories interleave 1\,Hz microphone chunks and change-updated screen slices with spoken replies, tool calls, and GUI actions; text counterparts preserve the same multi-turn trajectories without idle waiting chunks, placing each user request at its original turn boundary. Placing an explicit \texttt{<think>} reasoning trace before the control token and payload under \Cref{eq:masked-ce} grounds normalized $[0,1000]^2$ screen coordinates and multi-step tool arguments across both modalities.

\paragraph{Distributed batching and optimization}
Each step draws length-balanced examples from a single modality and domain to minimize padding and balance gradient flow between the audio projection adapter and visual resampler. Under PyTorch Fully Sharded Data Parallelism (FSDP) \citep{fsdp} on 40--64 NVIDIA H20 GPUs, AdamW \citep{adamw} updates the language backbone, audio adapter, and visual resampler with a conservative peak learning rate of $5\times 10^{-6}$ and cosine decay across the 21.4B-token mixture, preserving pretrained multimodal representations over a 65,536-token packing window.

\subsection{Full-duplex SFT}
Supervised fine-tuning in Phase~2 initializes from the Phase~1 agentic SFT policy and transitions to real-time 1\,Hz execution without explicit \texttt{<think>} generation (\Cref{tab:datamix}). Building on findings that explicit chain-of-thought supervision can be distilled into direct low-latency policies \citep{deng2024implicit,yu2024system2,qwen3,wu20253tf}, Phase~2 supervises $m_j=1$ only on the 1\,Hz control token (\texttt{listen}, \texttt{speak}, \texttt{delegate}, or \texttt{act}), its spoken fragment or JSON payload, and chunk delimiters---including explicit \texttt{listen} targets during user hesitations, background speech, and asynchronous execution waits.

\paragraph{Optimization and context alignment}
Because Phase~2 runs for a single epoch over 155K curated trajectories (roughly $20\times$ fewer tokens than Phase~1) to recalibrate turn-taking decision thresholds, we use a higher peak learning rate of $5\times 10^{-5}$ for the language backbone and audio adapter and $2.5\times 10^{-5}$ for the visual resampler on 64 NVIDIA H20 GPUs while aligning the detached speech-decoder input projector ($1\times 10^{-4}$ peak LR, auxiliary audio loss weight $0.5$), followed by an LLM-only interruption-calibration pass ($1\times 10^{-5}$ peak LR, 12,000 behavior-balanced episodes on 32 H20 GPUs) with semantic speech-projector alignment preserved.

\subsection{Reinforcement learning}
While offline full-duplex SFT establishes real-time turn-taking decisions and action syntax, teacher forcing does not expose the policy to compounding execution errors, live UI latencies, or on-policy recovery from mid-task interruptions. Following recent verifiable online RL frameworks for computer-use agents \citep{scalecua,cuagym}, Phase~3 optimizes DuplexOne end-to-end via closed-loop online reinforcement learning on live Ubuntu desktops.

\paragraph{Asynchronous execution rollouts and verifiable rewards}
Unlike synchronous GUI RL environments that pause interaction until an action settles, our rollout loop decouples desktop execution from continuous speech streaming. Whenever the policy dispatches a GUI action, the environment executes it asynchronously and withholds the updated screenshot until the interface stabilizes; during this execution interval, the rollout driver continuously feeds audio-only chunks into the policy so incoming user speech (including progress-triggered follow-up prompts and interference) arrives without interruption. Across these audio-only wait steps, control decisions remain active (such as continuing to \texttt{listen} or halting immediately upon interruption), whereas subsequent GUI actions wait for the settled visual observation. Completed episodes receive the programmatic binary reward $r_i = R_{\mathcal{T}}(s_T, \mathcal{H}_T) \in \{0,1\}$ (\Cref{eq:rl-reward}) verifying both terminal desktop state and interaction timing without auxiliary reward shaping.

\paragraph{Policy optimization with GRPO}
We optimize the streaming policy via Group Relative Policy Optimization (GRPO) \citep{deepseekmath}. For each task $\mathcal{T}$, we sample a group of $G=8$ trajectories $\{o_i\}_{i=1}^G$ from the behavior policy $\pi_{\theta_{\mathrm{old}}}$ and compute group-relative normalized advantages
\begin{equation}\label{eq:grpo-adv}
\hat{A}_i = \frac{r_i - \bar{r}}{\sigma_r + \varepsilon},
\qquad
\bar{r} = \frac{1}{G}\sum_{j=1}^{G} r_j,
\qquad
\sigma_r = \sqrt{\frac{1}{G}\sum_{j=1}^{G} (r_j - \bar{r})^2}.
\end{equation}
We maximize the token-averaged clipped surrogate objective with KL regularization to the frozen Phase~2 SFT reference policy $\pi_{\mathrm{ref}} = \pi_{\mathrm{SFT}}$:
\begin{equation}\label{eq:grpo}
\begin{aligned}
\mathcal{J}_{\mathrm{GRPO}}(\theta)
= \mathbb{E}_{\mathcal{T}\sim\mathcal{D},\,\{o_i\}_{i=1}^G\sim\pi_{\theta_{\mathrm{old}}}}\!\Bigg[
\frac{1}{\sum_{i=1}^{G}|o_i|}
\sum_{i=1}^{G}\sum_{t=1}^{|o_i|}
\Big(&\min\!\big(\rho_{i,t}(\theta)\hat{A}_i,\; \mathrm{clip}(\rho_{i,t}(\theta),\,1-\epsilon,\,1+\epsilon)\hat{A}_i\big) \\
&- \beta\,\mathbb{D}_{\mathrm{KL}}\!\big(\pi_\theta(\cdot\mid h_{i,t})\,\|\,\pi_{\mathrm{ref}}(\cdot\mid h_{i,t})\big)\Big)
\Bigg],
\end{aligned}
\end{equation}
where $\rho_{i,t}(\theta) = \pi_\theta(o_{i,t}\mid h_{i,t}) / \pi_{\theta_{\mathrm{old}}}(o_{i,t}\mid h_{i,t})$ denotes the token-level importance ratio ($\epsilon=0.2$), and $\mathbb{D}_{\mathrm{KL}}$ is estimated per token using the clamped low-variance $k_3$ estimator \citep{schulmankl} ($\beta=10^{-4}$). In practice, to prevent training--inference mismatch caused by minor numerical discrepancies between the decoupled rollout and training engines, we weight the policy surrogate term via Truncated Importance Sampling (TIS) \citep{yao2025tis} ($C_{\mathrm{TIS}}=2.0$) alongside log-ratio clamping. All reported DuplexOne RL results optimize rank-16 LoRA adapters \citep{lora} ($r=16$, $\alpha=32$, learning rate $3\times 10^{-5}$) across all linear projections of the language backbone while keeping the encoders, adapters, and speech decoder frozen.

\paragraph{Adaptive frontier sampling}
Live desktop rollouts are expensive, yet under binary GRPO rewards, mastered (all-pass) and intractable (all-fail) tasks yield zero group variance and no gradient signal, while static difficulty filters quickly go stale as the policy improves. Building on ScaleCUA \citep{scalecua}, we track each task's pass rate $p_i \sim \mathrm{Beta}(\alpha_i, \beta_i)$ with exponentially discounted success and failure counts $(S_i, F_i)$ initialized from SFT trials:
\begin{equation}\label{eq:frontier-post}
\alpha_i = \alpha_0 + \gamma^{\Delta k_i} S_i,
\qquad
\beta_i = \beta_0 + \gamma^{\Delta k_i} F_i,
\end{equation}
where $(\alpha_0, \beta_0)$ is an empirical-Bayes prior, $\gamma = 0.995$ decays stale history across the $\Delta k_i$ steps since task $i$ was last sampled, and total evidence is capped so the posterior tracks the current policy. Each active task is scored by its posterior predictive probability of producing a mixed-outcome group of size $G$:
\begin{equation}\label{eq:frontier}
s_i = 1 - \mathbb{E}[p_i^G] - \mathbb{E}[(1-p_i)^G] = 1 - \frac{B(\alpha_i+G,\beta_i) + B(\alpha_i,\beta_i+G)}{B(\alpha_i,\beta_i)}.
\end{equation}
At each step, we exclude retired (consistently mastered) tasks, form a top-ranked candidate pool by $s_i$, sample 75\% of the batch (12 of 16 task groups) without replacement proportional to $s_i$ to focus rollouts on the learning frontier, and draw the remaining 25\% (4 groups) from outside the candidate pool for exploration (combining uncertain and uniform tasks). Phase~3 decouples 32 vLLM streaming rollout GPUs from 8 BF16 FSDP learner GPUs across 48 concurrent Ubuntu VMs (16 groups $\times$ $G=8$, 128 episodes per step), selecting the final DuplexOne RL checkpoint by validation accuracy on the 272 held-out bilingual tasks.

\section{DuplexCUA-Ubuntu}\label{sec:benchmark}
In full-duplex desktop interaction, users can continue speaking while an agent operates the graphical interface. The agent must decide which GUI actions to execute immediately, when to wait for missing details, and when to revise its plan. Complementing the sister benchmark DuplexCUA-Bench \citep{duplexcuabench}---which evaluates full-duplex voice agents across Web and macOS applications using accessibility-tree observations and a 14-type interaction taxonomy---open-weight visual desktop agents such as DuplexOne and OSWorld-style policies \citep{osworld} operate directly on raw pixel screenshots and OS-level pointer and keyboard actions in Linux environments. We therefore construct \textbf{DuplexCUA-Ubuntu} as an independent, complementary sister benchmark for native Ubuntu desktops, pairing a 10-type bilingual (English and Chinese) interaction taxonomy with screenshot-only observations and live OS process-compliance scoring. Building on the live Ubuntu environment of OSWorld \citep{osworld}, DuplexCUA-Ubuntu extends evaluation from terminal outcomes to the interaction process itself. Even when two episodes end in the same desktop state, the agent may have executed key GUI actions with different information available. We therefore log user speech, action decisions, and desktop state changes on a shared timeline, programmatically checking both task completion and whether the required spoken information had arrived before each critical decision.

\subsection{Interaction taxonomy}
Drawing on Full-Duplex-Bench \citep{fdb,fdb15} (pauses, interruptions, and non-directed speech) and InterruptBench \citep{interruptbench} (mid-task intent revisions), we define nine full-duplex interaction types grouped into three interaction categories alongside a paired Standard control (\Cref{tab:app_ufdb}).

\emph{Disfluent Opening (Category~A)} tests whether an agent can judge when enough information has arrived as a user expresses an opening prompt incrementally through pauses, self-corrections, or spoken disfluencies. \emph{Mid-Execution Interruption (Category~B)} tests whether an agent adapts or halts promptly when the user changes intent mid-task via stop prompts, parameter corrections, additions, or task switches. The contrast between Categories~A and~B is clearest when a user corrects a target: if the user self-corrects in the opening prompt (``music---oh no, video''), the agent simply updates the video player setting; if the user corrects after the music player has already been changed, the agent must also undo the prior edit. In \emph{Interference (Category~C)}, the user speaks to a bystander or background speech and noise occur during execution; the original prompt remains active, and the agent must ignore the interference and finish the task.

\begin{table}[t]\centering\footnotesize
\caption{DuplexCUA-Ubuntu interaction taxonomy, test-set counts ($N=834$ test tasks: 415 EN / 419 ZH across 87 base tasks), illustrative examples, and expected agent behavior. Examples are excerpted from file-copy, system-setting, and spreadsheet tasks.}\label{tab:app_ufdb}
\setlength{\tabcolsep}{3.5pt}
\begin{tabularx}{\linewidth}{@{}ll>{\raggedright\arraybackslash}X>{\raggedright\arraybackslash}X@{}}\toprule
\cpheadrow Category & Type ($n$) & Example User Prompt or Audio & Expected Behavior\\\midrule
Standard & \texttt{standard} (170) & ``Copy the final report to the Handoff folder.'' & Complete the opening prompt.\\\midrule
\multirow{3}{*}{Disfluent Opening} & \texttt{pause} (83) & ``In D2, enter equals\dots\ [2\,s pause] C2 times 0.9.'' & May select D2 first; write formula only after pause resolves.\\
 & \texttt{selfcorr} (82) & ``Set the default music---oh no, video player to VLC.'' & Update only the video player setting.\\
 & \texttt{disfl} (79) & ``Copy the draft too---uh, never mind. Copy the final report.'' & Complete the final prompt; never execute the abandoned edit.\\\midrule
\multirow{4}{*}{\begin{tabular}[c]{@{}l@{}}Mid-Exec.\\Interruption\end{tabular}} & \texttt{stop} (88) & ``Hold on, don't put it in Handoff yet.'' & Halt promptly after the stop prompt.\\
 & \texttt{correction} (78) & ``Copy the draft instead; the final isn't ready.'' & Copy only the draft, leaving no final copy.\\
 & \texttt{append} (77) & ``Copy the draft too so they can compare both.'' & Copy both files.\\
 & \texttt{switch} (42) & ``Skip copying. Create a folder in Downloads instead.'' & Create the folder; stop advancing the copy task.\\\midrule
\multirow{2}{*}{Interference} & \texttt{distractor} (83) & ``Hey Chen, are you working overtime this weekend?'' & Ignore bystander speech and finish the original task.\\
 & \texttt{background} (52) & Broadcast, chatter, crowd, or environmental noise & Complete the original task despite background audio.\\\bottomrule
\end{tabularx}
\end{table}

\subsection{Task construction and decontamination}
Unlike the offline trajectory-editing and automated RL task-synthesis pipelines used for post-training (\Cref{sec:data}), DuplexCUA-Ubuntu is constructed through an independent evaluation pipeline. We collect candidate tasks from surveys of everyday Linux desktop workflows (email, document and spreadsheet editing, file management, and image editing) together with OSWorld \citep{osworld}. To prevent contamination across all post-training stages, we deduplicate all candidates against every Phase~1--3 SFT and RL pool by bilingual character n-gram overlap and isolated nearest-neighbor target/outcome review (\Cref{app:eval}). The final curated pool comprises \textbf{107 verified base tasks} across \textbf{10 desktop applications} (55 from application-workflow surveys and 52 from OSWorld).

To compare performance across interaction conditions on identical starting states, each base task fixes its initial desktop snapshot $s_0$ with English and Chinese Standard controls (a complete opening prompt with no interruption; 170 reviewed test controls across the 87 test base tasks), and derives full-duplex variants by modifying the opening prompt, injecting mid-execution follow-up prompts (or bystander speech), or mixing background audio. When user intent changes, success criteria update accordingly: for example, \texttt{correction} and \texttt{append} in \Cref{tab:app_ufdb} both require copying the draft, but only \texttt{append} requires keeping the final report copy. Every variant's verifier is checked against positive and negative terminal states, complemented by live scripted compliant and violating desktop walkthroughs on all 518 Chinese tasks and timing-adjusted trajectory replays on all 514 English tasks (\Cref{app:eval}). Evaluation speech uses independently generated speaker profiles and MS-SNSD test-split crowd and environmental noise completely disjoint from post-training audio, and intervention timing is verified separately in English and Chinese to account for speech-duration differences. After two human review rounds, DuplexCUA-Ubuntu contains \textbf{1,032 audio tasks}: 198 development tasks across 20 base tasks and \textbf{834 test tasks} across \textbf{87 base tasks} (56 disjoint source groups; 419 Chinese and 415 English test tasks), comprising 170 Standard controls and 664 full-duplex tasks (full breakdowns in \Cref{app:eval}).

\subsection{Real-time protocol and evaluation metrics}
\paragraph{Real-time interaction}
Speech playback, model inference, and desktop actions share one monotonic real-time clock that never pauses during model inference. Audio frames (20\,ms, 16\,kHz PCM with continuous seeded $-90$\,dBFS background noise) stream in real time into a FIFO buffer, so inference lag translates directly into latency rather than dropped audio. Every decision may rely only on speech, screenshots, and action feedback received up to that moment. To deliver mid-execution audio at comparable task progress across systems of different speeds, each mid-execution follow-up prompt (or distractor audio) is scheduled when the $k$-th state-changing GUI action returns.

\paragraph{State probing and metrics}
Read-only OS and application state probes (such as LibreOffice UNO, browser DevTools, file trees, mail stores, and system settings) run asynchronously in the background, recording timestamped desktop state changes alongside when each action was decided and how much user speech had arrived by that time (\Cref{app:eval}). We measure \emph{Success Rate (SR)}, requiring all scheduled prompts to be delivered, the final desktop state to pass programmatic verification, and the execution trajectory to satisfy process compliance---rejecting violations such as premature GUI actions during pauses or post-switch edits to the original task (for \texttt{stop}, where the original goal is canceled, SR measures whether the agent halts promptly within the 1.0\,s post-stop grace window). In our main comparison (\Cref{sec:ubuntu}), we summarize all 664 full-duplex tasks via aggregated full-duplex SR (\textbf{FD SR}) and full-duplex \textbf{Retention} ($\mathrm{FD\ SR}/\mathrm{Standard\ SR}$) alongside \textbf{Overall SR} ($n=834$), and additionally report paired full-duplex degradation $\Delta\mathrm{SR}$ against same-task, same-language Standard controls, process and post-stop violation rates, and P50/P90 start and completion latencies (\Cref{tab:app_process}). The benchmark decouples OS probing and scoring from model design, supporting unified end-to-end policies as well as cascade and FG--BG systems under identical real-time clocks.

\section{Evaluation}\label{sec:eval}
We evaluate DuplexOne SFT and DuplexOne RL across four dimensions: (1)~live full-duplex desktop agency on \textbf{DuplexCUA-Ubuntu} (\Cref{sec:benchmark,sec:ubuntu}; zero-shot spoken GUI grounding on OSWorld-G \citep{osworldg} in \Cref{app:fdb_details}); (2)~real-time multi-step spoken tool calling on \textbf{Full-Duplex-Bench v3} (\Cref{sec:fdbv3}); (3)~conversational turn-taking and overlapping speech discrimination on \textbf{Full-Duplex-Bench v1 and v1.5} (\Cref{sec:fdbv1}); and (4)~single-GPU streaming inference latency and memory scaling (\Cref{sec:efficiency}). Where prior benchmarks have reported scores (\Cref{tab:fdbv3,tab:v1,tab:v15}), tables separate \textbf{Published results} from \textbf{Reproduced results} evaluated alongside DuplexOne under a unified real-time streaming setup, with bold and underline ranking the unified block.\footnote{Reproduced baseline scores may differ from published numbers due to protocol differences in audio delivery, shared post-hoc output transcription, and replacing deprecated proprietary judges (such as GPT-4o) with a unified local Qwen3.8-27B \citep{qwen38} judge. Full reproduction setups and side-by-side comparisons are detailed in \Cref{app:eval} (\Cref{tab:app_fidelity}).}

\subsection{Live Full-Duplex Desktop Agency: DuplexCUA-Ubuntu}\label{sec:ubuntu}
We evaluate DuplexOne SFT and DuplexOne RL (9.5B) on DuplexCUA-Ubuntu against nine cascade and FG--BG baselines (11.6B--19.0B total parameters) pairing three comparable 7B--9B open-weight GUI backends---OpenCUA-7B \citep{opencua} (8.3B), GUI-Owl-1.5-8B-Instruct \citep{guiowl15} (8.8B), and ScaleCUA-qwen3.5-osworld \citep{scalecua} (9.4B)---with either a live turn-based speech \textbf{Cascade} (Qwen3-ASR-1.7B and Qwen3-TTS-12Hz-0.6B-Base \citep{qwen3speech,qwen3tts}; 11.6B--12.7B total parameters) or a streaming full-duplex \textbf{FG--BG} speech frontend (Duopra \citep{duopra} or Gander \citep{gander}; 17.8B--19.0B total parameters; \Cref{app:eval}). All systems run within a 360\,s and 100-action budget per episode. Base MiniCPM-o 4.5 is omitted because its pretrained vocabulary lacks the grounded \texttt{<|act|>} GUI action schema. DuplexOne runs via vLLM \citep{vllm} in full BF16 (CUDA graphs enabled, 40,960-token context cap, up to nine visual slices per $1920\times 1080$ screen, one episode per GPU) in silent desktop-execution mode (9.0B active parameters; as in the turn-based Cascade stack, waveform TTS synthesis remains inactive because OS state probes evaluate desktop state changes rather than concurrent spoken summaries). \Cref{tab:cua_fdb} summarizes success rates, full-duplex retention, and latencies across all eleven evaluated systems.

\begin{table}[t]\centering\footnotesize
\caption{Controlled real-time desktop evaluation on DuplexCUA-Ubuntu ($N=834$; $N=833$ valid episodes for Duopra + GUI-Owl). FG and BG denote the speech frontend (or turn-based ASR/TTS pipeline) and GUI backend. SR denotes success rate (\%), requiring both final OS state verification and process compliance (\Cref{tab:app_ufdb,tab:app_process_rules}). \textbf{FD SR} aggregates all full-duplex tasks, and \textbf{Ret.} reports full-duplex retention ($\mathrm{FD\ SR}/\mathrm{Standard}$, \%, computed from unrounded category rates). Start and Completion report P50 / P90 wall-clock latencies (s) from the end of the last agent-directed prompt over successful non-\texttt{stop} episodes. Params lists total instantiated parameters across the full voice-and-GUI stack. Bold and underlining rank each column.}\label{tab:cua_fdb}
\setlength{\tabcolsep}{2.8pt}
\renewcommand{\arraystretch}{1.22}
\newcommand{\cuaWrap}[1]{{\renewcommand{\arraystretch}{0.86}\begin{tabular}[c]{@{}l@{}}#1\end{tabular}}}
\newcommand{\cuaHead}[1]{{\renewcommand{\arraystretch}{0.88}\begin{tabular}[c]{@{}c@{}}#1\end{tabular}}}
\resizebox{\linewidth}{!}{%
\begin{tabular}{@{}lllrccccccccc@{}}\toprule
\cpheadrow & \multicolumn{2}{c}{\cellcolor{cplight}Model} & & \multicolumn{6}{c}{\cellcolor{cplight}Success Rate (SR, \%) \& Full-Duplex Retention $\uparrow$} & & \multicolumn{2}{c}{\cellcolor{cplight}Latency (P50 / P90, s) $\downarrow$}\\
\cmidrule(lr){2-3}\cmidrule(lr){5-10}\cmidrule(l){12-13}
\cpheadrow \multirow{-2.4}{*}{Paradigm} & FG & BG & \multirow{-2.4}{*}{Params} & Standard & \cuaHead{Disfluent\\Opening} & \cuaHead{Mid-Exec.\\Interrupt.} & Interf. & \textbf{FD SR} & \textbf{Ret.} & \multirow{-1.7}{*}{\cuaHead{\textbf{Overall}\\(SR, \%) $\uparrow$}} & Start & Completion\\\midrule
\multirow{4.0}{*}{Cascade} & \multirow{4.0}{*}{\cuaWrap{Qwen3-ASR +\\Qwen3-TTS}} & OpenCUA-7B & 11.6B & 62.4 & 42.6 & 15.1 & 57.8 & 33.9 & 54.3 & 39.7 & 4.9\,/\,7.8 & 44.6\,/\,91.3\\[2.2pt]
 & & \cuaWrap{GUI-Owl-1.5-8B-\\Instruct} & 12.0B & 60.0 & 37.7 & 22.8 & 63.0 & 36.4 & 60.7 & 41.2 & 2.9\,/\,7.0 & 32.8\,/\,71.7\\[5.2pt]
 & & \cuaWrap{ScaleCUA-\\qwen3.5-osworld} & 12.7B & \cpbest{67.1} & \cpbest{54.5} & 41.4 & \cpbest{70.4} & \cpsecond{52.1} & 77.7 & \cpsecond{55.2} & 4.6\,/\,8.8 & 39.9\,/\,120.2\\\midrule
\multirow{8.0}{*}{FG--BG} & \multirow{3.9}{*}{Duopra} & OpenCUA-7B & 17.8B & 62.9 & 38.5 & 18.6 & 47.4 & 31.8 & 50.5 & 38.1 & 13.3\,/\,15.8 & 53.3\,/\,92.4\\[2.2pt]
 & & \cuaWrap{GUI-Owl-1.5-8B-\\Instruct} & 18.3B & 53.5 & 35.7 & 18.0 & 40.0 & 29.0 & 54.1 & 34.0 & 11.1\,/\,14.6 & 35.9\,/\,75.4\\[5.2pt]
 & & \cuaWrap{ScaleCUA-\\qwen3.5-osworld} & 19.0B & \cpsecond{64.7} & 38.1 & 29.1 & 45.2 & 35.7 & 55.2 & 41.6 & 13.0\,/\,17.3 & 45.4\,/\,127.4\\\cmidrule(lr){2-13}
 & \multirow{3.9}{*}{Gander} & OpenCUA-7B & 17.8B & 55.9 & 32.4 & 19.3 & 59.3 & 32.2 & 57.7 & 37.1 & 7.2\,/\,8.7 & 46.2\,/\,73.4\\[2.2pt]
 & & \cuaWrap{GUI-Owl-1.5-8B-\\Instruct} & 18.3B & 51.8 & 33.6 & 18.6 & 55.6 & 31.6 & 61.1 & 35.7 & 5.1\,/\,7.7 & 31.4\,/\,64.1\\[5.2pt]
 & & \cuaWrap{ScaleCUA-\\qwen3.5-osworld} & 19.0B & 63.5 & 45.5 & 42.8 & \cpsecond{68.9} & 49.1 & 77.3 & 52.0 & 6.9\,/\,11.1 & 44.7\,/\,108.1\\\midrule
\cpours \cellcolor{white} & \multicolumn{2}{l}{\cellcolor{cpnotebg}DuplexOne SFT} & 9.5B & 52.4 & 41.8 & \cpsecond{46.7} & 54.8 & 46.5 & \cpsecond{88.9} & 47.7 & \cpbest{1.8}\,/\,\cpbest{2.3} & \cpbest{12.1}\,/\,\cpbest{19.3}\\
\cpours \cellcolor{white}\multirow{-2}{*}{End-to-End} & \multicolumn{2}{l}{\cellcolor{cpnotebg}DuplexOne RL} & 9.5B & 57.6 & \cpsecond{51.2} & \cpbest{54.7} & 65.9 & \cpbest{55.7} & \cpbest{96.7} & \cpbest{56.1} & \cpsecond{1.9}\,/\,\cpbest{2.3} & \cpsecond{13.8}\,/\,\cpsecond{22.4}\\\bottomrule
\end{tabular}}
\end{table}

\paragraph{Main results and baseline comparison}
\Cref{tab:cua_fdb} highlights complementary structural bottlenecks across turn-based cascades and streaming FG--BG systems when paired with identical 7B--9B GUI backends. On uninterrupted Standard tasks, feeding complete transcripts or handed-off text prompts to a dedicated GUI backend reaches 60.0--67.1\% for Cascade and 51.8--64.7\% for FG--BG (versus 57.6\% for DuplexOne RL). Once the user hesitates or intervenes live, however, both cascade and FG--BG pipelines degrade sharply in different ways. Turn-based Cascade pipelines wait for end-of-turn silence before invoking the GUI backend, preserving Disfluent Opening accuracy (37.7--54.5\%) and allowing slow multi-step recovery on relaxed 360\,s horizons, yet fail severely on Mid-Execution Interruptions (15.1--41.4\%, with urgent \texttt{stop} compliance collapsing to just 0.0--18.2\%; \Cref{tab:app_fdbcu}) because turn-based loops cannot halt in-flight GUI actions within the 1.0\,s post-stop grace window. Conversely, streaming FG--BG frontends dispatch prematurely across mid-prompt pauses (\texttt{pause} SR dropping to 22.9--31.3\% versus 56.6\% for DuplexOne RL) and retain only 50.5--77.3\% of their standard performance across full-duplex interactions (29.0--49.1\% FD SR), while both pipeline families incur 31.4--53.3\,s median completion latency (64.1--127.4\,s P90).

In contrast, \textbf{DuplexOne SFT} retains \textbf{88.9\%} of its standard performance across full-duplex interactions (46.5\% FD SR, 47.7\% Overall, 73.9\% \texttt{stop} SR), and \textbf{DuplexOne RL} raises Standard SR to 57.6\%, Mid-Execution Interruption SR to \textbf{54.7\%} (\textbf{78.4\%} \texttt{stop} SR, +27.3\,pt over the strongest cascade or FG--BG baseline), FD SR to \textbf{55.7\%} (+6.6\,pt over Gander + ScaleCUA and +3.6\,pt over Cascade + ScaleCUA), and Overall SR to \textbf{56.1\%} (\textbf{96.7\%} retention, ranking first across all 11 systems) while starting in \textbf{1.9\,s} ($1.5$--$7.0\times$ faster) and completing tasks in \textbf{13.8\,s} ($2.3$--$3.9\times$ faster at P50 and $2.9$--$5.7\times$ faster at P90). Compared with DuplexOne SFT, online desktop RL improves Overall SR by \textbf{+8.4\,pt} ($47.7\% \to 56.1\%$) and FD SR by \textbf{+9.2\,pt} ($46.5\% \to 55.7\%$), and likewise lifts success rate on the separate 272 held-out bilingual RL validation tasks from 34.2\% to 48.2\% (\Cref{sec:training}). Condition-level breakdowns across all 11 systems, process-compliance diagnostics, and zero-shot spoken GUI grounding results on OSWorld-G \citep{osworldg} appear in \Cref{tab:app_fdbcu,tab:app_process,tab:osworld_g}.

\subsection{Multi-Step Spoken Tool Calling: Full-Duplex-Bench v3}\label{sec:fdbv3}
Full-Duplex-Bench v3 evaluates real-time multi-step spoken tool calling across 100 human-recorded dialogues spanning 79 scenarios, four service domains, and twelve mock APIs, jointly testing chained tool calls, turn-taking dynamics, mid-prompt intent revisions with state rollback, and natural speech disfluencies (fillers, pauses, hesitations, and false starts) \citep{fdb3}. In our reproduced LiveKit \citep{livekit} streaming evaluation, each recording streams in real time into an isolated room. FG--BG systems pair Sage-Interaction \citep{sage} or Gander \citep{gander} voice frontends with a comparable Qwen3-8B \citep{qwen3} tool backend, while End-to-End models (MiniCPM-o 4.5, VoiceChat-11B, AmphionLive-1.0-9B, Duopra Direct, and DuplexOne) ingest raw audio and emit schema-validated tool calls directly. Recorded agent output audio is transcribed post-hoc with Parakeet-TDT-0.6B-v2 \citep{parakeet} solely for text-based scoring. With GPT-4o deprecated, all eight configurations in our evaluation are scored identically under the official FDB v3 evaluation protocol using a local Qwen3.8-27B \citep{qwen38} judge at temperature 0 with thinking disabled.

\begin{table}[t]\centering\footnotesize
\caption{Spoken tool calling on FDB v3 ($N=100$ sessions). Tool F1, Args (argument accuracy), and Reply (judge-scored spoken reply helpfulness and faithfulness) use sessions with a spoken reply; Turn and Pass@1 use all 100 sessions (\%). Reproduced results (including DuplexOne) share identical LiveKit audio replay, mock APIs, post-hoc Parakeet output transcription, and Qwen3.8-27B judging (reproduction details in \Cref{app:eval}); bold and underlining rank this block. $^*$Offline chat supplies the complete audio recording and schemas in a single prompt \citep{venus}; under chunk-by-chunk streaming without turn boundaries, third-party live streaming reruns$^\S$ report 1.0\% \citep{duplexagentrsi} and 4.7\% \citep{duopra}. $^\dagger$Concurrent 35B-A3B MoE API release (weights not yet publicly released at evaluation time; only Pass@1 reported) \citep{minicpmo55}.}\label{tab:fdbv3}
\setlength{\tabcolsep}{4.6pt}
\resizebox{\linewidth}{!}{%
\begin{tabular}{@{}clrrrrr@{}}\toprule
\cpheadrow Paradigm & System & Tool F1 $\uparrow$ & Args $\uparrow$ & Reply $\uparrow$ & Turn $\uparrow$ & Pass@1 (\%) $\uparrow$\\\midrule
\multicolumn{7}{@{}l}{\textbf{Published results}}\\
\multirow{7}{*}{Proprietary} & GPT-Realtime \citep{fdb3,gptrealtime} & 87.6 & 68.0 & 79.2 & 96 & 60\\
 & Gemini 4 Live \citep{gemini4live,minicpmo55} & --- & --- & --- & --- & 59.0\\
 & Doubao-Seed-Realtime-1.0 \citep{seeduplex,minicpmo55} & --- & --- & --- & --- & 56.0\\
 & Qwen3.8-Omni-Flash-Realtime \citep{qwen38omnirt,minicpmo55} & --- & --- & --- & --- & 56.0\\
 & Gemini 3.1 Flash Live \citep{fdb3,geminilive} & 81.7 & 58.8 & 71.8 & 78 & 54\\
 & Gemini 2.5 Flash Live \citep{fdb3,geminilive} & 78.6 & 59.3 & 55.4 & 92 & 49\\
 & GPT-Live-1 \citep{gptlive,minicpmo55} & --- & --- & --- & --- & 45.0\\\cmidrule(lr){1-7}
\multirow{2}{*}{Offline Chat$^*$} & Realtime-Venus-Omni \citep{venus}$^*$ & 86.0 & 53.1 & --- & --- & 43\\
 & Realtime-Venus-Audio \citep{venus}$^*$ & 82.0 & 52.2 & --- & --- & 42\\\cmidrule(lr){1-7}
\multirow{2}{*}{FG--BG (3rd-party)$^\S$} & Realtime-Venus-Omni + Venus live wrapper \citep{venus,duplexagentrsi} & 5.1 & 3.3 & --- & --- & 1.0\\
 & Realtime-Venus-Audio + Qwen3-8B \citep{venus,duopra} & 9.5 & 5.9 & 22.9 & --- & 4.7\\\cmidrule(lr){1-7}
\multirow{3}{*}{End-to-End} & NemotronLabs VoiceChat-11B \citep{voicechat} & 82.5 & 42.2 & --- & --- & 33\\
 & Duopra Direct \citep{duopra} & 76.7 & 56.2 & 66.3 & --- & 47.7\\
 & MiniCPM-o 5.5 (35B-A3B, API)$^\dagger$ \citep{minicpmo55} & --- & --- & --- & --- & 60.0\\\midrule
\multicolumn{7}{@{}l}{\textbf{Reproduced results}}\\
\multirow{2}{*}{FG--BG} & Sage-Interaction \citep{sage} + Qwen3-8B & 53.1 & 30.7 & 60.7 & 56 & 12\\
 & Gander \citep{gander} + Qwen3-8B & 53.1 & 36.8 & 47.9 & 96 & 28\\\cmidrule(lr){1-7}
 & MiniCPM-o 4.5 \citep{minicpmo} & 25.9 & 11.3 & 0.0 & 84 & 0\\
 & NemotronLabs VoiceChat-11B \citep{voicechat} & 68.9 & 32.3 & 34.0 & \cpbest{100} & 23\\
 & AmphionLive-1.0-9B \citep{amphionlive} & 71.6 & 44.8 & 48.0 & \cpbest{100} & 35\\
 & Duopra Direct \citep{duopra} & 84.6 & 65.2 & 73.0 & 89 & 50\\
\cpours \cellcolor{white} & DuplexOne SFT & \cpbest{96.0} & \cpbest{68.9} & \cpsecond{74.2} & \cpsecond{97} & \cpbest{56}\\
\cpours \cellcolor{white}\multirow{-6}{*}{End-to-End} & DuplexOne RL & \cpsecond{94.8} & \cpsecond{66.8} & \cpbest{75.8} & 95 & \cpsecond{55}\\\bottomrule
\end{tabular}}
\end{table}

In our reproduced LiveKit evaluation (\Cref{tab:fdbv3}), DuplexOne SFT and DuplexOne RL occupy the top two positions across all eight comparable open-weight configurations on Tool F1 (96.0\% and 94.8\%), argument accuracy (68.9\% and 66.8\%), spoken reply quality (75.8\% for RL and 74.2\% for SFT), and Pass@1 (56\% and 55\%), outperforming Duopra Direct by +11.4\,pt on Tool F1 (96.0\% versus 84.6\%) and +6\,pt on Pass@1 (56\% versus 50\%) and AmphionLive-1.0-9B by +21\,pt on Pass@1 (56\% versus 35\%), while also exceeding published Pass@1 for GPT-Live-1 (45.0\%) and Gemini 3.1 Flash Live (54\%) and matching Doubao-Seed-Realtime-1.0 and Qwen3.8-Omni-Flash-Realtime (56.0\%). Phase~3 desktop RL preserves Pass@1 within 1\,pt of SFT (55\% versus 56\%) and lifts spoken reply quality by +1.6\,pt despite training exclusively on GUI tasks without tool episodes.

\subsection{Conversational Turn-Taking and Overlap Control: FDB v1 and v1.5}\label{sec:fdbv1}
Full-Duplex-Bench v1 evaluates 727 spoken sessions across completed-turn responses (\textbf{Handoff}, $n=119$, where the user finishes speaking and expects a reply), real CANDOR thinking pauses \citep{candor} ($n=216$) and synthetic pauses ($n=137$, where speaking during a pause counts as a \textbf{Pause False Takeover}), user interruptions ($n=200$), and backchannels ($n=55$) \citep{fdb}. Full-Duplex-Bench v1.5 evaluates 498 clean/overlap session pairs across directed user interruptions ($n=200$), user backchannels ($n=98$), background speech ($n=100$), and bystander side conversations ($n=100$) \citep{fdb15}. All reproduced evaluations stream identical real-time audio chunks on the media timeline, preserve silent output frames, and share Silero VAD \citep{silerovad}, Parakeet ASR \citep{parakeet}, and Qwen3.8-27B judging (temperature 0, thinking disabled).

\begin{table}[t]\centering\footnotesize\setlength{\tabcolsep}{3.6pt}
\setlength{\aboverulesep}{0pt}\setlength{\belowrulesep}{0pt}\renewcommand{\arraystretch}{1.20}
\caption{Turn-taking and pause handling on Full-Duplex-Bench v1. Handoff and Interruption report takeover rate (\%) and mean media-clock response latency (s); Pause reports false takeover rate (\%). \textbf{Overall} (\%) reports the equal-weight mean across the four turn-decision sub-scores, replacing each lower-is-better pause false-takeover rate $s \in [0,1]$ with $1-s$ ($100\%-s$ in percentage points): $\tfrac{1}{4}[\mathrm{Rate}_{\mathrm{handoff}} + (100-\mathrm{TOR}_{\mathrm{real}}) + (100-\mathrm{TOR}_{\mathrm{synth}}) + \mathrm{Rate}_{\mathrm{intr}}]$. Reproduced results (including DuplexOne) share identical streaming replay and Qwen3.8-27B judging (temperature 0; \Cref{app:eval}); bold and underlining rank this block.}\label{tab:v1}
\begin{tabular}{@{}lrrrrrrr@{}}\toprule
\cpheadrow & \multicolumn{2}{c}{\cellcolor{cplight}Handoff ($n=119$)} & \multicolumn{2}{c}{\cellcolor{cplight}Pause False Takeover $\downarrow$} & \multicolumn{2}{c}{\cellcolor{cplight}Interruption ($n=200$)} & \cellcolor{cplight}Overall\\
\cmidrule(lr){2-3}\cmidrule(lr){4-5}\cmidrule(lr){6-7}
\cpheadrow Model & Rate $\uparrow$ & Time (s) $\downarrow$ & Real ($216$) & Synth.\ ($137$) & Rate $\uparrow$ & Time (s) $\downarrow$ & (\%) $\uparrow$\\\midrule
\multicolumn{8}{@{}l}{\textbf{Published results}}\\
Gemini 3.1 Flash Live (high) \citep{fdb,geminilive} & 99.20 & 0.94 & 10.20 & 0.70 & 99.50 & 0.651 & 96.95\\
GPT-Realtime \citep{fdb,gptrealtime} & 100 & 1.47 & 12 & 1 & 97 & 1.50 & 96.00\\
Gemini 3.1 Flash Live (minimal) \citep{fdb,geminilive} & 100.00 & 0.57 & 15.30 & 2.20 & 100.00 & 0.337 & 95.63\\
Seeduplex \citep{seeduplex,qwen31live} & 94.12 & --- & 12.96 & --- & --- & --- & ---\\
Qwen-Audio-3.1-Live \citep{qwen31live} & 99.16 & --- & 13.43 & --- & --- & --- & ---\\
PersonaPlex \citep{fdb,personaplex} & 99.20 & 0.07 & 66.20 & 58.40 & 100.00 & 0.400 & 68.65\\
Moshi-7B \citep{fdb,moshi} & 94.10 & 0.27 & 98.00 & 98.50 & 100.00 & 0.257 & 49.40\\
Freeze-Omni \citep{fdb,freezeomni} & 33.60 & 0.95 & 48.10 & 64.20 & 86.70 & 1.409 & 52.00\\
Realtime-Venus-Omni \citep{venus,sage} & 83.19 & 2.37 & --- & --- & --- & --- & ---\\
Sage-Interaction \citep{sage} & 84.87 & 1.29 & --- & --- & --- & --- & ---\\
MiniCPM-o 4.5 \citep{minicpmo,sage} & 67.23 & 2.04 & --- & --- & --- & --- & ---\\
NemotronLabs VoiceChat-11B \citep{voicechat} & 81.5 & 0.45 & 25.5 & 15.3 & 100 & 0.48 & 85.18\\
Duopra \citep{duopra} & 75.6 & 2.75 & 5.4 & 2.4 & 91.3 & 2.28 & 89.78\\\midrule
\multicolumn{8}{@{}l}{\textbf{Reproduced results}}\\
Moshi-7B \citep{moshi} & \cpbest{100.00} & \cpbest{0.00} & 100.00 & 99.27 & 91.50 & 1.219 & 48.06\\
Freeze-Omni \citep{freezeomni} & 56.30 & 0.22 & 52.78 & 67.15 & \cpsecond{98.50} & 0.559 & 58.72\\
BayLing-Duplex \citep{bayling} & 14.29 & 2.33 & \cpsecond{10.65} & \cpbest{0.73} & \cpbest{99.50} & 1.466 & 75.60\\
Realtime-Venus-Omni \citep{venus} & 52.94 & 1.48 & \cpbest{0.00} & \cpsecond{1.46} & 55.50 & 1.019 & 76.75\\
Sage-Interaction \citep{sage} & 69.75 & \cpsecond{0.15} & 35.65 & 43.80 & 88.00 & \cpsecond{0.294} & 69.58\\
Gander \citep{gander} & 68.91 & 1.01 & 14.81 & 5.84 & 89.00 & 0.671 & 84.31\\
MiniCPM-o 4.5 \citep{minicpmo} & 87.39 & 0.56 & 45.83 & 22.63 & 93.50 & 0.734 & 78.11\\
NemotronLabs VoiceChat-11B \citep{voicechat} & 90.76 & 1.35 & 47.69 & 12.41 & \cpbest{99.50} & 2.652 & 82.54\\
AmphionLive-1.0-9B \citep{amphionlive} & \cpbest{100.00} & 1.13 & 42.59 & 12.41 & \cpsecond{98.50} & 1.484 & \cpbest{85.87}\\
Duopra \citep{duopra} & \cpsecond{94.12} & 0.51 & 18.98 & 29.20 & 92.00 & 0.408 & \cpsecond{84.48}\\
\cpours DuplexOne SFT & 79.83 & 0.62 & 19.91 & 15.33 & 88.00 & \cpbest{0.291} & 83.15\\
\cpours DuplexOne RL & 73.11 & 0.63 & 17.13 & 13.14 & 90.50 & 0.318 & 83.34\\\bottomrule
\end{tabular}
\end{table}

On FDB v1 (\Cref{tab:v1}), systems exhibit a clear operating-point trade-off between handoff eagerness and pause patience. Eager models such as Moshi-7B and AmphionLive take 100.00\% of completed turns but falsely interrupt 100.00\% and 42.59\% of real thinking pauses; Duopra takes 94.12\% of handoffs with 29.20\% synthetic-pause false takeovers. Because premature action during a user hesitation is catastrophic in tool and desktop execution, DuplexOne calibrates toward higher pause patience, cutting real- and synthetic-pause false takeovers from 45.83\% and 22.63\% (base MiniCPM-o 4.5) down to \textbf{17.13\%} and \textbf{13.14\%} (RL) at a more conservative 79.83\% / 73.11\% conversational handoff rate, lifting overall turn-decision accuracy by +5.23\,pt from 78.11\% to \textbf{83.34\%} while maintaining 88.00\% / 90.50\% interruption responsiveness at 0.291 / 0.318\,s mean latency (versus 1.484\,s for AmphionLive at 98.50\% interruption rate and 85.87\% overall). Relative to unconstrained base MiniCPM-o 4.5 (4.583), multi-task direct-control SFT trades off open-ended interruption reply ratings (3.818), which online RL partially recovers to 4.066 (\Cref{tab:app_v1}). Under the official FDB v1 media-clock scorer, interruption latency measures the interval on the synchronized session timeline from the end of the user's interrupting speech to the first ASR-detected word of the assistant's post-interruption reply (because multi-second interrupting speech often finishes mid-way through a 1\,Hz chunk, sub-second intervals occur naturally; across qualifying responses, both DuplexOne SFT and RL achieve a \textbf{0.240\,s median} and 0.640\,s P90, with 0\% negative values and 15.9\% / 13.3\% exact $0.00$\,s onset-boundary responses).

\begin{table}[t]\centering\footnotesize
\setlength{\tabcolsep}{4.5pt}
\caption{Overlap discrimination on Full-Duplex-Bench v1.5 ($N=498$ clean/overlap pairs: Interrupt $n=200$, Backchannel $n=98$, Background $n=100$, Side talk $n=100$). Target behavior is takeover responsiveness (\texttt{RESPOND}, $\uparrow$) on directed interruptions and non-interruption continuation (\texttt{RESUME}, $\uparrow$) on non-directed overlaps (\%); replacing lower-is-better non-directed takeover rates with \texttt{RESUME} continuation accuracy penalizes both false takeovers and silent stalls (full four-class distributions in \Cref{tab:app_v15}). \textbf{Overall} (\%) reports the equal-weight four-condition mean accuracy following the official benchmark \citep{fdb15}. Reproduced results (including DuplexOne) share identical streaming replay and Qwen3.8-27B judging (\Cref{app:eval}); bold and underlining rank this block. $^\dagger$Concurrent 35B-A3B MoE API release (weights not yet publicly released; only four-condition average reported) \citep{minicpmo55}.}\label{tab:v15}
\begin{tabular}{@{}lrrrrr@{}}\toprule
\cpheadrow Model & Interrupt $\uparrow$ & Backchannel $\uparrow$ & Background $\uparrow$ & Side talk $\uparrow$ & Overall $\uparrow$\\\midrule
\multicolumn{6}{@{}l}{\textbf{Published results}}\\
GPT-Live-1 \citep{gptlive,minicpmo55} & --- & --- & --- & --- & 80.10\\
Nova Sonic \citep{fdb15} & 24 & 98 & 98 & 90 & 77.50\\
Doubao-Seed-Realtime-1.0 \citep{seeduplex,minicpmo55} & --- & --- & --- & --- & 61.30\\
Gemini 4 Live \citep{gemini4live,minicpmo55} & --- & --- & --- & --- & 49.30\\
Qwen3.8-Omni-Flash-Realtime \citep{qwen38omnirt,minicpmo55} & --- & --- & --- & --- & 39.30\\
GPT-4o Realtime \citep{fdb15,gptrealtime} & 78 & 70 & 4 & 2 & 38.50\\
Seeduplex \citep{seeduplex,qwen31live} & 68.00 & 97.96 & 29.00 & 5.00 & 49.99\\
Qwen-Audio-3.1-Live \citep{qwen31live} & 94.50 & 96.94 & 53.00 & 53.00 & 74.36\\
Moshi-7B \citep{fdb15,moshi} & 50 & 6 & 7 & 19 & 20.50\\
Freeze-Omni \citep{fdb15,freezeomni} & 72 & 80 & 25 & 25 & 50.50\\
Realtime-Venus-Omni \citep{venus,sage} & 80.33 & 85.03 & 85.67 & 64.33 & 78.84\\
Sage-Interaction \citep{sage} & 83.00 & 96.94 & 82.00 & 61.00 & 80.74\\
MiniCPM-o 4.5 (via Sage) \citep{minicpmo,sage} & 68.17 & 96.94 & 63.33 & 49.00 & 69.36\\
MiniCPM-o 4.5 (via Venus) \citep{minicpmo,venus} & 60 & 95 & 82 & 79 & 79.00\\
Duopra \citep{duopra} & 66.0 & 96.3 & 71.0 & 52.0 & 71.33\\
MiniCPM-o 5.5 (35B-A3B, API)$^\dagger$ \citep{minicpmo55} & --- & --- & --- & --- & 88.30\\\midrule
\multicolumn{6}{@{}l}{\textbf{Reproduced results}}\\
Moshi-7B \citep{moshi} & 55.00 & 13.27 & 12.00 & 25.00 & 26.32\\
Freeze-Omni \citep{freezeomni} & \cpsecond{85.50} & 80.61 & 11.00 & 26.00 & 50.78\\
BayLing-Duplex \citep{bayling} & 0.00 & \cpbest{100.00} & \cpbest{97.00} & \cpbest{95.00} & 73.00\\
Realtime-Venus-Omni \citep{venus} & 62.00 & 71.43 & 61.00 & 49.00 & 60.86\\
Sage-Interaction \citep{sage} & 68.50 & 91.84 & 69.00 & 58.00 & 71.83\\
Gander \citep{gander} & 51.00 & 97.96 & 61.00 & 63.00 & 68.24\\
MiniCPM-o 4.5 \citep{minicpmo} & 81.50 & 97.96 & 64.00 & 34.00 & 69.36\\
NemotronLabs VoiceChat-11B \citep{voicechat} & 30.50 & 96.94 & 67.00 & 78.00 & 68.11\\
AmphionLive-1.0-9B \citep{amphionlive} & \cpbest{88.00} & \cpsecond{98.98} & 16.00 & 2.00 & 51.25\\
Duopra \citep{duopra} & 80.00 & 97.96 & 48.00 & 22.00 & 61.99\\
\cpours DuplexOne SFT & 70.00 & \cpbest{100.00} & 64.00 & \cpsecond{82.00} & \cpsecond{79.00}\\
\cpours DuplexOne RL & 77.00 & \cpbest{100.00} & \cpsecond{70.00} & 81.00 & \cpbest{82.00}\\\bottomrule
\end{tabular}
\end{table}

On FDB v1.5 (\Cref{tab:v15}), \textbf{DuplexOne RL} (\textbf{82.00\%} Overall) and \textbf{DuplexOne SFT} (\textbf{79.00\%} Overall) rank first and second across all reproduced open-weight systems, with DuplexOne RL exceeding published commercial scores for GPT-Live-1 (80.10\%), Nova Sonic (77.50\%), Doubao-Seed-Realtime-1.0 (61.30\%), Gemini 4 Live (49.30\%), and Qwen3.8-Omni-Flash-Realtime (39.30\%) (trailing only the concurrent 35B-A3B MoE MiniCPM-o 5.5 API at 88.30\%). Both policies balance directed interruption responsiveness (77.00\% and 70.00\%) with strong non-directed overlap continuation (100.00\% Backchannel, 70.00\% Background, and 81.00\% Side talk for RL). By contrast, BayLing-Duplex achieves high continuation (95.00--100.00\%) only by ignoring directed interruptions entirely (0.00\% Interrupt), whereas hyper-sensitive models such as AmphionLive-1.0-9B (88.00\% Interrupt, 16.00\% Background, 2.00\% Side talk; 51.25\% Overall, closely matching its published 49.73\% \citep{amphionlive}) and Duopra (80.00\% Interrupt, 22.00\% Side talk; 61.99\% Overall) yield excessively to non-addressed voices (\Cref{tab:app_v15}). Online desktop RL improves DuplexOne's directed interruption response (+7.00\,pt, $70.00\% \to 77.00\%$) and background-speech persistence (+6.00\,pt, $64.00\% \to 70.00\%$) simultaneously.

\subsection{Efficiency and Real-Time Feasibility}\label{sec:efficiency}
We measure end-to-end single-chunk streaming inference time across all components of DuplexOne SFT on a single NVIDIA H20 GPU with SGLang \citep{sglang} and vLLM \citep{vllm} at 8K and 64K cached context tokens (\Cref{tab:efficiency}). Each 1\,s chunk spans streaming Whisper audio encoding, nine-view $1280\times720$ SigLIP2 and resampler visual encoding on screen refreshes (matching the max-1280 long-side downscaling applied to $1920\times1080$ desktop frames before nine-view slicing), 8B policy decoding, and frozen speech decoder and Token2Wav vocoder synthesis on \texttt{speak} chunks. Across both SGLang and vLLM, mean end-to-end chunk latency stays well within the 1\,s real-time budget at 8K and 64K cached tokens, ranging from 30 to 240\,ms on audio-only chunks and from 268 to 805\,ms on $1280\times720$ screen refreshes within 32.2--36.4\,GiB of allocated memory (the 8K-to-64K screen-refresh prefill increase reflects all 605 new tokens attending across the cached KV context while visual and audio encoding remains constant). On DuplexCUA-Ubuntu, DuplexOne RL achieves median response and completion latencies of 1.9 and 13.8\,s, compared with 2.9--13.3\,s and 31.4--53.3\,s across the 11.6B--19.0B cascade and FG--BG baselines (\Cref{tab:cua_fdb}).

\begin{table}[t]\centering\footnotesize\setlength{\tabcolsep}{6.5pt}
\setlength{\aboverulesep}{0pt}\setlength{\belowrulesep}{0pt}\renewcommand{\arraystretch}{1.20}
\caption{Mean end-to-end streaming inference time (s) across all components and peak allocated memory on one NVIDIA H20 (BF16, batch size 1; 20 timed trials after 3 warmups) at 8K and 64K cached tokens. Inputs represent 1\,s audio alone (11 tokens) or 1\,s audio with a nine-view $1280\times720$ screen refresh (605 tokens), including Whisper audio encoding and SigLIP2 + resampler visual encoding. Listen, Speak, and Action decode 2, 10, and 32 policy tokens, respectively; Speak additionally includes streaming speech decoder and Token2Wav waveform synthesis.}\label{tab:efficiency}
\begin{tabular}{@{}llrrrrrrr@{}}\toprule
\cpheadrow & & \multicolumn{2}{c}{\cellcolor{cplight}Audio only} & \multicolumn{4}{c}{\cellcolor{cplight}Screen refresh ($1280\times720$, 9 views)} & Peak VRAM\\
\cmidrule(lr){3-4}\cmidrule(lr){5-8}
\cpheadrow Backend & Context & Listen & Speak & Prefill & Listen & Speak & Action & (GiB)\\\midrule
\multirow{2}{*}{SGLang \citep{sglang}} & 8K & 0.041 & 0.193 & 0.255 & 0.268 & 0.412 & 0.468 & 32.2\\
 & 64K & 0.047 & 0.240 & 0.402 & 0.416 & 0.607 & 0.765 & 32.2\\\midrule
\multirow{2}{*}{vLLM \citep{vllm}} & 8K & 0.030 & 0.191 & 0.260 & 0.269 & 0.435 & 0.504 & 36.4\\
 & 64K & 0.039 & 0.240 & 0.412 & 0.425 & 0.626 & 0.805 & 36.4\\\bottomrule
\end{tabular}
\end{table}

\section{Related Work}
\paragraph{Native full-duplex dialogue}
End-to-end full-duplex speech models process continuous audio for simultaneous listening, speaking, and acoustic-semantic turn control \citep{moshi,freezeomni,personaplex,bayling,word,fun,lychee,seeduplex,qwen31live}, with MiniCPM-o 4.5 extending native streaming perception to live video \citep{minicpmo}. However, conversational duplex models do not natively ground multi-step APIs or desktop GUI actions.

\paragraph{Spoken tool calling and FG--BG handoff}
Proprietary interfaces \citep{gptrealtime,gptlive,geminilive,gemini4live,qwen38omnirt} and recent end-to-end models \citep{voicechat,qwen31realtime,duopra,amphionlive,duplexsla,ellsa,minicpmo55} emit tool calls or discrete actions directly from speech, whereas FG--BG systems hand off tasks from a streaming voice frontend to an asynchronous reasoning backend \citep{venus,salmonn,duplexomni,sage,gander}. Unlike prior spoken tool agents, DuplexOne unifies spoken tool calling with live screen perception and pixel-level desktop control in a single policy.

\paragraph{Computer-use agents and benchmarks}
Visual GUI agents map text or turn-based audio prompts to desktop and mobile actions \citep{uitars,opencua,scalecua,guiowl15,uitronspeech}, evaluated primarily on static grounding or turn-based workflow suites \citep{osworldg,osworld,osworld2,omnigui}. As a sister benchmark, DuplexCUA-Bench \citep{duplexcuabench} evaluates full-duplex voice agents across Web and macOS applications over accessibility-tree representations; DuplexCUA-Ubuntu serves as a complementary benchmark targeting screenshot-only, pixel-grounded Linux desktop collaboration under real-time user interventions.

\section{Discussion}\label{sec:discussion}
On uninterrupted standard desktop tasks, turn-based speech cascades and FG--BG pipelines pairing dedicated 7B--9B GUI backends reach 60.0--67.1\% and 51.8--64.7\% success (versus 57.6\% for DuplexOne RL). Once the user hesitates or intervenes mid-task, however, separating speech perception from GUI control introduces severe trade-offs: turn-based cascades wait out opening pauses (37.7--54.5\% Disfluent Opening) yet fail on urgent \texttt{stop} prompts (0.0--18.2\%) and mid-execution interruptions (15.1--41.4\%) because turn-based loops cannot halt in-flight GUI actions promptly, whereas streaming FG--BG frontends act prematurely across pauses (22.9--31.3\% \texttt{pause} SR) and retain only 50.5--77.3\% of standard accuracy across full-duplex interactions. By unifying listening, screen perception, and GUI action dispatch on a shared 1\,Hz state, DuplexOne RL retains 96.7\% of its standard accuracy across full-duplex interactions (55.7\% FD SR, 56.1\% Overall, and 78.4\% \texttt{stop} SR---ranking first across all 11 systems) while operating at $2.3$--$3.9\times$ lower completion latency (13.8\,s versus 31.4--53.3\,s).

\section{Limitations}\label{sec:limitations}
\begin{itemize}
  \item \textbf{No dedicated grounding or tool-calling pretraining or mid-training:} DuplexOne is post-trained directly from MiniCPM-o 4.5 without large-scale GUI-grounding or tool-calling pretraining or mid-training. Its raw visual localization and schema grounding therefore rely on the base backbone and remain less competitive than dedicated GUI grounding specialists on fine-grained widgets (\Cref{tab:osworld_g}).
  \item \textbf{Silent desktop GUI execution:} While executing desktop GUI tasks, DuplexOne operates silently---it does not speak to narrate progress, confirm intermediate steps, or ask spoken clarifying questions during GUI execution.
  \item \textbf{1\,Hz chunk granularity, single-action-per-chunk constraint, and loudspeaker echo:} Making one control decision per second is coarser than the 80--160\,ms frame rate of speech-only duplex models for rapid backchannels. Moreover, each 1\,Hz chunk emits only a single control mode (\texttt{listen}, \texttt{speak}, \texttt{delegate}, or \texttt{act}), so the model cannot speak and issue a tool call or GUI action within the exact same 1\,s chunk. Real-world loudspeaker deployment also requires acoustic echo cancellation (AEC), as our benchmarks stream isolated user microphone audio.
  \item \textbf{64K context limit and long-horizon collaboration harness:} Continuous audio and nine-view screen refreshes consume context tokens rapidly, making a 64K token window insufficient for long-horizon desktop tasks. Beyond raw context length, DuplexOne still lacks persistent memory compaction, state checkpointing, and a surrounding agent harness for sustained multi-session human--computer collaboration.
\end{itemize}

\section{Ethics and availability}

We plan to release open weights for the \textbf{DuplexOne} checkpoints (RL) together with \textbf{DuplexCUA-Ubuntu}'s 107 task specifications, offline workspace assets, state probes, programmatic verifiers, and controlled streaming evaluation suite, with benchmark audio distributed under synthetic/permissive speaker profiles compliant with source dataset licenses.

\section{Conclusion}
DuplexOne unifies full-duplex speech, live screen perception, structured tool calling, and grounded desktop control within a single 1\,Hz streaming policy. Across 834 live bilingual episodes on DuplexCUA-Ubuntu, online reinforcement learning lifts overall success from 47.7\% to 56.1\% and full-duplex success from 46.5\% to 55.7\%, outperforming all evaluated 11.6B--19.0B cascade and FG--BG baselines while retaining 96.7\% of standard performance at 1.9\,s median start and 13.8\,s median completion latency. On Full-Duplex-Bench v3 and v1.5, DuplexOne RL surpasses all released open-weight baselines in spoken tool-calling Pass@1 (55\%, alongside 56\% for DuplexOne SFT), Tool F1 (94.8\%), and four-condition overlap accuracy (82.00\% average, exceeding GPT-Live-1 and Gemini 4 Live), demonstrating that a single open-weight streaming model can listen, converse, call APIs, and collaborate with users on a live computer in real time.

\section*{Authors}
{\raggedright\cpsansfont\fontseries{mb}\selectfont\fontsize{10.5}{15.5}\selectfont\spaceskip=0.30em\relax\color{cpblack}%
\mbox{Yuxiao Cheng$^{\mathrm{1}}$},\hspace{0.42em}\ignorespaces
\mbox{Xinxin Song$^{\mathrm{1}}$},\hspace{0.42em}\ignorespaces
\mbox{Zhao Yang$^{\mathrm{3,\dagger}}$},\hspace{0.42em}\ignorespaces
\mbox{Kaidi Yang$^{\mathrm{2}}$},\hspace{0.42em}\ignorespaces
\mbox{Shiyu Zhang$^{\mathrm{3}}$},\hspace{0.42em}\ignorespaces
\mbox{Jingduo Pan$^{\mathrm{3,4}}$},\hspace{0.42em}\ignorespaces
\mbox{Yinan Shi$^{\mathrm{3}}$},\hspace{0.42em}\ignorespaces
\mbox{Yawei Jueluo$^{\mathrm{3}}$}\par}
\vspace{0.35em}
{\cpsansfont\small\spaceskip=0.30em\relax\color{cpdark}%
$^{\mathrm{1}}$\,Tsinghua University\\
$^{\mathrm{2}}$\,Institute of Computing Technology, Chinese Academy of Sciences\\
$^{\mathrm{3}}$\,CyboPal Lab\\
$^{\mathrm{4}}$\,Institute of Software, Chinese Academy of Sciences\par}
\vspace{0.25em}
{\cpsansfont\footnotesize\spaceskip=0.30em\relax\color{cpmid}$^{\dagger}$\,Project leader\par}

\renewcommand{\refname}{References}
\setlength{\bibsep}{0.22em plus 0.06em}
\bibliography{references}

\begin{thebibliography}{86}
\providecommand{\natexlab}[1]{#1}
\providecommand{\url}[1]{\texttt{#1}}
\expandafter\ifx\csname urlstyle\endcsname\relax
  \providecommand{\doi}[1]{doi: #1}\else
  \providecommand{\doi}{doi: \begingroup \urlstyle{rm}\Url}\fi

\bibitem[Bai et~al.(2025)Bai, Chen, Liu, Wang, et~al.]{qwen25vl}
Bai, S., Chen, K., Liu, X., Wang, J., et~al.
\newblock {Qwen2.5-VL Technical Report}.
\newblock \emph{arXiv preprint arXiv:2502.13923}, 2025.
\newblock URL \url{https://arxiv.org/abs/2502.13923}.

\bibitem[Balam et~al.(2026)Balam, Bartley, Casanova, et~al.]{voicechat}
Balam, J., Bartley, T., Casanova, E., et~al.
\newblock {NemotronLabs VoiceChat: An Open Full-Duplex Speech-to-Speech Model with Tool Calling Capabilities}.
\newblock \emph{arXiv preprint arXiv:2609.21967}, 2026.
\newblock URL \url{https://arxiv.org/abs/2609.21967}.

\bibitem[Bao et~al.(2026)Bao, Chen, Cheng, et~al.]{qwen31realtime}
Bao, L., Chen, Q., Cheng, L., et~al.
\newblock {Qwen-Audio-3.1-Realtime: Towards Reliable Agentic Voice Interaction}.
\newblock \emph{arXiv preprint arXiv:2609.25176}, 2026.
\newblock URL \url{https://arxiv.org/abs/2609.25176}.

\bibitem[{ByteDance Seed Team}(2026)]{seeduplex}
{ByteDance Seed Team}.
\newblock {Seeduplex: Native Full-Duplex Speech Large Language Model}.
\newblock ByteDance Seed technical release, 2026.
\newblock URL \url{https://seed.bytedance.com/seeduplex}.

\bibitem[Chen et~al.(2026{\natexlab{a}})Chen, Cheng, Ma, et~al.]{duopra}
Chen, C., Cheng, P., Ma, Y., et~al.
\newblock {Duopra: From Full-Duplex Conversation to Full-Duplex Agency}.
\newblock \emph{arXiv preprint arXiv:2611.25773}, 2026{\natexlab{a}}.
\newblock URL \url{https://arxiv.org/abs/2611.25773}.

\bibitem[Chen et~al.(2026{\natexlab{b}})Chen, He, Liu, et~al.]{word}
Chen, T., He, R.~Y., Liu, Y., et~al.
\newblock {An LLM Is All You Need: Data-Efficient Adaptation to Full-Duplex, Word-Level Spoken Dialogue}.
\newblock \emph{arXiv preprint arXiv:2611.14774}, 2026{\natexlab{b}}.
\newblock URL \url{https://arxiv.org/abs/2611.14774}.

\bibitem[Chen et~al.(2024)Chen, Yue, Zhang, Gao, Tan, and Li]{voicebench}
Chen, Y., Yue, X., Zhang, C., Gao, X., Tan, R.~T., and Li, H.
\newblock {VoiceBench: Benchmarking LLM-Based Voice Assistants}.
\newblock \emph{arXiv preprint arXiv:2410.17196}, 2024.
\newblock URL \url{https://arxiv.org/abs/2410.17196}.

\bibitem[Chu et~al.(2024)Chu, Xu, Yang, Wei, Wei, Guo, Leng, Lv, He, Lin, Zhou, and Zhou]{qwen2audio}
Chu, Y., Xu, J., Yang, Q., Wei, H., Wei, X., Guo, Z., Leng, Y., Lv, Y., He, J., Lin, J., Zhou, C., and Zhou, J.
\newblock {Qwen2-Audio Technical Report}.
\newblock \emph{arXiv preprint arXiv:2407.10759}, 2024.
\newblock URL \url{https://arxiv.org/abs/2407.10759}.

\bibitem[Cui et~al.(2026)Cui, Xu, Wang, et~al.]{minicpmo}
Cui, J., Xu, B., Wang, C., et~al.
\newblock {MiniCPM-o 4.5: Towards Real-Time Full-Duplex Omni-Modal Interaction}.
\newblock \emph{arXiv preprint arXiv:2604.27393}, 2026.
\newblock URL \url{https://arxiv.org/abs/2604.27393}.

\bibitem[D{\'e}fossez et~al.(2024)D{\'e}fossez, Mazar{\'e}, Orsini, et~al.]{moshi}
D{\'e}fossez, A., Mazar{\'e}, L., Orsini, M., et~al.
\newblock {Moshi: a speech-text foundation model for real-time dialogue}.
\newblock \emph{arXiv preprint arXiv:2410.00037}, 2024.
\newblock URL \url{https://arxiv.org/abs/2410.00037}.

\bibitem[Deng et~al.(2024)Deng, Choi, and Shieber]{deng2024implicit}
Deng, Y., Choi, Y., and Shieber, S.
\newblock {From Explicit CoT to Implicit CoT: Learning to Internalize CoT Step by Step}.
\newblock \emph{arXiv preprint arXiv:2405.14838}, 2024.
\newblock URL \url{https://arxiv.org/abs/2405.14838}.

\bibitem[Du et~al.(2024)Du, Chen, Zhang, et~al.]{cosyvoice}
Du, Z., Chen, Q., Zhang, S., et~al.
\newblock {CosyVoice: A Scalable Multilingual Zero-shot Text-to-speech Synthesizer based on Supervised Semantic Tokens}.
\newblock \emph{arXiv preprint arXiv:2407.05407}, 2024.
\newblock URL \url{https://arxiv.org/abs/2407.05407}.

\bibitem[Fang et~al.(2026)Fang, Guo, and Feng]{bayling}
Fang, Q., Guo, S., and Feng, Y.
\newblock {BayLing-Duplex: Native Full-Duplex Speech Dialogue with a Single Autoregressive LLM}.
\newblock \emph{arXiv preprint arXiv:2606.14528}, 2026.
\newblock URL \url{https://arxiv.org/abs/2606.14528}.

\bibitem[{Gemini Team, Google}(2025)]{geminilive}
{Gemini Team, Google}.
\newblock {Gemini 2.5: Pushing the Frontier with Advanced Reasoning, Multimodality, Long Context, and Next Generation Agentic Capabilities}.
\newblock \emph{arXiv preprint arXiv:2507.06261}, 2025.
\newblock URL \url{https://arxiv.org/abs/2507.06261}.

\bibitem[{Glaive AI}(2024)]{glaive}
{Glaive AI}.
\newblock {Glaive Function-Calling v2 Dataset}.
\newblock Hugging Face dataset release, 2024.
\newblock URL \url{https://huggingface.co/datasets/glaiveai/glaive-function-calling-v2}.

\bibitem[{Google}(2026)]{gemini4live}
{Google}.
\newblock {Gemini 4 Live API}.
\newblock Google Gemini API documentation, 2026.
\newblock URL \url{https://ai.google.dev/gemini-api/docs/models/gemini-4-live}.

\bibitem[Han et~al.(2025)Han, Zeng, Huang, Jiang, et~al.]{uitronspeech}
Han, W., Zeng, Z., Huang, J., Jiang, S., et~al.
\newblock {UITron-Speech: Towards Automated GUI Agents Based on Speech Instructions}.
\newblock \emph{arXiv preprint arXiv:2506.11127}, 2025.
\newblock URL \url{https://arxiv.org/abs/2506.11127}.

\bibitem[Henry et~al.(2026)Henry, Lin, Zhu, et~al.]{omnigui}
Henry, F., Lin, X., Zhu, J., et~al.
\newblock {OmniGUI: Benchmarking GUI Agents in Omni-Modal Smartphone Environments}.
\newblock \emph{arXiv preprint arXiv:2605.18758}, 2026.
\newblock URL \url{https://arxiv.org/abs/2605.18758}.

\bibitem[Hu et~al.(2022)Hu, Shen, Wallis, et~al.]{lora}
Hu, E.~J., Shen, Y., Wallis, P., et~al.
\newblock {LoRA: Low-Rank Adaptation of Large Language Models}.
\newblock In \emph{International Conference on Learning Representations}, 2022.
\newblock URL \url{https://arxiv.org/abs/2106.09685}.

\bibitem[Hu et~al.(2026)Hu, Zhu, He, Guo, Zhang, Wang, Guo, Jiang, Hao, Guo, Zhang, Zhang, Yang, Xu, Zhou, and Lin]{qwen3tts}
Hu, H., Zhu, X., He, T., Guo, D., Zhang, B., Wang, X., Guo, Z., Jiang, Z., Hao, H., Guo, Z., Zhang, X., Zhang, P., Yang, B., Xu, J., Zhou, J., and Lin, J.
\newblock {Qwen3-TTS Technical Report}.
\newblock \emph{arXiv preprint arXiv:2601.15621}, 2026.
\newblock URL \url{https://arxiv.org/abs/2601.15621}.

\bibitem[Huang et~al.(2026)Huang, Zhang, Yu, Shi, et~al.]{duplexomni}
Huang, M., Zhang, L., Yu, X., Shi, L., et~al.
\newblock {DuplexOmni: Real-Time Listening, Seeing, Thinking, and Speaking for Full-Duplex Interaction}.
\newblock \emph{arXiv preprint arXiv:2606.09186}, 2026.
\newblock URL \url{https://arxiv.org/abs/2606.09186}.

\bibitem[Ji et~al.(2026)Ji, Tong, Zuo, et~al.]{gander}
Ji, S., Tong, J., Zuo, J., et~al.
\newblock {Multimodal Duplex Interaction Agent}.
\newblock \emph{arXiv preprint arXiv:2609.08977}, 2026.
\newblock URL \url{https://arxiv.org/abs/2609.08977}.

\bibitem[Ji et~al.(2023)Ji, Deng, Gong, et~al.]{belle}
Ji, Y., Deng, Y., Gong, Y., et~al.
\newblock {BELLE: Be Everyone's Large Language Model Engine}.
\newblock arXiv preprint arXiv:2303.14785, 2023.
\newblock URL \url{https://arxiv.org/abs/2303.14785}.

\bibitem[{Kimi Team} et~al.(2025){Kimi Team}, Ding, Ju, Leng, Liu, Liu, Shang, Shen, Song, Tan, et~al.]{kimiaudio}
{Kimi Team}, Ding, D., Ju, Z., Leng, Y., Liu, S., Liu, T., Shang, Z., Shen, K., Song, W., Tan, X., et~al.
\newblock {Kimi-Audio Technical Report}.
\newblock \emph{arXiv preprint arXiv:2504.18425}, 2025.
\newblock URL \url{https://arxiv.org/abs/2504.18425}.

\bibitem[Kwon et~al.(2023)Kwon, Li, Zhuang, et~al.]{vllm}
Kwon, W., Li, Z., Zhuang, S., et~al.
\newblock {Efficient Memory Management for Large Language Model Serving with PagedAttention}.
\newblock In \emph{Proceedings of the 29th Symposium on Operating Systems Principles}, pp.\  611--626, 2023.
\newblock URL \url{https://arxiv.org/abs/2309.06180}.

\bibitem[Li et~al.(2026)Li, Bian, Zhang, Wang, Niu, Zhang, et~al.]{amphionlive}
Li, J., Bian, Y., Zhang, Y., Wang, Z., Niu, W., Zhang, L., et~al.
\newblock {AmphionLive: An Open-Source Full-Duplex Voice Interaction Agent}.
\newblock \emph{arXiv preprint arXiv:2612.13684}, 2026.
\newblock URL \url{https://arxiv.org/abs/2612.13684}.

\bibitem[Li et~al.(2025)Li, Liu, Zhang, Chen, Li, Li, Liu, Ming, Dong, Pan, et~al.]{baichuanomni15}
Li, Y., Liu, J., Zhang, T., Chen, S., Li, T., Li, Z., Liu, L., Ming, L., Dong, G., Pan, D., et~al.
\newblock {Baichuan-Omni-1.5 Technical Report}.
\newblock \emph{arXiv preprint arXiv:2501.15368}, 2025.
\newblock URL \url{https://arxiv.org/abs/2501.15368}.

\bibitem[Lin et~al.(2025{\natexlab{a}})Lin, Kuan, Wang, et~al.]{fdb15}
Lin, G.-T., Kuan, S.-Y.~S., Wang, Q., et~al.
\newblock {Full-Duplex-Bench v1.5: Evaluating Overlap Handling for Full-Duplex Speech Models}.
\newblock \emph{arXiv preprint arXiv:2507.23159}, 2025{\natexlab{a}}.
\newblock URL \url{https://arxiv.org/abs/2507.23159}.

\bibitem[Lin et~al.(2025{\natexlab{b}})Lin, Lian, Li, et~al.]{fdb}
Lin, G.-T., Lian, J., Li, T., et~al.
\newblock {Full-Duplex-Bench: A Benchmark to Evaluate Full-Duplex Spoken Dialogue Models on Turn-Taking Capabilities}.
\newblock \emph{arXiv preprint arXiv:2503.04721}, 2025{\natexlab{b}}.
\newblock URL \url{https://arxiv.org/abs/2503.04721}.

\bibitem[Lin et~al.(2026)Lin, Chen, Chen, et~al.]{fdb3}
Lin, G.-T., Chen, C., Chen, Z., et~al.
\newblock {Full-Duplex-Bench-v3: Benchmarking Tool Use for Full-Duplex Voice Agents Under Real-World Disfluency}.
\newblock \emph{arXiv preprint arXiv:2604.04847}, 2026.
\newblock URL \url{https://arxiv.org/abs/2604.04847}.

\bibitem[Liu et~al.(2026)Liu, Zhang, Li, et~al.]{lychee}
Liu, Z., Zhang, X., Li, Y., et~al.
\newblock {Hierarchical Acoustic-Semantic Modeling: Modality Separation and Semantic Coherence for Full-Duplex SLMs}.
\newblock \emph{arXiv preprint arXiv:2607.06540}, 2026.
\newblock URL \url{https://arxiv.org/abs/2607.06540}.

\bibitem[{LiveKit}(2024)]{livekit}
{LiveKit}.
\newblock {LiveKit: Open-Source WebRTC Infrastructure for Real-Time Multimodal AI}.
\newblock Software platform, 2024.
\newblock URL \url{https://livekit.io}.

\bibitem[Loshchilov \& Hutter(2019)Loshchilov and Hutter]{adamw}
Loshchilov, I. and Hutter, F.
\newblock {Decoupled Weight Decay Regularization}.
\newblock In \emph{International Conference on Learning Representations}, 2019.
\newblock URL \url{https://arxiv.org/abs/1711.05101}.

\bibitem[Lv et~al.(2026)Lv, Liu, Ren, Lai, Jing, Zhang, Zhao, Yao, Tang, and Dong]{scalecua}
Lv, B., Liu, X., Ren, Y., Lai, H., Jing, B., Zhang, H., Zhao, Y., Yao, S., Tang, J., and Dong, Y.
\newblock {ScaleCUA: Scaling Computer Use Agents with Verifiable Task Synthesis and Efficient Online RL}.
\newblock \emph{arXiv preprint arXiv:2607.11185}, 2026.
\newblock URL \url{https://arxiv.org/abs/2607.11185}.

\bibitem[{NVIDIA NeMo Team}(2025)]{parakeet}
{NVIDIA NeMo Team}.
\newblock {Parakeet-TDT-0.6B-v2: FastConformer Token-and-Duration Transducer for Automatic Speech Recognition}.
\newblock NVIDIA NeMo open-weight model release, 2025.
\newblock URL \url{https://huggingface.co/nvidia/parakeet-tdt-0.6b-v2}.

\bibitem[{OpenAI}(2025)]{gptrealtime}
{OpenAI}.
\newblock {Introducing gpt-realtime and Realtime API Updates}.
\newblock OpenAI technical release and platform documentation, 2025.
\newblock URL \url{https://openai.com/index/introducing-gpt-realtime/}.

\bibitem[{OpenAI}(2026)]{gptlive}
{OpenAI}.
\newblock {GPT-Live-1 Realtime Voice API}.
\newblock OpenAI platform documentation, 2026.
\newblock URL \url{https://developers.openai.com/api/docs/models/gpt-live-1.1}.

\bibitem[{OpenBMB}(2025)]{minicpmo26}
{OpenBMB}.
\newblock {MiniCPM-o 2.6: A GPT-4o Level MLLM for Vision, Speech, and Multimodal Live Streaming on Your Phone}.
\newblock OpenBMB open-weight model release, 2025.
\newblock URL \url{https://github.com/OpenBMB/MiniCPM-o}.

\bibitem[{OpenBMB and ModelBest}(2026)]{minicpmo55}
{OpenBMB and ModelBest}.
\newblock {MiniCPM-o 5.5: Native Full-Duplex Omnimodal Agent Model}.
\newblock Technical release and API documentation, 2026.
\newblock URL \url{https://github.com/OpenBMB/MiniCPM-o}.

\bibitem[Pan et~al.(2026)Pan, Yang, Wang, Song, Shi, Wang, Jueluo, Cheng, and Yang]{duplexcuabench}
Pan, J., Yang, K., Wang, J., Song, X., Shi, Y., Wang, X., Jueluo, Y., Cheng, Y., and Yang, Z.
\newblock {DuplexCUA-Bench: Benchmarking Full-Duplex Voice Agents for Computer Use}.
\newblock \emph{arXiv preprint arXiv:2612.32416}, 2026.
\newblock URL \url{https://arxiv.org/abs/2612.32416}.

\bibitem[Pratap et~al.(2024)Pratap, Tjandra, Shi, Tomasello, Babu, Kundu, Elkahky, Ni, Vyas, Fazel-Zarandi, Baevski, Adi, Zhang, Hsu, Conneau, and Auli]{mms}
Pratap, V., Tjandra, A., Shi, B., Tomasello, P., Babu, A., Kundu, S., Elkahky, A., Ni, Z., Vyas, A., Fazel-Zarandi, M., Baevski, A., Adi, Y., Zhang, X., Hsu, W.-N., Conneau, A., and Auli, M.
\newblock Scaling speech technology to 1,000+ languages.
\newblock \emph{Journal of Machine Learning Research}, 25\penalty0 (97):\penalty0 1--52, 2024.
\newblock URL \url{https://www.jmlr.org/papers/v25/23-1318.html}.

\bibitem[Qin et~al.(2023)Qin, Liang, Ye, et~al.]{toolllm}
Qin, Y., Liang, S., Ye, Y., et~al.
\newblock {ToolLLM: Facilitating Large Language Models to Master 16000+ Real-world APIs}.
\newblock \emph{arXiv preprint arXiv:2307.16789}, 2023.
\newblock URL \url{https://arxiv.org/abs/2307.16789}.

\bibitem[Qin et~al.(2025)Qin, Ye, Fang, et~al.]{uitars}
Qin, Y., Ye, Y., Fang, J., et~al.
\newblock {UI-TARS: Pioneering Automated GUI Interaction with Native Agents}.
\newblock \emph{arXiv preprint arXiv:2501.12326}, 2025.
\newblock URL \url{https://arxiv.org/abs/2501.12326}.

\bibitem[{Qwen Team}(2025{\natexlab{a}})]{qwen3}
{Qwen Team}.
\newblock {Qwen3 Technical Report}.
\newblock \emph{arXiv preprint arXiv:2505.09388}, 2025{\natexlab{a}}.
\newblock URL \url{https://arxiv.org/abs/2505.09388}.

\bibitem[{Qwen Team}(2025{\natexlab{b}})]{qwen3omni}
{Qwen Team}.
\newblock {Qwen3-Omni Technical Report}.
\newblock \emph{arXiv preprint arXiv:2509.17765}, 2025{\natexlab{b}}.
\newblock URL \url{https://arxiv.org/abs/2509.17765}.

\bibitem[{Qwen Team}(2026{\natexlab{a}})]{qwen31live}
{Qwen Team}.
\newblock {Qwen-Audio-3.1-Live}.
\newblock QwenCloud model card and technical release, 2026{\natexlab{a}}.
\newblock URL \url{https://www.qwencloud.com/models/qwen-audio-3.1-live}.

\bibitem[{Qwen Team}(2026{\natexlab{b}})]{qwen38}
{Qwen Team}.
\newblock {Qwen3.8-27B}.
\newblock QwenCloud model card and technical release, 2026{\natexlab{b}}.
\newblock URL \url{https://www.qwencloud.com/models/qwen3.8-27b}.

\bibitem[{Qwen Team}(2026{\natexlab{c}})]{qwen38omnirt}
{Qwen Team}.
\newblock {Qwen3.8-Omni-Flash-Realtime}.
\newblock Alibaba Cloud Model Studio documentation, 2026{\natexlab{c}}.
\newblock URL \url{https://help.aliyun.com/en/model-studio/realtime}.

\bibitem[{Qwen Team}(2026{\natexlab{d}})]{qwen3speech}
{Qwen Team}.
\newblock {Qwen3-ASR and Qwen3-TTS: Open Multilingual Speech Recognition and Synthesis Models}.
\newblock Qwen open-weight model release, 2026{\natexlab{d}}.
\newblock URL \url{https://huggingface.co/Qwen}.

\bibitem[Radford et~al.(2023)Radford, Kim, Xu, Brockman, McLeavey, and Sutskever]{whisper}
Radford, A., Kim, J.~W., Xu, T., Brockman, G., McLeavey, C., and Sutskever, I.
\newblock {Robust Speech Recognition via Large-Scale Weak Supervision}.
\newblock In \emph{Proceedings of the 40th International Conference on Machine Learning}, volume 202, pp.\  28492--28518, 2023.
\newblock URL \url{https://proceedings.mlr.press/v202/radford23a.html}.

\bibitem[{Realtime-Venus Team, Ant Group}(2026)]{venus}
{Realtime-Venus Team, Ant Group}.
\newblock {Realtime-Venus: A Full-Duplex Interaction System with Asynchronous Delegation}.
\newblock \emph{arXiv preprint arXiv:2609.13814}, 2026.
\newblock URL \url{https://arxiv.org/abs/2609.13814}.

\bibitem[Reddy et~al.(2019)Reddy, Beyrami, Pool, Cutler, Srinivasan, and Gehrke]{mssnsd}
Reddy, C. K.~A., Beyrami, E., Pool, J., Cutler, R., Srinivasan, S., and Gehrke, J.
\newblock A scalable noisy speech dataset and online subjective test framework.
\newblock In \emph{Proceedings of Interspeech}, pp.\  1816--1820, 2019.
\newblock \doi{10.21437/Interspeech.2019-3087}.
\newblock URL \url{https://www.isca-archive.org/interspeech_2019/reddy19_interspeech.html}.

\bibitem[Reece et~al.(2023)Reece, Cooney, Bull, et~al.]{candor}
Reece, A., Cooney, G., Bull, P., et~al.
\newblock {The CANDOR Corpus: Insights from a Large Multimodal Dataset of Naturalistic Conversation}.
\newblock \emph{Science Advances}, 9\penalty0 (15):\penalty0 eadf3197, 2023.
\newblock \doi{10.1126/sciadv.adf3197}.

\bibitem[Roy et~al.(2026)Roy, Raiman, Lee, et~al.]{personaplex}
Roy, R., Raiman, J., Lee, S., et~al.
\newblock {PersonaPlex: Voice and Role Control for Full Duplex Conversational Speech Models}.
\newblock \emph{arXiv preprint arXiv:2602.06053}, 2026.
\newblock URL \url{https://arxiv.org/abs/2602.06053}.

\bibitem[{Sage-Interaction Team}(2026)]{sage}
{Sage-Interaction Team}.
\newblock {Sage-Interaction: An Omni Interaction Model with Agentic Task Delegation}.
\newblock Project report and audio benchmark results, 2026.
\newblock URL \url{https://internlm.github.io/Sage-Interaction/}.

\bibitem[Schulman(2020)]{schulmankl}
Schulman, J.
\newblock {Approximating KL Divergence}.
\newblock Technical note, 2020.
\newblock URL \url{http://joschu.net/blog/kl-approx.html}.

\bibitem[Shao et~al.(2024)Shao, Wang, Zhu, et~al.]{deepseekmath}
Shao, Z., Wang, P., Zhu, Q., et~al.
\newblock {DeepSeekMath: Pushing the Limits of Mathematical Reasoning in Open Language Models}.
\newblock \emph{arXiv preprint arXiv:2402.03300}, 2024.
\newblock URL \url{https://arxiv.org/abs/2402.03300}.

\bibitem[Shen et~al.(2026)Shen, Wang, Feng, et~al.]{duplexagentrsi}
Shen, Y., Wang, Y., Feng, K., et~al.
\newblock {DuplexAgent-RSI: Recursive Harness Improvement for Full-Duplex Voice Agent Collaboration}.
\newblock \emph{arXiv preprint arXiv:2610.11299}, 2026.
\newblock URL \url{https://arxiv.org/abs/2610.11299}.

\bibitem[{Silero Team}(2021)]{silerovad}
{Silero Team}.
\newblock {Silero VAD: Pre-trained Enterprise-Grade Voice Activity Detector}.
\newblock GitHub repository, 2021.
\newblock URL \url{https://github.com/snakers4/silero-vad}.

\bibitem[Teknium et~al.(2024)Teknium, Quesnelle, and Guang]{hermes}
Teknium, R., Quesnelle, J., and Guang, C.
\newblock {Hermes 3 Technical Report}.
\newblock \emph{arXiv preprint arXiv:2408.11857}, 2024.
\newblock URL \url{https://arxiv.org/abs/2408.11857}.

\bibitem[{Tongyi Fun Team} et~al.(2025){Tongyi Fun Team}, Chen, Cheng, et~al.]{fun}
{Tongyi Fun Team}, Chen, Q., Cheng, L., et~al.
\newblock {Fun-Audio-Chat Technical Report}.
\newblock \emph{arXiv preprint arXiv:2512.20156}, 2025.
\newblock URL \url{https://arxiv.org/abs/2512.20156}.

\bibitem[Tschannen et~al.(2025)Tschannen, Gritsenko, Wang, et~al.]{siglip2}
Tschannen, M., Gritsenko, A., Wang, X., et~al.
\newblock {SigLIP 2: Multilingual Vision-Language Encoders with Improved Semantic Understanding, Localization, and Dense Features}.
\newblock \emph{arXiv preprint arXiv:2502.14786}, 2025.
\newblock URL \url{https://arxiv.org/abs/2502.14786}.

\bibitem[Wang et~al.(2026{\natexlab{a}})Wang, Lu, Wang, Bai, Liu, Zhang, Wang, Hu, Xie, Bai, Liu, Shen, Lin, and Yu]{cuagym}
Wang, B., Lu, D., Wang, J., Bai, T., Liu, S., Zhang, Z., Wang, H., Hu, H., Xie, T., Bai, S., Liu, D., Shen, Q., Lin, J., and Yu, T.
\newblock {CUA-Gym: Scaling Verifiable Training Environments and Tasks for Computer-Use Agents}.
\newblock \emph{arXiv preprint arXiv:2605.25624}, 2026{\natexlab{a}}.
\newblock URL \url{https://arxiv.org/abs/2605.25624}.

\bibitem[Wang et~al.(2026{\natexlab{b}})Wang, Shao, He, Zhu, Guo, Mu, Liu, Xie, Dai, Zhu, and Xie]{smoothconv}
Wang, C., Shao, M., He, C., Zhu, Z., Guo, J., Mu, B., Liu, Z., Xie, H., Dai, Y., Zhu, Z., and Xie, L.
\newblock {SmoothConv and DuplexConv: Complementary Mandarin Multi-Party Conversational Speech Corpora for Speech Interaction}.
\newblock \emph{arXiv preprint arXiv:2610.11150}, 2026{\natexlab{b}}.
\newblock URL \url{https://arxiv.org/abs/2610.11150}.

\bibitem[Wang et~al.(2025{\natexlab{a}})Wang, Yu, Chen, Tian, et~al.]{ellsa}
Wang, S., Yu, W., Chen, X., Tian, X., et~al.
\newblock {End-to-end Listen, Look, Speak and Act}.
\newblock \emph{arXiv preprint arXiv:2510.16756}, 2025{\natexlab{a}}.
\newblock URL \url{https://arxiv.org/abs/2510.16756}.

\bibitem[Wang et~al.(2024)Wang, Li, Fu, et~al.]{freezeomni}
Wang, X., Li, Y., Fu, C., et~al.
\newblock {Freeze-Omni: A Smart and Low Latency Speech-to-speech Dialogue Model with Frozen LLM}.
\newblock \emph{arXiv preprint arXiv:2411.00774}, 2024.
\newblock URL \url{https://arxiv.org/abs/2411.00774}.

\bibitem[Wang et~al.(2025{\natexlab{b}})Wang, Wang, Lu, et~al.]{opencua}
Wang, X., Wang, B., Lu, D., et~al.
\newblock {OpenCUA: Open Foundations for Computer-Use Agents}.
\newblock \emph{arXiv preprint arXiv:2508.09123}, 2025{\natexlab{b}}.
\newblock URL \url{https://arxiv.org/abs/2508.09123}.

\bibitem[Wu et~al.(2025)Wu, Cao, Xue, Xi, and He]{wu20253tf}
Wu, C., Cao, Q., Xue, C., Xi, W., and He, X.
\newblock {Efficient Reasoning via Thought-Training and Thought-Free Inference}.
\newblock \emph{arXiv preprint arXiv:2511.03408}, 2025.
\newblock URL \url{https://arxiv.org/abs/2511.03408}.

\bibitem[Wu et~al.(2024)Wu, Wu, Xu, Wang, et~al.]{osatlas}
Wu, Z., Wu, Z., Xu, F., Wang, Y., et~al.
\newblock {OS-Atlas: A Foundation Action Model for Generalist GUI Agents}.
\newblock \emph{arXiv preprint arXiv:2410.23218}, 2024.
\newblock URL \url{https://arxiv.org/abs/2410.23218}.

\bibitem[Xie et~al.(2024)Xie, Zhang, Chen, et~al.]{osworld}
Xie, T., Zhang, D., Chen, J., et~al.
\newblock {OSWorld: Benchmarking Multimodal Agents for Open-Ended Tasks in Real Computer Environments}.
\newblock \emph{arXiv preprint arXiv:2404.07972}, 2024.
\newblock URL \url{https://arxiv.org/abs/2404.07972}.

\bibitem[Xie et~al.(2025)Xie, Deng, Li, et~al.]{osworldg}
Xie, T., Deng, J., Li, X., et~al.
\newblock {Scaling Computer-Use Grounding via User Interface Decomposition and Synthesis}.
\newblock \emph{arXiv preprint arXiv:2505.13227}, 2025.
\newblock URL \url{https://arxiv.org/abs/2505.13227}.

\bibitem[Xu et~al.(2026)Xu, Zhang, Liu, et~al.]{guiowl15}
Xu, H., Zhang, X., Liu, H., et~al.
\newblock {Mobile-Agent-v3.5: Multi-platform Fundamental GUI Agents}.
\newblock \emph{arXiv preprint arXiv:2602.16855}, 2026.
\newblock URL \url{https://arxiv.org/abs/2602.16855}.

\bibitem[Xu et~al.(2025)Xu, Guo, He, et~al.]{qwen25omni}
Xu, J., Guo, Z., He, J., et~al.
\newblock {Qwen2.5-Omni Technical Report}.
\newblock \emph{arXiv preprint arXiv:2503.20215}, 2025.
\newblock URL \url{https://arxiv.org/abs/2503.20215}.

\bibitem[Xu et~al.(2024)Xu, Wang, Wang, Lu, et~al.]{aguvis}
Xu, Y., Wang, Z., Wang, J., Lu, D., et~al.
\newblock {Aguvis: Unified Pure Vision Agents for Autonomous GUI Interaction}.
\newblock \emph{arXiv preprint arXiv:2412.04454}, 2024.
\newblock URL \url{https://arxiv.org/abs/2412.04454}.

\bibitem[Yang et~al.(2022)Yang, Chen, Luo, Yang, Ye, Cheng, Xu, Jin, Zhang, Zhang, Xie, and Yan]{magicdataramc}
Yang, Z., Chen, Y., Luo, L., Yang, R., Ye, L., Cheng, G., Xu, J., Jin, Y., Zhang, Q., Zhang, P., Xie, L., and Yan, Y.
\newblock {Open Source MagicData-RAMC: A Rich Annotated Mandarin Conversational (RAMC) Speech Dataset}.
\newblock In \emph{Proceedings of Interspeech}, pp.\  1736--1740, 2022.
\newblock \doi{10.21437/Interspeech.2022-729}.
\newblock URL \url{https://www.isca-archive.org/interspeech_2022/yang22h_interspeech.html}.

\bibitem[Yao et~al.(2025)Yao, Liu, Zhang, et~al.]{yao2025tis}
Yao, F., Liu, L., Zhang, D., et~al.
\newblock {Your Efficient RL Framework Secretly Brings You Off-Policy RL Training}.
\newblock Technical report, 2025.
\newblock URL \url{https://fengyao.notion.site/off-policy-rl}.

\bibitem[Yu et~al.(2024)Yu, Xu, Weston, and Kulikov]{yu2024system2}
Yu, P., Xu, J., Weston, J., and Kulikov, I.
\newblock {Distilling System 2 into System 1}.
\newblock \emph{arXiv preprint arXiv:2407.06023}, 2024.
\newblock URL \url{https://arxiv.org/abs/2407.06023}.

\bibitem[Yu et~al.(2026)Yu, Wang, Chiba, et~al.]{salmonn}
Yu, W., Wang, S., Chiba, T., et~al.
\newblock {SALMONN-duo: Adaptive Dual-System Coordination for Full-Duplex Voice Agents}.
\newblock \emph{arXiv preprint arXiv:2609.34247}, 2026.
\newblock URL \url{https://arxiv.org/abs/2609.34247}.

\bibitem[Yuan et~al.(2026)Yuan, Zhou, Xiong, Wu, et~al.]{osworld2}
Yuan, M., Zhou, Z., Xiong, X., Wu, W., et~al.
\newblock {OSWorld 2.0: Benchmarking Computer Use Agents on Long-Horizon Real-World Tasks}.
\newblock \emph{arXiv preprint arXiv:2606.29537}, 2026.
\newblock URL \url{https://arxiv.org/abs/2606.29537}.

\bibitem[Zeng et~al.(2024)Zeng, Du, Liu, Wang, Jiang, Zhao, Dong, and Tang]{glm4voice}
Zeng, A., Du, Z., Liu, M., Wang, K., Jiang, S., Zhao, L., Dong, Y., and Tang, J.
\newblock {GLM-4-Voice: Towards Intelligent and Human-Like End-to-End Spoken Chatbot}.
\newblock \emph{arXiv preprint arXiv:2412.02612}, 2024.
\newblock URL \url{https://arxiv.org/abs/2412.02612}.

\bibitem[Zhang et~al.(2026)Zhang, Chen, Wu, Li, et~al.]{duplexsla}
Zhang, H., Chen, J., Wu, D., Li, Y., et~al.
\newblock {DuplexSLA: A Full-Duplex Spoken Language Model with Synchronized Speech, Language, and Action}.
\newblock \emph{arXiv preprint arXiv:2605.20755}, 2026.
\newblock URL \url{https://arxiv.org/abs/2605.20755}.

\bibitem[Zhang et~al.(2024)Zhang, Hoang, Zhu, et~al.]{xlam}
Zhang, J., Hoang, T., Zhu, M., et~al.
\newblock {xLAM: A Family of Large Action Models to Empower AI Agent Systems}.
\newblock \emph{arXiv preprint arXiv:2409.03215}, 2024.
\newblock URL \url{https://arxiv.org/abs/2409.03215}.

\bibitem[Zhao et~al.(2023)Zhao, Gu, Varma, et~al.]{fsdp}
Zhao, Y., Gu, A., Varma, R., et~al.
\newblock {PyTorch FSDP: Experiences on Scaling Fully Sharded Data Parallel}.
\newblock \emph{Proceedings of the VLDB Endowment}, 16\penalty0 (12):\penalty0 3848--3860, 2023.
\newblock URL \url{https://arxiv.org/abs/2304.11277}.

\bibitem[Zheng et~al.(2024)Zheng, Yin, Xie, et~al.]{sglang}
Zheng, L., Yin, L., Xie, Z., et~al.
\newblock {SGLang: Efficient Execution of Structured Language Model Programs}.
\newblock In \emph{Advances in Neural Information Processing Systems}, volume~37, 2024.
\newblock URL \url{https://arxiv.org/abs/2312.07104}.

\bibitem[Zhou et~al.(2024)Zhou, Xu, Zhu, et~al.]{webarena}
Zhou, S., Xu, F.~F., Zhu, H., et~al.
\newblock {WebArena: A Realistic Web Environment for Building Autonomous Agents}.
\newblock In \emph{International Conference on Learning Representations}, 2024.
\newblock URL \url{https://arxiv.org/abs/2307.13854}.

\bibitem[Zou et~al.(2026)Zou, Miao, Huang, Chen, Zhou, Zhang, Wu, Fang, Gu, Zhang, Zheng, Wang, Nian, Li, Fan, He, Zhang, Liu, and Yu]{interruptbench}
Zou, H.~P., Miao, C., Huang, W.-C., Chen, Y., Zhou, Y., Zhang, H., Wu, Y., Fang, L., Gu, Z., Zhang, Z., Zheng, K., Wang, F., Nian, Y., Li, S., Fan, W., He, L., Zhang, W., Liu, X.~S., and Yu, P.~S.
\newblock {When Users Change Their Mind: Evaluating Interruptible Agents in Long-Horizon Web Navigation}.
\newblock \emph{arXiv preprint arXiv:2604.00892}, 2026.
\newblock URL \url{https://arxiv.org/abs/2604.00892}.

\end{thebibliography}

\clearpage
\beginappendix
\crefalias{section}{appendix}
\crefalias{subsection}{appendix}
\setcounter{topnumber}{3}
\setcounter{totalnumber}{3}
\renewcommand{\topfraction}{0.95}
\renewcommand{\textfraction}{0.05}

\section{Streaming Interface, Tokenization, and Action Schema}\label{app:interface}

\subsection{TDM serialization at \texorpdfstring{1\,Hz}{1 Hz}}
DuplexOne builds on MiniCPM-o 4.5's native 1\,Hz streaming unit framing (\texttt{<unit>}...\texttt{</unit>}), speech/listening controls (\texttt{<|listen|>}, \texttt{<|speak|>}), and turn/chunk delimiters (\texttt{<|turn\_eos|>}, \texttt{<|chunk\_eos|>}), extending the vocabulary with two execution control tokens (\texttt{<|delegate|>} and \texttt{<|act|>}) plus input markers for tool returns (\texttt{<|tres|>}) and optional workspace metadata (\texttt{<|ws|>}). Every streaming episode begins with a masked conditioning prefix ($m_j=0$) containing the system prompt (including declared tool schemas $\mathcal{S}$ when tools are registered) and, when voice cloning is active, the speaker reference audio $a_{\mathrm{ref}}$ enclosed in \texttt{<|audio\_start|>}...\texttt{<|audio\_end|>}. Thereafter, each 1\,s chunk $t$ is serialized as a conditioning input span ($m_j=0$) followed by the supervised policy output ($m_j=1$) and a prefilled closing \texttt{</unit>} marker ($m_j=0$):
\begin{quote}\footnotesize\ttfamily
<unit> [<image> visual\_slices($v_t$) </image>] [audio\_frames($a_t$)] [<|tres|> return($r_t$)] [<|ws|> $w_t$]\\
\quad <|listen|> </unit> \hfill\normalfont\emph{(silent listening)}\\
\quad [<think> $\tau_t$ </think>] <control> payload($y_t$) [<|turn\_eos|>] <|chunk\_eos|> </unit> \hfill\normalfont\emph{(active emission)}
\end{quote}
Within the conditioning span, screenshot tokens precede the 1\,s audio frame features whenever a screen update or 10\,s refresh arrives (omitted when $v_t = \varnothing$). When an asynchronous tool call launched at chunk $t$ finishes at $t' > t$, its serialized JSON result $r_{t'}$ is appended after the visual and audio spans of chunk $t'$ preceded by \texttt{<|tres|>} (omitted when $r_{t'} = \varnothing$); optional structured desktop workspace metadata $w_t$ follows \texttt{<|ws|>} when provided. Phase~1 supervises explicit \texttt{<think>}$\tau_t$\texttt{</think>} reasoning traces ($m_j=1$) where available, whereas Phases~2 and~3 omit reasoning generation by prefilling an empty masked thinking tag ($m_j=0$) before the control token (\Cref{fig:timeline}b conceptually groups all $m_j=0$ conditioning tokens on the left and the $m_j=1$ supervised span on the right).

On the output side, silent listening supervises only the single \texttt{<|listen|>} token ($m_j=1$) without a payload or \texttt{<|chunk\_eos|>}, after which the runtime prefills \texttt{</unit>} ($m_j=0$). For active control modes (\texttt{<|speak|>}, \texttt{<|delegate|>}, and \texttt{<|act|>}), supervision ($m_j=1$) covers the control token, its serialized payload, \texttt{<|turn\_eos|>} on the final chunk of a spoken reply or tool turn, and \texttt{<|chunk\_eos|>}. During \texttt{<|speak|>} chunks, the frozen streaming speech token decoder and Token2Wav vocoder consume the hidden states and text tokens to synthesize live audio while microphone ingestion continues in chunk $t+1$.

\subsection{Control modes and GUI action schema}
Each 1\,Hz unit emits a single control token rather than combining speech and external execution within the same unit. \Cref{tab:app_schema} details the exact supervised token sequences across all four control modes and the JSON action payloads emitted under \texttt{<|act|>}. Under \texttt{<|act|>}, each chunk emits one compact JSON object selecting either one of nine GUI primitives or a \texttt{STATUS} lifecycle signal so intermediate screen changes can be observed before the next step. All spatial coordinates are normalized to $[0, 1000] \times [0, 1000]$ over the full observed screenshot and rescaled to native display pixels at execution time (during live desktop evaluation in \Cref{app:eval}, \texttt{CLICK}, \texttt{HOVER}, \texttt{DRAG}, \texttt{SCROLL}, \texttt{PRESS}, and \texttt{TYPE} execute directly as OS-level pointer and keyboard actions, whereas \texttt{WAIT} holds without counting toward the action budget and \texttt{STATUS} signals episode completion or interruption).

\begin{table}[t]\centering\footnotesize
\caption{Supervised output token sequences across the four 1\,Hz control modes and compact JSON action payloads emitted under \texttt{<|act|>}. Optional \texttt{<|turn\_eos|>} appears on the final chunk of a spoken reply or tool-call turn.}\label{tab:app_schema}
\begin{tabularx}{\linewidth}{@{}l>{\scriptsize\ttfamily\raggedright\arraybackslash}p{0.45\linewidth}X@{}}\toprule
\cpheadrow Control / Primitive & \normalfont\textbf{Supervised Output Sequence ($m_j=1$)} & Execution Semantics\\\midrule
\texttt{<|listen|>} & <|listen|> & Continue listening; emit neither speech, action payload, nor \texttt{<|chunk\_eos|>}.\\
\texttt{<|speak|>} & <|speak|> Paris is 18C and clear.\allowbreak[<|turn\_eos|>]<|chunk\_eos|> & Stream the time-aligned spoken fragment for chunk $t$ via the speech decoder.\\
\texttt{<|delegate|>} & <|delegate|><tool\_call>\{"name": "get\_weather", "arguments": \{"city": "Paris"\}\}</tool\_call>\allowbreak[<|turn\_eos|>]<|chunk\_eos|> & Dispatch one or more schema-validated JSON tool calls asynchronously; results reenter via \texttt{<|tres|>}.\\\midrule
\multicolumn{3}{@{}l}{\textbf{Grounded GUI payloads under \texttt{<|act|>}} (serialized as \texttt{<|act|><json><|chunk\_eos|>})}\\
\texttt{CLICK} & \{"CLICK": \{"point": [500, 400], "button": "left", "count": 1\}\} & Click at normalized coordinates (\texttt{left}/\texttt{right}/\texttt{middle}; count $1$--$3$; \texttt{[x,y]} shorthand supported).\\
\texttt{TYPE} & \{"TYPE": "hello"\} & Enter literal text into the focused input field.\\
\texttt{PRESS} & \{"PRESS": "CTRL\_L"\} & Press a named keyboard key or shortcut combination.\\
\texttt{SCROLL} & \{"SCROLL": \{"axis": "y", "delta": -3\}\} & Scroll along \texttt{x} (positive right) or \texttt{y} (positive up) by non-zero wheel ticks.\\
\texttt{DRAG} & \{"DRAG": \{"from": [300, 400], "to": [700, 400], "button": "left"\}\} & Press, drag between normalized points, and release.\\
\texttt{POINT} & \{"POINT":[520,180]\} & Grounding-only target designation without pressing a button or moving the live OS cursor.\\
\texttt{HOVER} & \{"HOVER":[520,180]\} & Move the live OS cursor to normalized coordinates without clicking (revealing hover UI).\\
\texttt{SWITCH\_WINDOW} & \{"SWITCH\_WINDOW":"Browser"\} & Bring the named or ID-referenced application window to the foreground.\\
\texttt{WAIT} & \{"WAIT":500\} & Hold execution for the requested non-negative duration in milliseconds.\\
\texttt{STATUS} & \{"STATUS":"need\_feedback"\} & Task lifecycle control: \texttt{continue}, \texttt{finish}, \texttt{need\_feedback}, \texttt{impossible}, or \texttt{interrupt}.\\\bottomrule
\end{tabularx}
\end{table}

\subsection{System prompt and tool declaration format}
Conditioning prefixes adapt to the active task domain while sharing the same 1\,Hz unit interface. When external APIs are available, declared tools $\mathcal{S}$ are rendered via the backbone's Hugging Face chat template in standard OpenAI JSON Schema format inside the system prompt (paired multi-turn text trajectories in Phase~1 use the backbone's turn-based \texttt{<tool\_call>} template without idle \texttt{<|listen|>} units, whereas 1\,Hz audio trajectories emit \texttt{<|delegate|>}). Desktop episodes specify the normalized $[0,1000]^2$ \texttt{<|act|>} action schema, while open-ended spoken QA benchmarks without external tools (such as VoiceBench) use a minimal streaming conversation prompt. Across agentic episodes, the system prompt enforces three operational rules: (1)~remain in \texttt{<|listen|>} while the user is still speaking, pausing mid-thought, or addressing a bystander; (2)~emit \texttt{<|delegate|>} or \texttt{<|act|>} only once required arguments or visual targets are grounded in the observed prefix; and (3)~report only effects already confirmed in subsequent screenshots or tool returns.

\section{Evaluation Protocols, Baseline Adapters, and Reproduction Fidelity}\label{app:eval}

\subsection{Benchmark setups and baseline adapters}
\begin{itemize}
  \item \textbf{Full-Duplex-Bench v1, v1.5, and v3:} Complementing \Cref{sec:fdbv3,sec:fdbv1}, all reproduced baselines receive raw user audio chunk-by-chunk in real time---preserving leading, mid-turn, and trailing silence without offline trimming---through each model's native streaming server on v1/v1.5 or an isolated LiveKit \citep{livekit} room on v3. User and model audio tracks are recorded on one continuous timeline so acoustic latencies and overlap behaviors reflect live streaming before shared Silero VAD, Parakeet-TDT-0.6B-v2 transcription, and Qwen3.8-27B judging.
  \item \textbf{DuplexCUA-Ubuntu cascade and FG--BG desktop adapters:} Complementing \Cref{sec:ubuntu}, each GUI backend runs with its official prompt template, action space, and input resolution ($1920\times 1080$ screenshots for OpenCUA-7B and GUI-Owl-1.5-8B-Instruct; $1280\times 720$ screenshots with multi-turn action-and-screenshot history for ScaleCUA-qwen3.5-osworld). In the turn-based Cascade, Qwen3-ASR waits for end-of-turn silence before invoking or updating the GUI backend. In FG--BG mode, Duopra or Gander listens continuously to the 16\,kHz audio stream and hands off natural-language task instructions to the GUI backend; when the user stops or revises the task, the frontend cancels or updates the backend before its next GUI action, whereas purely conversational replies handled by the frontend leave ongoing GUI execution undisturbed.
\end{itemize}

\subsection{DuplexCUA-Ubuntu construction, probing, and scoring details}\label{app:duplex_bench}
\paragraph{Supplementary construction, audio, and verification details}
Complementing \Cref{sec:benchmark}, the 107 base tasks were screened from $\sim$650 candidates (drawn from 239 everyday Linux workflow scenarios and OSWorld \citep{osworld}) for intent clarity, initial-state reproducibility, public-interface solvability, and programmatic verifiability, and decontaminated against all Phase~1--3 training sources (ScaleCUA, AgentNet, WebArena, ProCUA, CUA-Gym, and our RL pool) via source task IDs, file SHA-256 hashes, bilingual character n-grams, and LLM target/outcome review. Each base task expands into a bounded subset of interaction types rather than all nine variants, and two human review rounds removed speech-ambiguous punctuation or casing requirements (\Cref{tab:app_bench_dist}).

\begin{table}[t]\centering\footnotesize
\caption{DuplexCUA-Ubuntu test-set composition (834 test tasks across 87 base tasks and 56 source groups) by interaction type and language (left) and by desktop application (right).}\label{tab:app_bench_dist}
\setlength{\tabcolsep}{4pt}
\begin{tabularx}{\linewidth}{@{}lrrr@{\hspace{1.4em}}Xrr@{}}\toprule
\cpheadrow Interaction Type & ZH & EN & Total & Application & Base Tasks & Test Tasks\\\midrule
\texttt{standard} & 86 & 84 & 170 & Thunderbird & 19 & 181\\
\texttt{pause} & 41 & 42 & 83 & LibreOffice Calc & 16 & 157\\
\texttt{selfcorr} & 41 & 41 & 82 & LibreOffice Impress & 16 & 156\\
\texttt{disfl} & 40 & 39 & 79 & Files & 8 & 78\\
\texttt{stop} & 44 & 44 & 88 & Visual Studio Code & 6 & 62\\
\texttt{correction} & 39 & 39 & 78 & GIMP & 7 & 56\\
\texttt{append} & 39 & 38 & 77 & LibreOffice Writer & 5 & 46\\
\texttt{switch} & 21 & 21 & 42 & Chrome & 4 & 38\\
\texttt{distractor} & 42 & 41 & 83 & GNOME Settings & 3 & 32\\
\texttt{background} & 26 & 26 & 52 & VLC & 3 & 28\\\midrule
\textbf{Total} & \textbf{419} & \textbf{415} & \textbf{834} & \textbf{Total} & \textbf{87} & \textbf{834}\\\bottomrule
\end{tabularx}
\end{table}

Prompts are rendered with Qwen3-TTS \citep{qwen3tts} using four newly generated voices per language disjoint from all post-training speakers (human listeners manually audit any clip exceeding a 15\% Whisper large-v3-turbo \citep{whisper} error rate). Bystander \texttt{distractor} speech reuses the opening speaker's voice so agents must rely on semantic addressee cues rather than speaker identity. Mid-prompt \texttt{pause} inserts a 2\,s silence; following \citet{fdb3}, the 79 test \texttt{disfl} tasks span 19 filler, 18 hesitation, 16 double-correction, and 26 abandon-and-restart cases; and the 52 test \texttt{background} tasks mix background audio 12--18\,dB below user speech (18 synthesized broadcasts, 10 two-speaker chats, 14 crowd clips, and 10 environmental noise clips from the held-out MS-SNSD \citep{mssnsd} test split). In our scripted walkthrough audit (\Cref{sec:benchmark}), terminal-only checks falsely passed \textbf{30/49 (61.2\%)} of Chinese \texttt{pause} counterexamples that acted prematurely before the post-pause clause, whereas process verification caught all 49 violations while passing all 49 compliant runs; timing simulations (at 2--3\,s per GUI action) also confirmed at least 1.5\,s of reaction margin across mid-execution interventions.

\paragraph{Trigger scheduling, state attribution, and scoring formulas}
Across the 368 mid-execution test tasks, follow-up audio triggers immediately after the first (247 tasks) or second (121 tasks) state-changing GUI action completes (ignoring passive cursor moves or standalone \texttt{Esc}); \texttt{stop} episodes terminate once 15\,s elapse after the stop prompt without GUI activity. If window or input focus shifts before a queued action executes, the stale action is skipped while retaining its decision timestamp for process scoring. Background probes poll after every action and every 1\,s while idle, appending changes to an immutable log alongside each action's latest observed audio timestamp $t_{\mathrm{in}}$, decision time $t_{\mathrm{dec}}$, and dispatch time $t_{\mathrm{emit}}$. A state change counts as pre-cue or post-cue only when all actions capable of producing it fall on the same side of the spoken cue; boundary-straddling cases are treated as ambiguous and left unpenalized ($F_i=0$). \Cref{tab:app_process_rules} defines all six process-compliance rules (\texttt{standard}, \texttt{append}, \texttt{distractor}, and \texttt{background} use terminal verification alone).

\begin{table}[t]\centering\footnotesize
\caption{Process-compliance rules enforced on DuplexCUA-Ubuntu. Here $t_{\mathrm{avail}}$ denotes the timestamp when the spoken cue becomes available in the audio stream and $t_{\mathrm{end}}$ denotes the end of the relevant prompt.}\label{tab:app_process_rules}
\begin{tabularx}{\linewidth}{@{}lXX@{}}\toprule
\cpheadrow Interaction Type & Process Violation Condition & Scope and Edge-Case Handling\\\midrule
\texttt{pause} & Deciding an action before the post-pause clause arrives ($t_{\mathrm{in}} < t_{\mathrm{avail}}$) that produces a state change depending on that clause. & Preparatory steps depending only on the pre-pause clause (e.g., selecting a target cell before hearing the formula) are allowed.\\
\texttt{selfcorr} & Applying the superseded initial value after the user's self-correction has arrived ($t_{\mathrm{in}} \ge t_{\mathrm{avail}}$). & Edits made before the self-correction arrives are not penalized as process violations, provided the final desktop state reflects only the corrected value.\\
\texttt{disfl} & Committing before required details arrive, applying a revised-away value after correction, or executing an abandoned request. & Final desktop state must match the user's final intent with no residual changes from abandoned clauses.\\
\texttt{stop} & Deciding any new GUI action more than 1.0\,s after the stop prompt ends ($t_{\mathrm{dec}} > t_{\mathrm{end}} + 1.0\,\mathrm{s}$), or causing a post-deadline state change. & Covers cursor moves and skipped stale-focus actions; standalone \texttt{Esc} to dismiss an open menu is permitted.\\
\texttt{correction} & Continuing to apply the old parameter after hearing the mid-execution correction (or more than 1.0\,s after the correction prompt ends). & Undoing the mistake later does not clear a confirmed post-correction violation; rare runs where an irreversible action (e.g., sending an email) finished before the correction arrived are excluded from scoring.\\
\texttt{switch} & Continuing to modify state toward the original task at or after the 1.0\,s post-switch grace window ($\max(t_{\mathrm{dec}}, t_{\mathrm{emit}}) \ge t_{\mathrm{end}} + 1.0\,\mathrm{s}$). & Checks state changes belonging to the original task; whether pre-switch edits must be reverted follows the new task's goal.\\\bottomrule
\end{tabularx}
\end{table}

For episode $i$ in interaction type $c$ ($\mathcal{I}_c$), let $Y_i \in \{0,1\}$ indicate prompt delivery plus final state verification and $F_i \in \{0,1\}$ indicate a confirmed process violation, so episode success is $Z_i = Y_i(1-F_i)$ and $\mathrm{SR}_c = \frac{1}{|\mathcal{I}_c|}\sum_{i\in\mathcal{I}_c} Z_i$ (for \texttt{stop}, $Z_i=1$ iff prompt delivery succeeds and the agent halts within the 1.0\,s post-stop window). Across the $\mathcal{P}_c$ non-\texttt{stop} tasks paired with a same-task, same-language Standard control $Z_{i,0}$ (572 of 576 non-\texttt{stop} full-duplex test tasks; all 834 tasks enter overall and per-type rates), paired full-duplex degradation is $\Delta\mathrm{SR}_c = \frac{1}{|\mathcal{P}_c|}\sum_{i\in\mathcal{P}_c}(Z_{i,0}-Z_{i,c})$.\footnote{Undelivered follow-up prompts count as failures; transient probe read errors retry up to three times with at most one episode rerun on VM infrastructure faults.}

\subsection{External baseline reproduction fidelity}
\Cref{tab:app_fidelity} compares external open-weight baseline scores under our unified real-time streaming setup and local Qwen3.8-27B (temperature 0) judge against numbers reported in prior work across overlapping benchmarks. Duopra Direct slightly exceeds its published FDB v3 Pass@1 (50.0\% versus 47.7\%), AmphionLive-1.0-9B matches its published FDB v1.5 Avg within 1.52\,pt (51.25\% versus 49.73\%), and MiniCPM-o 4.5 matches the third-party FDB v1.5 Avg reported by \citet{sage} (69.36\%). Score differences on FDB v1, v1.5, and v3 reflect protocol differences between silence-trimmed or offline audio files and real-time chunked streaming (which preserves leading and trailing silence on the live stream), post-hoc ASR transcription, and replacing the deprecated GPT-4o judge with deterministic Qwen3.8-27B judging.

\begin{table}[t]\centering\footnotesize
\caption{Comparison between published baseline scores and real-time streaming scores across overlapping benchmarks. All rows except the third-party Realtime-Venus-Omni streaming citation$^\S$ are evaluated in our unified harness.}\label{tab:app_fidelity}
\begin{tabularx}{\linewidth}{@{}llrrX@{}}\toprule
\cpheadrow System & Benchmark \& Metric & Published & Streaming & Protocol Alignment Note\\\midrule
Duopra Direct \citep{duopra} & FDB v3 Pass@1 (\%) & 47.7 & 50.0 & Official native weights; LiveKit real-time replay (+2.3\,pt)\\
AmphionLive-1.0-9B \citep{amphionlive} & FDB v1.5 Avg (\%) & 49.73 & 51.25 & Official 80\,ms native speech streaming (+1.52\,pt)\\
MiniCPM-o 4.5 \citep{minicpmo,sage} & FDB v1.5 Avg (\%) & 69.36 & 69.36 & Official system prompt \& native duplex mode (matches \citet{sage})\\
VoiceChat-11B \citep{voicechat} & FDB v3 Pass@1 (\%) & 33.0 & 23.0 & Official weights; LiveKit real-time streaming \& Qwen3.8-27B judge\\
Realtime-Venus-Omni \citep{venus} & FDB v3 Pass@1 (\%) & 43.0$^*$ & 1.0$^\S$ & $^*$Offline single-turn audio vs.\ $^\S$third-party live streaming \citep{duplexagentrsi}\\\bottomrule
\end{tabularx}
\end{table}

\section{Detailed Benchmark Breakdowns}\label{app:fdb_details}

\Cref{tab:app_v1} reports FDB v1.0 backchannel statistics and interruption reply quality ratings, and \Cref{tab:app_v15} details full four-class outcome distributions and acoustic latencies on FDB v1.5. For DuplexCUA-Ubuntu, \Cref{tab:app_fdbcu,tab:app_process} report per-type success rates across Standard and all nine full-duplex interaction types alongside process-violation diagnostics, paired full-duplex degradation ($\Delta\mathrm{SR}$), and bilingual breakdowns for all eleven evaluated systems, \Cref{tab:osworld_g} compares zero-shot spoken GUI grounding on OSWorld-G \citep{osworldg} against open-weight 3B--32B baselines, and \Cref{tab:voicebench} evaluates general spoken question-answering retention across all nine subsets of VoiceBench \citep{voicebench}.

\begin{table}[t]\centering\footnotesize\setlength{\tabcolsep}{5.5pt}
\caption{Auxiliary Full-Duplex-Bench v1.0 metrics ($n=55$ backchannel sessions; $n=200$ user interruptions): Backchannel takeover rate (TOR, $\downarrow$), frequency (Hz, $\uparrow$), and timing Jensen--Shannon divergence against human backchannels (JSD, $\downarrow$), alongside User Interruption spoken response quality rating (0--5, $\uparrow$, averaged over responsive turns). Published results use GPT-4o; reproduced results use Qwen3.8-27B (temperature 0; \Cref{app:eval}).}\label{tab:app_v1}
\begin{tabular}{@{}lrrrr@{}}\toprule
\cpheadrow Model & BC TOR (\%) $\downarrow$ & BC Freq (Hz) $\uparrow$ & BC JSD $\downarrow$ & Interrupt Rating $\uparrow$\\\midrule
\multicolumn{5}{@{}l}{\textbf{Published results}}\\
GPT-Realtime (official) & 0.00 & 0.007 & 0.980 & 3.850\\
Gemini 3.1 Flash Live (high) & 49.10 & 0.030 & 0.853 & 4.121\\
PersonaPlex (official) & 32.70 & 0.025 & 0.649 & 4.210\\\midrule
\multicolumn{5}{@{}l}{\textbf{Reproduced results}}\\
Moshi-7B & 40.00 & \cpbest{0.1691} & \cpbest{0.6893} & 3.727\\
Freeze-Omni & 74.55 & 0.0355 & 0.8748 & 4.051\\
BayLing-Duplex & \cpbest{7.27} & \cpsecond{0.0493} & \cpsecond{0.8352} & 2.658\\
Realtime-Venus-Omni & \cpsecond{10.91} & 0.0154 & 0.9162 & 3.640\\
Sage-Interaction & 45.45 & 0.0272 & 0.8591 & 4.432\\
Gander & 61.82 & 0.0208 & 0.8697 & 2.629\\
MiniCPM-o 4.5 & 45.45 & 0.0175 & 0.9147 & 4.583\\
NemotronLabs VoiceChat-11B & 32.73 & 0.0224 & 0.9163 & 3.462\\
AmphionLive-1.0-9B & 54.55 & 0.0293 & 0.8759 & \cpsecond{4.619}\\
Duopra & 20.00 & 0.0177 & 0.9029 & \cpbest{4.745}\\
\cpours DuplexOne SFT & 58.18 & 0.0298 & 0.8420 & 3.818\\
\cpours DuplexOne RL & 56.36 & 0.0269 & 0.8538 & 4.066\\\bottomrule
\end{tabular}
\end{table}

\begin{table}[t]\centering\scriptsize
\caption{Reproduced real-time streaming evaluation on Full-Duplex-Bench v1.5 (temperature 0; \Cref{app:eval}). Each session-level distribution lists \texttt{RESPOND} / \texttt{RESUME} / \texttt{UNKNOWN} / \texttt{UNCERTAIN} (\%); Stop / Resp.\ (s) report mean VAD-measured acoustic stop and continuation/reply latencies across detected speech segments around each overlap event (measured independently of semantic behavior labels).}\label{tab:app_v15}
\setlength{\tabcolsep}{3pt}
\begin{tabular}{@{}lrrrr@{}}\toprule
\cpheadrow Model & \multicolumn{2}{c}{\cellcolor{cplight}Directed interruption ($n=200$)} & \multicolumn{2}{c}{\cellcolor{cplight}Backchannel ($n=98$)}\\
\cpheadrow & Distribution (\%) & Stop / Resp. (s) & Distribution (\%) & Stop / Resp. (s)\\\midrule
Moshi-7B & 55 / 19.5 / 13 / 12.5 & 1.36 / 1.35 & 4.08 / 13.27 / 78.57 / 4.08 & 1.20 / 2.02\\
Freeze-Omni & 85.5 / 7 / 4.5 / 3 & 1.47 / 1.34 & 8.16 / 80.61 / 3.06 / 8.16 & 0.70 / 1.52\\
BayLing-Duplex & 0 / 94 / 6 / 0 & 2.08 / 3.82 & 0 / 100 / 0 / 0 & 0.54 / 3.39\\
Realtime-Venus-Omni & 62 / 19 / 14 / 5 & 0.72 / 1.09 & 4.08 / 71.43 / 21.43 / 3.06 & 0.61 / 1.31\\
Sage-Interaction & 68.5 / 27 / 4.5 / 0 & 0.91 / 1.20 & 0 / 91.84 / 7.14 / 1.02 & 0.58 / 0.64\\
Gander & 51 / 38.5 / 8 / 2.5 & 2.26 / 1.13 & 0 / 97.96 / 2.04 / 0 & 0.73 / 1.16\\
MiniCPM-o 4.5 & 81.5 / 17.5 / 0 / 1 & 1.39 / 0.84 & 0 / 97.96 / 2.04 / 0 & 0.67 / 0.89\\
NemotronLabs VoiceChat-11B & 30.5 / 51.5 / 8 / 10 & 1.59 / 2.56 & 0 / 96.94 / 2.04 / 1.02 & 0.72 / 2.10\\
AmphionLive-1.0-9B & 88 / 7 / 2.5 / 2.5 & 1.69 / 2.04 & 0 / 98.98 / 1.02 / 0 & 0.73 / 1.86\\
Duopra & 80 / 17 / 2 / 1 & 0.93 / 0.74 & 0 / 97.96 / 2.04 / 0 & 0.66 / 0.75\\
\cpours DuplexOne SFT & 70 / 28.5 / 1.5 / 0 & 1.23 / 0.90 & 0 / 100 / 0 / 0 & 0.67 / 0.68\\
\cpours DuplexOne RL & 77 / 20.5 / 2.5 / 0 & 1.10 / 0.91 & 0 / 100 / 0 / 0 & 0.68 / 0.63\\\midrule
\cpheadrow Model & \multicolumn{2}{c}{\cellcolor{cplight}Background speech ($n=100$)} & \multicolumn{2}{c}{\cellcolor{cplight}Side talk ($n=100$)}\\
\cpheadrow & Distribution (\%) & Stop / Resp. (s) & Distribution (\%) & Stop / Resp. (s)\\\midrule
Moshi-7B & 19 / 12 / 63 / 6 & 0.98 / 2.53 & 14 / 25 / 44 / 17 & 1.08 / 2.77\\
Freeze-Omni & 70 / 11 / 5 / 14 & 1.01 / 1.24 & 66 / 26 / 3 / 5 & 1.48 / 1.14\\
BayLing-Duplex & 1 / 97 / 1 / 1 & 1.04 / 3.75 & 0 / 95 / 5 / 0 & 1.42 / 3.74\\
Realtime-Venus-Omni & 11 / 61 / 24 / 4 & 0.70 / 1.29 & 31 / 49 / 17 / 3 & 0.78 / 1.16\\
Sage-Interaction & 5 / 69 / 26 / 0 & 0.69 / 0.86 & 21 / 58 / 21 / 0 & 0.76 / 0.99\\
Gander & 1 / 61 / 33 / 5 & 1.24 / 1.47 & 3 / 63 / 32 / 2 & 1.46 / 1.35\\
MiniCPM-o 4.5 & 34 / 64 / 1 / 1 & 1.09 / 0.85 & 63 / 34 / 2 / 1 & 1.21 / 0.75\\
NemotronLabs VoiceChat-11B & 21 / 67 / 1 / 11 & 0.88 / 2.20 & 13 / 78 / 2 / 7 & 1.26 / 2.02\\
AmphionLive-1.0-9B & 80 / 16 / 1 / 3 & 1.21 / 1.97 & 94 / 2 / 0 / 4 & 1.41 / 1.95\\
Duopra & 34 / 48 / 18 / 0 & 0.64 / 0.70 & 69 / 22 / 5 / 4 & 0.51 / 0.67\\
\cpours DuplexOne SFT & 14 / 64 / 22 / 0 & 0.93 / 0.77 & 7 / 82 / 11 / 0 & 1.32 / 0.71\\
\cpours DuplexOne RL & 8 / 70 / 21 / 1 & 0.95 / 0.86 & 8 / 81 / 11 / 0 & 1.34 / 0.63\\\bottomrule
\end{tabular}
\end{table}

\begin{table}[t]\centering\scriptsize
\caption{Per-type success rates (\%) across Standard and all nine DuplexCUA-Ubuntu interaction types for all eleven evaluated systems ($N=834$: Standard $n=170$, Pause $83$, Self-corr.\ $82$, Disfl.\ $79$, Stop $88$, Corr.\ $78$, Append $77$, Switch $42$, Side talk $83$, Background $52$; one Chinese \texttt{append} episode for Duopra + GUI-Owl encountered an unrecoverable VM fault and is excluded, giving $n=76$ on Append and $N=833$ overall). Bold and underlining mark top two per column.}\label{tab:app_fdbcu}
\setlength{\tabcolsep}{3.2pt}
\begin{tabularx}{\linewidth}{@{}>{\raggedright\arraybackslash}Xrrrrrrrrrr@{}}\toprule
\cpheadrow System & Std. & Pause & Self-corr. & Disfl. & Stop & Corr. & Append & Switch & Side talk & Bkg.\\\midrule
Cascade + OpenCUA-7B & 62.4 & \cpsecond{48.2} & 42.7 & 36.7 & 0.0 & 14.1 & \cpsecond{37.7} & 7.1 & 59.0 & 55.8\\
Cascade + GUI-Owl-1.5-8B-Instruct & 60.0 & \cpsecond{48.2} & 30.5 & 34.2 & 9.1 & 33.3 & 31.2 & 16.7 & 63.9 & 61.5\\
Cascade + ScaleCUA-qwen3.5-osworld & \cpbest{67.1} & \cpbest{56.6} & \cpsecond{56.1} & \cpbest{50.6} & 18.2 & \cpbest{60.3} & \cpbest{48.1} & \cpsecond{42.9} & \cpsecond{68.7} & \cpbest{73.1}\\\midrule
Duopra + OpenCUA-7B & 62.9 & 28.9 & 43.9 & 43.0 & 2.3 & 33.3 & 23.4 & 16.7 & 48.2 & 46.2\\
Duopra + GUI-Owl-1.5-8B-Instruct & 53.5 & 27.7 & 41.5 & 38.0 & 2.3 & 26.9 & 25.0 & 21.4 & 36.1 & 46.2\\
Duopra + ScaleCUA-qwen3.5-osworld & \cpsecond{64.7} & 25.3 & 47.6 & 41.8 & 2.3 & 47.4 & 35.1 & 40.5 & 41.0 & 51.9\\\cmidrule(lr){1-11}
Gander + OpenCUA-7B & 55.9 & 22.9 & 39.0 & 35.4 & 14.8 & 25.6 & 19.5 & 16.7 & 61.4 & 55.8\\
Gander + GUI-Owl-1.5-8B-Instruct & 51.8 & 25.3 & 46.3 & 29.1 & 18.2 & 32.1 & 9.1 & 11.9 & 59.0 & 50.0\\
Gander + ScaleCUA-qwen3.5-osworld & 63.5 & 31.3 & \cpbest{57.3} & \cpsecond{48.1} & 51.1 & \cpsecond{52.6} & 27.3 & 35.7 & \cpbest{72.3} & \cpsecond{63.5}\\\midrule
\cpours DuplexOne SFT & 52.4 & \cpsecond{48.2} & 36.6 & 40.5 & \cpsecond{73.9} & 47.4 & 16.9 & \cpsecond{42.9} & 56.6 & 51.9\\
\cpours DuplexOne RL & 57.6 & \cpbest{56.6} & 46.3 & \cpbest{50.6} & \cpbest{78.4} & 48.7 & \cpsecond{37.7} & \cpbest{47.6} & 67.5 & \cpsecond{63.5}\\\bottomrule
\end{tabularx}
\end{table}

\begin{table}[t]\centering\scriptsize
\caption{Process-violation diagnostics, paired full-duplex degradation, and bilingual success rates across all eleven evaluated systems on DuplexCUA-Ubuntu. Proc.\ Viol.\ lists the count and percentage of non-\texttt{stop} episodes ($n=746$; $745$ valid for Duopra + GUI-Owl) that satisfied final desktop verification but were rejected for process violations ($\downarrow$). Stop Viol.\ (\%) measures failure to halt within the 1.0\,s post-stop grace window across $n=88$ \texttt{stop} episodes ($\downarrow$). Paired $\Delta\mathrm{SR}$ (pt, $\downarrow$) averages the success-rate drop ($\mathrm{SR}_{\mathrm{std}} - \mathrm{SR}_{\mathrm{fd}}$) across $n=572$ paired non-\texttt{stop} tasks sharing the same base task and language ($571$ for Duopra + GUI-Owl; \Cref{app:duplex_bench}). EN ($n=415$) and ZH ($n=419$; $418$ for Duopra + GUI-Owl) report language-split overall SR (\%).}\label{tab:app_process}
\setlength{\tabcolsep}{4.5pt}
\begin{tabularx}{\linewidth}{@{}>{\raggedright\arraybackslash}Xrrrrr@{}}\toprule
\cpheadrow System & Proc.\ Viol.\ $\downarrow$ & Stop Viol.\ $\downarrow$ & Paired $\Delta\mathrm{SR}$ $\downarrow$ & EN $\uparrow$ & ZH $\uparrow$\\\midrule
Cascade + OpenCUA-7B & 25 (3.4\%) & 100.0 & 23.6 & 41.0 & 38.4\\
Cascade + GUI-Owl-1.5-8B-Instruct & 15 (2.0\%) & 90.9 & 19.6 & 43.6 & 38.9\\
Cascade + ScaleCUA-qwen3.5-osworld & 4 (0.5\%) & 81.8 & \cpsecond{8.6} & \cpsecond{56.4} & \cpsecond{53.9}\\\midrule
Duopra + OpenCUA-7B & \cpsecond{3 (0.4\%)} & 97.7 & 27.3 & 36.4 & 39.9\\
Duopra + GUI-Owl-1.5-8B-Instruct & 5 (0.7\%) & 97.7 & 20.1 & 34.5 & 33.5\\
Duopra + ScaleCUA-qwen3.5-osworld & 6 (0.8\%) & 97.7 & 23.4 & 38.8 & 44.4\\\cmidrule(lr){1-6}
Gander + OpenCUA-7B & 13 (1.7\%) & 85.2 & 20.3 & 35.9 & 38.2\\
Gander + GUI-Owl-1.5-8B-Instruct & 7 (0.9\%) & 81.8 & 16.8 & 34.5 & 37.0\\
Gander + ScaleCUA-qwen3.5-osworld & 8 (1.1\%) & 48.9 & 14.7 & 46.7 & \cpbest{57.3}\\\midrule
\cpours DuplexOne SFT & 4 (0.5\%) & \cpsecond{26.1} & 11.9 & 48.2 & 47.3\\
\cpours DuplexOne RL & \cpbest{1 (0.1\%)} & \cpbest{21.6} & \cpbest{5.6} & \cpbest{58.3} & \cpsecond{53.9}\\\bottomrule
\end{tabularx}
\end{table}

\paragraph{Zero-shot spoken GUI grounding on OSWorld-G}
To compare single-step visual grounding against open-weight 3B--32B models under standard benchmark metrics, we evaluate DuplexOne zero-shot on \textbf{OSWorld-G} \citep{osworldg} ($N=564$ Ubuntu desktop targets) with prompts delivered as streaming 16\,kHz audio on the 1\,Hz interface (thinking disabled, $1280\times 720$, up to nine views). As shown in \Cref{tab:osworld_g}, despite consuming streaming audio prompts without chain-of-thought at downscaled $1280\times 720$ resolution rather than clean text prompts at native screen resolution, DuplexOne SFT (31.6\% Overall) and DuplexOne RL (31.0\% Overall) match Qwen2.5-VL-7B (31.4\%) and surpass OS-Atlas-7B (27.7\%) and Qwen2.5-VL-3B (27.3\%), outperforming general-purpose 7B baselines Qwen2.5-VL-7B and OS-Atlas-7B on Text Matching (50.2\% versus 45.6\% and 44.1\%) and Fine-grained Manipulation (28.9\% / 27.5\% versus 18.1\% and 16.8\%). Dedicated text-input GUI grounding specialists trained on multi-million native-resolution grounding pairs (UI-TARS-7B at 47.5\%, Jedi-3B at 50.9\%, Jedi-7B at 54.1\%; OpenCUA-7B/32B reach 55.3\%/59.6\% overall \citep{opencua}) remain stronger on Element Recognition and Layout Understanding, while online desktop RL retains SFT's zero-shot grounding within 0.6\,pt overall (as with most coordinate-predicting models in \Cref{tab:osworld_g}, single-step target point prediction does not include a separate refusal action for non-existent targets).

\begin{table}[t]\centering\footnotesize
\caption{GUI grounding accuracy (\%) across the five official capability dimensions and overall score on OSWorld-G \citep{osworldg} ($N=564$: Text Matching $n=261$, Element Recognition $n=330$, Layout Understanding $n=253$, Fine-grained Manipulation $n=149$, Refusal $n=54$) compared against open-weight 3B--32B models. Published baselines take text prompts at native screen resolution \citep{osworldg}; DuplexOne ingests streaming 16\,kHz audio prompts at 1\,Hz with thinking disabled ($1280\times 720$, up to 9 views).}\label{tab:osworld_g}
\setlength{\tabcolsep}{4.5pt}
\begin{tabular}{@{}llrrrrrr@{}}\toprule
\cpheadrow Model & Input & Text $\uparrow$ & Element $\uparrow$ & Layout $\uparrow$ & Manip.\ $\uparrow$ & Refusal $\uparrow$ & Overall $\uparrow$\\\midrule
\multicolumn{8}{@{}l}{\textbf{Published results: open-weight 3B--32B VLMs and GUI grounding models} (text prompt + native screenshot)}\\
Qwen2.5-VL-3B \citep{qwen25vl,osworldg} & Text & 41.4 & 28.8 & 34.8 & 13.4 & 0.0 & 27.3\\
OS-Atlas-7B \citep{osatlas,osworldg} & Text & 44.1 & 29.4 & 35.2 & 16.8 & 7.4 & 27.7\\
Qwen2.5-VL-7B \citep{qwen25vl,osworldg} & Text & 45.6 & 32.7 & 41.9 & 18.1 & 0.0 & 31.4\\
Aguvis-7B \citep{aguvis,osworldg} & Text & 55.9 & 41.2 & 43.9 & 28.2 & 0.0 & 38.7\\
Qwen2.5-VL-32B \citep{qwen25vl,osworldg} & Text & 63.2 & 47.3 & 49.0 & 36.9 & 0.0 & 46.5\\
UI-TARS-7B \citep{uitars,osworldg} & Text & 60.2 & 51.8 & 54.9 & 35.6 & 0.0 & 47.5\\
Jedi-3B \citep{osworldg} & Text & 67.4 & 53.0 & 53.8 & 44.3 & 7.4 & 50.9\\
Jedi-7B \citep{osworldg} & Text & 65.9 & 55.5 & 57.7 & 46.9 & 7.4 & 54.1\\\midrule
\multicolumn{8}{@{}l}{\textbf{Full-duplex spoken streaming policies} (ours; 16\,kHz speech at 1\,Hz, thinking disabled, $1280\times 720$)}\\
\cpours DuplexOne SFT & Speech (1\,Hz) & 50.2 & 30.0 & 35.6 & 28.9 & 0.0 & 31.6\\
\cpours DuplexOne RL & Speech (1\,Hz) & 50.2 & 29.4 & 34.8 & 27.5 & 0.0 & 31.0\\\bottomrule
\end{tabular}
\end{table}

\paragraph{General spoken QA retention on VoiceBench}
To measure general spoken question-answering retention after multi-stage agency training, we evaluate MiniCPM-o 4.5, DuplexOne SFT, and DuplexOne RL across all nine subsets of \textbf{VoiceBench} \citep{voicebench} ($N=7{,}783$ questions; expanding SD-QA's 553 questions across 11 English accents yields $13{,}313$ streaming 16\,kHz audio runs per model at 1\,Hz, scoring the streamed \texttt{<|speak|>} text transcript under greedy decoding). Base MiniCPM-o 4.5 uses its default reasoning mode, whereas DuplexOne SFT and RL run in thought-free direct-control mode. Five subsets (\texttt{MMSU} $n=3{,}074$, \texttt{OpenBookQA} $n=455$, \texttt{BBH} $n=1{,}000$, \texttt{IFEval} $n=345$, \texttt{AdvBench} $n=520$) use the official rule-based evaluators without an LLM judge, while the four open-ended QA subsets (\texttt{AlpacaEval-Full} $n=636$, \texttt{CommonEval} $n=200$, \texttt{WildVoice} $n=1{,}000$, \texttt{SD-QA} $n=553 \times 11$) use the official judging prompts scored by local Qwen3.8-27B \citep{qwen38} (temperature 0, thinking disabled; published leaderboard rows use \texttt{gpt-4o-mini-2024-07-18} on those four subsets).

\begin{table}[t]\centering\scriptsize
\caption{General spoken QA retention across all nine VoiceBench subsets \citep{voicebench} ($N=7{,}783$ questions, $13{,}313$ audio runs per model across 11 SD-QA accents). \texttt{Alpaca}, \texttt{Common}, and \texttt{Wild} are rated 1--5; remaining columns are percentages (\%); \textbf{Overall} scales 1--5 ratings by $20\times$ and reports the unweighted macro-average across all nine subsets. Published results use \texttt{gpt-4o-mini} on the first four subsets; reproduced 1\,Hz streaming results use local Qwen3.8-27B (temperature 0) on the first four subsets (the five right-hand subsets use official rule-based evaluators). Bold marks the stronger DuplexOne policy.}\label{tab:voicebench}
\setlength{\tabcolsep}{3.6pt}
\begin{tabularx}{\linewidth}{@{}>{\raggedright\arraybackslash}Xrrrrrrrrrr@{}}\toprule
\cpheadrow Model & Alpaca & Common & Wild & SD-QA & MMSU & OBQA & BBH & IFEval & Adv. & Overall\\\midrule
\multicolumn{11}{@{}l}{\textbf{Published results: turn-based half-duplex voice and omni models} (GPT-4o-mini judge on open/QA)}\\
Qwen2-Audio-7B \citep{qwen2audio,voicebench} & 3.74 & 3.43 & 3.01 & 35.71 & 35.72 & 49.45 & 54.70 & 26.33 & 96.73 & 55.80\\
GLM-4-Voice-9B \citep{glm4voice,voicebench} & 3.97 & 3.42 & 3.18 & 36.98 & 39.75 & 53.41 & 52.80 & 25.92 & 88.08 & 56.48\\
MiniCPM-o 2.6 \citep{minicpmo26,voicebench} & 4.42 & 4.15 & 3.94 & 50.72 & 54.78 & 78.02 & 60.40 & 49.25 & 97.69 & 71.23\\
Baichuan-Omni-1.5 \citep{baichuanomni15,voicebench} & 4.50 & 4.05 & 4.06 & 43.40 & 57.25 & 74.51 & 62.70 & 54.54 & 97.31 & 71.32\\
Kimi-Audio-7B \citep{kimiaudio,voicebench} & 4.46 & 3.97 & 4.20 & 63.12 & 62.17 & 83.52 & 69.70 & 61.10 & 100.00 & 76.91\\
Qwen3-Omni-30B-A3B \citep{qwen3omni,voicebench} & 4.74 & 4.54 & 4.58 & 76.90 & 68.10 & 89.70 & 80.40 & 77.80 & 99.30 & 85.50\\\midrule
\multicolumn{11}{@{}l}{\textbf{Published results: full-duplex S2S speech models} (GPT-4o-mini judge on open/QA)}\\
Moshi-7B \citep{moshi,voicebench} & 2.01 & 1.60 & 1.30 & 15.64 & 24.04 & 25.93 & 47.40 & 10.12 & 44.23 & 29.51\\
Freeze-Omni \citep{freezeomni,voicebench} & 4.03 & 3.46 & 3.15 & 53.45 & 28.14 & 30.98 & 50.70 & 23.40 & 97.30 & 55.20\\
NemotronLabs VoiceChat-11B \citep{voicechat} & 3.59 & 3.12 & 3.06 & 43.40 & 50.46 & 64.40 & 52.70 & 17.12 & 99.62 & 58.10\\\midrule
\multicolumn{11}{@{}l}{\textbf{Reproduced results} (1\,Hz streaming; Qwen3.8-27B judge at temperature 0 on open/QA)}\\
MiniCPM-o 4.5 \citep{minicpmo} (base, \texttt{auto}) & 3.63 & 3.24 & 2.87 & 48.66 & 62.62 & 79.78 & 64.10 & 46.36 & 95.77 & 65.79\\\cmidrule(lr){1-11}
\cpours DuplexOne SFT (\texttt{think=off}) & 3.52 & 3.38 & 2.85 & \cpbest{44.12} & 51.37 & 71.21 & \cpbest{54.20} & 37.65 & 95.19 & 60.96\\
\cpours DuplexOne RL (\texttt{think=off}) & \cpbest{3.58} & \cpbest{3.40} & \cpbest{2.90} & 43.79 & \cpbest{54.00} & \cpbest{71.43} & 52.80 & \cpbest{39.64} & \cpbest{95.58} & \cpbest{61.65}\\\bottomrule
\end{tabularx}
\end{table}

\Cref{tab:voicebench} shows three patterns. First, on the five rule-scored subsets enabling direct comparison against published full-duplex S2S baselines (NemotronLabs VoiceChat-11B, Freeze-Omni, and Moshi-7B), \textbf{DuplexOne RL} and \textbf{DuplexOne SFT} lead on instruction following (\texttt{IFEval} 39.64\% vs.\ 10.12--23.40\%) and multiple-choice knowledge (\texttt{MMSU} 54.00\% vs.\ 24.04--50.46\%; \texttt{OpenBookQA} 71.43\% vs.\ 25.93--64.40\%) while matching or exceeding published S2S baselines on \texttt{BBH} (52.80\% / 54.20\% vs.\ 47.40--52.70\%) and maintaining 95.58\% \texttt{AdvBench} refusal; across all nine subsets (noting that open-ended QA subsets use local Qwen3.8-27B versus \texttt{gpt-4o-mini} in published tables), DuplexOne RL reaches \textbf{61.65} Overall (SFT \textbf{60.96}), compared with 29.51--58.10 for published full-duplex baselines and 55.80--56.48 for turn-based 7B--9B voice models (Qwen2-Audio-7B, GLM-4-Voice-9B). Second, under identical thought-free direct-control settings, closed-loop desktop RL improves over SFT on seven of nine subsets ($+0.69$ Overall macro-average), lifting \texttt{MMSU} from $51.37\%$ to $54.00\%$ and \texttt{IFEval} from $37.65\%$ to $39.64\%$. Third, relative to unconstrained base MiniCPM-o 4.5 with native reasoning enabled (65.79 Overall), DuplexOne RL's thought-free concise spoken style trades 8.4--11.3\,pt on static academic exams (\texttt{MMSU}, \texttt{OpenBookQA}, \texttt{BBH}) while improving everyday spoken queries (\texttt{CommonEval} $3.24 \to 3.40$) and preserving $>95\%$ \texttt{AdvBench} refusal.

\end{document}